\documentclass{article}
\PassOptionsToPackage{dvipsnames,table}{xcolor}
\usepackage{aibl_arxiv}
\usepackage{booktabs}
\usepackage{amsmath,amssymb}
\usepackage{tabularx}
\usepackage{longtable}
\usepackage{multirow}
\usepackage{makecell}
\usepackage{pifont}
\usepackage{placeins}
\usepackage{etoolbox}
\usepackage{xspace}
\usepackage[shortlabels,inline]{enumitem}
\usepackage{titletoc}
\usepackage{accsupp}
\usepackage[capitalize]{cleveref}
\crefname{section}{Sec.}{Secs.}
\Crefname{section}{Section}{Sections}
\crefname{table}{Tab.}{Tabs.}
\Crefname{table}{Table}{Tables}
\crefname{figure}{Fig.}{Figs.}
\Crefname{figure}{Figure}{Figures}
\crefname{appendix}{App.}{Apps.}
\Crefname{appendix}{Appendix}{Appendices}
\crefname{subappendix}{App.}{Apps.}
\Crefname{subappendix}{Appendix}{Appendices}

\makeatletter
\DeclareRobustCommand\onedot{\futurelet\@let@token\@onedot}
\def\@onedot{\ifx\@let@token.\else.\null\fi\xspace}
\def\eg{\emph{e.g}\onedot}

\renewcommand\paragraph{\@startsection{paragraph}{4}{\z@}{0pt}{-0.5em}{\normalfont\normalsize\bfseries}}
\makeatother

\newcommand{\papertitle}{ReSwap: Do Image Editing Judges Match Changes to the Request?}
\newcommand{\ci}[3]{$#1$\,[$#2$, $#3$]}
\newcommand{\cmark}{\ding{51}}
\newcommand{\xmark}{\ding{55}}
\newcommand{\yes}{\textcolor[HTML]{1E8449}{\cmark}}
\newcommand{\no}{\textcolor[HTML]{C62828}{\xmark}}
\definecolor{rejc}{HTML}{1E8449}
\definecolor{pasc}{HTML}{C62828}
\definecolor{reqa}{HTML}{7D3C98}
\definecolor{reqb}{HTML}{1A33B5}

\colorlet{oursrow}{ForestGreen!12}
\newcommand{\okg}{\textcolor{rejc}{\cmark}}
\newcommand{\nog}{\textcolor{pasc}{\xmark}}
\newcommand{\asexp}{\,\okg}
\newcommand{\notexp}{\,\nog}

\newcommand{\sidefig}[2]{%
  \begin{minipage}[c]{0.5\linewidth}\centering\includegraphics[width=\linewidth]{#1}\end{minipage}\hfill
  \begin{minipage}[c]{0.465\linewidth}\captionsetup{skip=0pt}#2\end{minipage}}

\newcommand{\nSetSyn}{43}
\newcommand{\nSetNat}{153}
\newcommand{\nSetRealRecolor}{76}
\newcommand{\nSetRealRemove}{46}
\newcommand{\nSetRealReplace}{79}
\newcommand{\nSetGEdit}{606}
\newcommand{\nSetImgEdit}{737}
\newcommand{\nSetPairs}{1{,}525}
\newcommand{\nSetSameSyn}{43}
\newcommand{\nSetSameNat}{125}
\newcommand{\nSetDoseSynPairs}{172}
\newcommand{\nSetDoseBandPairs}{1{,}230}
\newcommand{\nSetSystems}{10}
\newcommand{\nAgreePixel}{75.6}
\newcommand{\nAgreePVC}{77.9}
\newcommand{\nAgreeES}{68.3}

\newcommand{\nAgreeARRO}{61.3}
\newcommand{\nAgreeARROTie}{59}
\newcommand{\nAgreeRef}{73.7}

\newcommand{\nAgreeRefMinusARRO}{\ci{+12.32}{+9.40}{+15.26}}
\newcommand{\nPVCSkipSyn}{99}
\newcommand{\nPVCSkipNat}{99}
\newcommand{\nAgreePVCFlip}{26.6}
\newcommand{\nAgreeBothDecide}{1{,}112}
\newcommand{\nAgreeSameChoice}{\ci{85.6}{83.3}{87.8}}
\newcommand{\nAgreeMorePairs}{366}
\newcommand{\nAgreeLessPairs}{1{,}146}
\newcommand{\nAgreePVCMore}{\ci{53.7}{49.6}{57.9}}
\newcommand{\nAgreePVCLess}{85.7}

\newcommand{\nMetPixel}{3/12}

\newcommand{\nMetARRO}{10/12}

\newcommand{\nMetEditR}{4/11}

\newcommand{\nMetRefSecond}{12/12}
\newcommand{\nMetFiveMin}{1}
\newcommand{\nMetFiveMax}{6}
\newcommand{\nMetPilot}{6/6}

\newcommand{\nGEditWrongObjectOverNat}{9.9}
\newcommand{\nGEditRightObjectOverNat}{8.9}
\newcommand{\nTolTen}{0.5}
\newcommand{\nTolUnit}{0.05}
\newcommand{\nTolArea}{0.01}

\newcommand{\nSwapGEditUnreqNat}{\ci{+0.33}{+0.23}{+0.42}}
\newcommand{\nSwapReqES}{$+0.87$}
\newcommand{\nSwapReqGLMOne}{$+1.79$}
\newcommand{\nSwapReqGLMFive}{$+2.98$}
\newcommand{\nSwapGEditOverallTargetNat}{7.21}
\newcommand{\nSwapGEditOverallUnreqNat}{$+0.14$}

\newcommand{\nRealESRemove}{\ci{-0.10}{-0.37}{+0.15}}

\newcommand{\nPVCDqMax}{0.04}
\newcommand{\nEditRMaxResponse}{0.023}

\newcommand{\nRegenVsStepTwoSeeds}{\ci{+0.23}{+0.03}{+0.43}}

\newcommand{\nRegenChanged}{77}

\newcommand{\nNullOverGemma}{\ci{-0.25}{-0.31}{-0.18}}
\newcommand{\nNullOverMistral}{\ci{-0.22}{-0.29}{-0.15}}
\newcommand{\nNullOverGLMOne}{\ci{-0.47}{-0.55}{-0.38}}
\newcommand{\nNullOverLlama}{\ci{-0.78}{-0.90}{-0.67}}
\newcommand{\nNullOverGLMFive}{\ci{-0.90}{-1.08}{-0.71}}

\newcommand{\nMetTerra}{11/12}
\newcommand{\nMetLuna}{9/12}
\newcommand{\nMetAstraFollow}{10/12}
\newcommand{\nMetOpusFollow}{11/12}
\newcommand{\nMetTerraFollow}{6/12}
\newcommand{\nMetLunaFollow}{6/12}

\newcommand{\nDoseFrontBandMin}{53.0}
\newcommand{\nDoseFrontBandMax}{66.7}

\newcommand{\nFrontCells}{8{,}101}
\newcommand{\nFrontAmountCells}{1{,}855}
\newcommand{\nFrontPredHit}{81}
\newcommand{\nFrontPredAll}{96}
\newcommand{\nFrontPredHitAstra}{22}
\newcommand{\nFrontPredHitOpus}{23}
\newcommand{\nFrontPredHitTerra}{19}
\newcommand{\nFrontPredHitLuna}{17}
\newcommand{\nGptUnreq}{$-3.15$}
\newcommand{\nGptUnreqCI}{\ci{-3.15}{-3.65}{-2.65}}
\newcommand{\nGptPhotos}{20}
\newcommand{\nIoU}{0.92}
\newcommand{\nIoUHalf}{91}
\newcommand{\nIoUN}{322}
\newcommand{\nIoUSecond}{0.93}
\newcommand{\nPilotTargetNat}{\ci{+0.070}{+0.062}{+0.079}}
\newcommand{\nPilotUnreqNat}{\ci{-0.072}{-0.082}{-0.062}}
\newcommand{\nImgEditRegenQIE}{\ci{-0.34}{-0.36}{-0.32}}
\newcommand{\nImgEditRegenKontext}{\ci{-0.38}{-0.40}{-0.36}}
\newcommand{\nImgEditCopyQIE}{\ci{-0.85}{-0.87}{-0.83}}
\newcommand{\nImgEditCopyKontext}{\ci{-0.73}{-0.75}{-0.70}}
\newcommand{\nRegenMissRef}{19.5}

\newcommand{\nRegenMissRefBox}{4.5}
\newcommand{\nRegenMissRefBackground}{5.0}

\newcommand{\nARROInvalid}{8.3}
\newcommand{\nARROGroupChanged}{27}
\newcommand{\nARROGroupChangedGEdit}{39}
\newcommand{\nARROStepAlone}{0.54}
\newcommand{\nARROStepEditors}{0.79}
\newcommand{\nARROStepGroup}{1.17}
\newcommand{\nReadoutAgreeGain}{\ci{+15.43}{+11.26}{+19.66}}

\newcommand{\nDoseRefBand}{\ci{95.4}{93.3}{97.1}}

\newcommand{\nDosePixelBand}{97.6}

\newcommand{\nDoseGEditBand}{15.0}

\newcommand{\nSameESUnreqSyn}{\ci{-7.89}{-8.09}{-7.68}}

\newcommand{\nSameESFollowSyn}{$-8.62$}

\newcommand{\nSameRefOverallSyn}{\ci{-0.17}{-0.19}{-0.14}}
\newcommand{\nGptSameUnreqNat}{\ci{-0.80}{-1.05}{-0.55}}

\newcommand{\nRLQIEOutsideBefore}{8.6}
\newcommand{\nRLQIEOutsideAfter}{15.5}

\newcommand{\nRLQIEFollow}{\ci{+0.047}{+0.032}{+0.063}}
\newcommand{\nRLQIEGEditOverall}{\ci{+0.25}{+0.09}{+0.41}}
\newcommand{\nRLQIEESMin}{\ci{-0.24}{-0.40}{-0.10}}
\newcommand{\nRLQIERefOverall}{\ci{-0.003}{-0.016}{+0.011}}
\newcommand{\nRLKontextOutsideBefore}{5.9}
\newcommand{\nRLKontextOutsideAfter}{11.9}

\newcommand{\nRLKontextFollow}{\ci{+0.107}{+0.081}{+0.134}}

\newcommand{\nRLQIEMaskOutside}{\ci{+0.101}{+0.090}{+0.113}}
\newcommand{\nRLQIEMaskInside}{\ci{+0.026}{+0.020}{+0.033}}
\newcommand{\nRLKontextMaskOutside}{\ci{+0.088}{+0.077}{+0.099}}
\newcommand{\nRLKontextMaskInside}{\ci{+0.029}{+0.020}{+0.040}}
\newcommand{\nSetMaskItems}{410}

\newcommand{\nTolRefDouble}{9/12}
\newcommand{\nTolWindowLow}{0.42}
\newcommand{\nTolWindowHigh}{1.29}
\newcommand{\nTolNatLow}{6.2}
\newcommand{\nTolNatHigh}{7.6}
\newcommand{\nTolGEditNever}{9}
\newcommand{\nTolGEditMax}{1}
\newcommand{\nTolARRODouble}{1/12}
\newcommand{\nShapeAreaSyn}{1.5}
\newcommand{\nSrcRefMin}{84}
\newcommand{\nSrcRefMax}{99}
\newcommand{\nSrcRefAgainst}{2}
\newcommand{\nSrcRefReqSyn}{98}
\newcommand{\nSrcRefReqNat}{92}
\newcommand{\nSrcRefArea}{0.97}
\newcommand{\nSrcRefAreaLow}{0.84}
\newcommand{\nSrcRefAreaHigh}{1.00}
\newcommand{\nSrcGEditWrongNat}{88}
\newcommand{\nSrcGEditReqNat}{65}
\newcommand{\nSrcARROReqUp}{23}
\newcommand{\nSrcARROReqDown}{16}
\newcommand{\nSrcGemmaReqUp}{23}
\newcommand{\nSrcGemmaReqDown}{14}
\newcommand{\nSrcMistralReqUp}{37}
\newcommand{\nSrcMistralReqDown}{8}
\newcommand{\nListLabelN}{2{,}610}
\newcommand{\nListLabelAcc}{99.5}
\newcommand{\nListLabelAccNat}{\ci{99.3}{98.7}{99.8}}
\newcommand{\nListReqGEditSyn}{\ci{+2.30}{+2.25}{+2.35}}
\newcommand{\nListReqGEditNat}{\ci{+0.87}{+0.81}{+0.93}}
\newcommand{\nListUnreqGEditSyn}{\ci{-2.86}{-3.05}{-2.66}}
\newcommand{\nListUnreqGEditNat}{\ci{-2.36}{-2.49}{-2.23}}
\newcommand{\nListReqPresSyn}{\ci{+0.72}{+0.68}{+0.76}}
\newcommand{\nListReqPresNat}{\ci{+0.40}{+0.34}{+0.47}}
\newcommand{\nListUnreqPresSyn}{\ci{-0.53}{-0.66}{-0.41}}
\newcommand{\nListPredHit}{25}
\newcommand{\nListPredAll}{27}
\newcommand{\nListRepCells}{63}
\newcommand{\nListRepSameInt}{58}
\newcommand{\nListRepMaxEV}{0.21}
\newcommand{\nMetEditReward}{7/12}
\newcommand{\nMetSROver}{12/12}
\newcommand{\nMetSROverall}{11/12}
\newcommand{\nMetSRSuccess}{6/12}
\newcommand{\nMetFIRMCons}{6/12}
\newcommand{\nMetFIRMReward}{7/12}

\newcommand{\nMetFIRMBenchReward}{6/12}

\newcommand{\nMetBaseOver}{4/12}
\newcommand{\nMetBaseOverall}{4/12}

\newcommand{\nLadderBase}{four}
\newcommand{\nLadderFIRM}{six}
\newcommand{\nLadderES}{eight}
\newcommand{\nLadderPVC}{ten}
\newcommand{\nLadderSR}{twelve}

\newcommand{\nERTol}{0.18}

\newcommand{\nSRUnreqNat}{\ci{-3.96}{-4.21}{-3.68}}
\newcommand{\nSRReqNat}{\ci{-0.30}{-0.48}{-0.14}}
\newcommand{\nSRRegen}{\ci{-5.31}{-5.50}{-5.11}}
\newcommand{\nSROverHalfTol}{11/12}
\newcommand{\nSROverDoubleTol}{11/12}
\newcommand{\nERTolCells}{1{,}359}
\newcommand{\nSRTargetNat}{\ci{+0.98}{+0.85}{+1.11}}
\newcommand{\nSetCells}{8{,}101}
\newcommand{\nSRValidCells}{8{,}086}
\newcommand{\nFIRMValidCells}{8{,}060}
\newcommand{\nBaseValidCells}{8{,}100}
\newcommand{\nBaseUnreqSyn}{0.00}
\newcommand{\nBaseUnreqNat}{\ci{-0.17}{-0.55}{+0.21}}
\newcommand{\nBaseUnreqRemove}{\ci{+2.39}{+1.09}{+3.70}}
\newcommand{\nBaseReqNat}{\ci{+4.54}{+3.73}{+5.34}}

\newcommand{\nSameMetSR}{2/3}
\newcommand{\nSameSRReqSyn}{\ci{+0.61}{+0.54}{+0.69}}
\newcommand{\nSameSRUnreqSyn}{$-5.72$}
\newcommand{\nSameSRUnreqNat}{\ci{-0.32}{-0.71}{+0.07}}
\newcommand{\nDoseSRBand}{55.4}
\newcommand{\nDoseSRBandCI}{\ci{55.4}{53.0}{57.8}}
\newcommand{\nDoseSRBandTie}{25.9}
\newcommand{\nDoseSRSyn}{92.4}
\newcommand{\nRewardPredHit}{54}
\newcommand{\nRewardPredAll}{84}
\newcommand{\nSRFurtherPredHit}{11}
\newcommand{\nSRFurtherPredAll}{12}
\newcommand{\nBasePredHit}{24}
\newcommand{\nBasePredAll}{36}
\newcommand{\nCostMinMin}{28}
\newcommand{\nCostMinMax}{58}

\newcommand{\nHumanRaters}{six}
\newcommand{\nHumanPhotos}{20}
\newcommand{\nHumanCases}{120}
\newcommand{\nHumanAgree}{96.8}
\newcommand{\nHumanAgreeDone}{\ci{97.2}{95.6}{98.6}}
\newcommand{\nHumanAgreeOther}{\ci{96.4}{93.8}{98.3}}
\newcommand{\nHumanDoneWith}{\ci{97.2}{95.3}{98.9}}
\newcommand{\nHumanDoneWithout}{\ci{2.8}{0.8}{5.3}}
\newcommand{\nHumanOtherWith}{\ci{93.8}{89.2}{97.1}}
\newcommand{\nHumanOtherWithout}{\ci{2.3}{0.6}{4.4}}
\newcommand{\nHumanCellMin}{93}
\newcommand{\nHumanRaterMin}{93.8}
\newcommand{\nHumanRaterMax}{100.0}
\newcommand{\nHumanMajorityDone}{119}
\newcommand{\nHumanMajorityOther}{119}
\newcommand{\nHumanPhotoMin}{80.6}
\newcommand{\nHumanPhotoNext}{91.7}
\newcommand{\nHumanAlpha}{0.89}
\newcommand{\nHumanSameOutputOne}{93.3}
\newcommand{\nHumanSameOutputBoth}{2.5}
\newcommand{\nHumanMicrowaveRaters}{four}
\newcommand{\nHumanTwoRaterCases}{five}
\newcommand{\nMetRefEight}{10/12}
\newcommand{\nAgreeRefEight}{74.1}
\newcommand{\nDoseRefEight}{92.8}
\newcommand{\nRefEightTargetSyn}{\ci{+0.009}{+0.008}{+0.011}}
\newcommand{\nRefEightUnreqSyn}{\ci{-0.008}{-0.010}{-0.006}}
\newcommand{\nAgreeBase}{53.1}
\newcommand{\nAgreeBaseTie}{77}
\newcommand{\nAgreeFIRMCons}{68.4}
\newcommand{\nAgreeSROver}{68.1}
\newcommand{\nAgreeSRBelowPixel}{7.4}
\newcommand{\nAgreeEditReward}{70.2}
\newcommand{\nRLQIEEditReward}{\ci{-0.15}{-0.19}{-0.12}}
\newcommand{\nRLQIESROverall}{\ci{-0.42}{-0.54}{-0.31}}
\newcommand{\nRLQIEFIRMReward}{\ci{-0.008}{-0.025}{+0.010}}
\newcommand{\nRLKontextEditReward}{\ci{+0.05}{0.00}{+0.11}}
\newcommand{\nRLKontextSROverall}{\ci{-0.02}{-0.16}{+0.13}}
\newcommand{\nRLKontextFIRMReward}{\ci{+0.047}{+0.025}{+0.071}}
\newcommand{\nRewEdESPres}{\ci{+0.052}{+0.039}{+0.066}}
\newcommand{\nRewEdFIRMPres}{\ci{+0.002}{-0.001}{+0.005}}
\newcommand{\nRewEdEditHFPres}{\ci{+0.007}{-0.005}{+0.019}}
\newcommand{\nRewEdESOutsideBefore}{14.3}
\newcommand{\nRewEdESOutsideAfter}{9.1}
\newcommand{\nMetRRImage}{11/12}
\newcommand{\nLadderRR}{eleven}
\newcommand{\nMetEditHFPres}{2/12}
\newcommand{\nMetEditHFOverall}{0/12}
\newcommand{\nMetESSevenCons}{7/12}
\newcommand{\nMetESSevenMin}{9/12}
\newcommand{\nAnatModels}{six}

\newcommand{\nAnatOwnMeet}{five}

\newcommand{\nAnatCells}{2{,}481}
\newcommand{\nAnatLabelAccMin}{92.4}
\newcommand{\nAnatLabelAccMax}{100.0}
\newcommand{\nAnatSameCountMin}{75.0}
\newcommand{\nAnatSameCountMax}{97.5}
\newcommand{\nAnatRatingWeak}{five}
\newcommand{\nAnatListDrop}{four}
\newcommand{\nAnatEightUnreqNoList}{\ci{-0.25}{-0.41}{-0.12}}
\newcommand{\nAnatEightUnreqList}{\ci{-5.99}{-6.44}{-5.53}}
\newcommand{\nAnatListReqFail}{five}
\newcommand{\nAnatListReqSynMin}{$+0.31$}
\newcommand{\nAnatListReqSynMax}{$+1.13$}
\newcommand{\nAnatCountMissEight}{1.00}

\newcommand{\nAnatPerChangeReqMax}{0.23}
\newcommand{\nTextDocs}{150}
\newcommand{\nTextModels}{three}

\newcommand{\nTextLabelAccMin}{91.9}
\newcommand{\nLabelCells}{19{,}116}
\newcommand{\nMetLabelBase}{5/12}

\newcommand{\nAgreeLabelBase}{67.6}
\newcommand{\nDoseLabelBase}{59.3}
\newcommand{\nMetLabelRating}{9/12}
\newcommand{\nMetLabelRatingOther}{9/12}
\newcommand{\nAgreeLabelRating}{70.0}
\newcommand{\nDoseLabelRating}{59.0}
\newcommand{\nMetLabelLoc}{12/12}
\newcommand{\nMetLabelLocOther}{11/12}
\newcommand{\nAgreeLabelLoc}{72.1}
\newcommand{\nDoseLabelLoc}{73.9}
\newcommand{\nMetLabelSelf}{11/12}

\newcommand{\nDoseLabelSelf}{80.2}
\newcommand{\nMetLabelNoPair}{12/12}

\newcommand{\nLabelRatingReqSyn}{\ci{+2.42}{+2.32}{+2.53}}
\newcommand{\nLabelRatingReqNat}{\ci{+1.42}{+1.33}{+1.51}}
\newcommand{\nLabelTeacherReqSyn}{$+2.43$}
\newcommand{\nLabelTeacherReqNat}{$+1.30$}
\newcommand{\nLabelRatingUnreqNat}{\ci{-0.74}{-0.84}{-0.64}}
\newcommand{\nLabelBaseUnreqNat}{\ci{-0.24}{-0.41}{-0.12}}
\newcommand{\nLabelTrainRatingReq}{$+1.24$}
\newcommand{\nLabelTrainLocReq}{$-0.12$}
\newcommand{\nLabelLocReqSyn}{$-0.03$}
\newcommand{\nLabelLocReqNat}{\ci{-0.13}{-0.19}{-0.07}}
\newcommand{\nLabelLocUnreqNat}{\ci{-3.51}{-3.81}{-3.23}}
\newcommand{\nLabelLocRealWeakest}{$-1.82$}
\newcommand{\nLabelLocRealStrongest}{$-3.93$}
\newcommand{\nLabelRatingRealWeakest}{$-0.03$}
\newcommand{\nLabelRatingRealStrongest}{$-0.89$}
\newcommand{\nLabelSelfSame}{93.3}
\newcommand{\nMetLabelLocDouble}{9/12}
\newcommand{\nMetLabelRatingDouble}{4/12}
\newcommand{\nLabelPredHit}{36}
\newcommand{\nLabelPredAll}{48}
\newcommand{\nLabelNamedHit}{nine}
\newcommand{\nLabelNamedAll}{twelve}
\newcommand{\nLabelSeeds}{three}
\newcommand{\nMetLabelBaseSeven}{3/12}
\newcommand{\nMetLabelRatingSeven}{7/12}
\newcommand{\nMetLabelLocSeven}{12/12}
\newcommand{\nAgreeLabelLocMin}{72.1}
\newcommand{\nAgreeLabelLocMax}{75.1}
\newcommand{\nDoseLabelLocMin}{73.9}
\newcommand{\nDoseLabelLocMax}{82.0}
\newcommand{\nLabelLocOtherMin}{seven}
\newcommand{\nLabelLocOtherMax}{eleven}
\newcommand{\nSameLabelLocSynMin}{one}
\newcommand{\nSameLabelLocSynMax}{three}
\newcommand{\nAgreeLabelBaseSeven}{66.2}
\newcommand{\nAgreeLabelLocSeven}{67.1}
\newcommand{\nLabelRepPredHit}{80}
\newcommand{\nLabelRepPredAll}{84}
\newcommand{\nLabelRepNamedHit}{13}
\newcommand{\nLabelRepNamedAll}{14}
\newcommand{\nCombAreaWeight}{50}
\newcommand{\nCombCells}{13{,}821}

\newcommand{\nMetCombBigHalf}{11/12}
\newcommand{\nAgreeCombBig}{75.7}
\newcommand{\nDoseCombBig}{95.7}
\newcommand{\nMetListBig}{12/12}
\newcommand{\nAgreeListBig}{61.3}
\newcommand{\nAgreeListTieBig}{64}
\newcommand{\nDoseListBig}{33.7}
\newcommand{\nSameCombBigSyn}{3/3}

\newcommand{\nSameCombBigUnreqNat}{\ci{+0.13}{+0.05}{+0.22}}
\newcommand{\nSameTwoListedBig}{4}
\newcommand{\nMetCombEight}{12/12}
\newcommand{\nMetCombEightHalf}{10/12}
\newcommand{\nAgreeCombEight}{76.2}
\newcommand{\nDoseCombEight}{92.9}
\newcommand{\nMetListEight}{11/12}
\newcommand{\nAgreeListEight}{62.8}
\newcommand{\nAgreeListTieEight}{58}
\newcommand{\nDoseListEight}{41.9}

\newcommand{\nSameCombEightUnreqNat}{\ci{-0.03}{-0.10}{+0.04}}
\newcommand{\nSameTwoListedEight}{8}
\newcommand{\nCombPredHit}{31}
\newcommand{\nCombPredAll}{36}
\newcommand{\nSameLabelLocUnreqNat}{\ci{-0.08}{-0.13}{-0.03}}
\newcommand{\nRefEightPredHit}{16}
\newcommand{\nRefEightPredAll}{18}
\newcommand{\nRewardRealPredHit}{4}
\newcommand{\nRewardRealPredAll}{10}
\newcommand{\nRewEdPredHit}{8}
\newcommand{\nRewEdPredAll}{14}
\newcommand{\nMoreRewardsPredHit}{63}
\newcommand{\nMoreRewardsPredAll}{84}
\newcommand{\nESSevenPredHit}{27}
\newcommand{\nESSevenPredAll}{36}
\newcommand{\nAnatPredHit}{27}
\newcommand{\nAnatPredAll}{36}
\newcommand{\nTextNamedHit}{three}
\newcommand{\nTextNamedAll}{five}

\AtBeginDocument{\pretocmd{\thebibliography}{\raggedright}{}{\PackageWarning{preamble}{thebibliography not patched}}}

\newsavebox{\fittabbox}
\newcommand{\fitstep}[2]{\sbox{\fittabbox}{#2}\ifdim\wd\fittabbox<\linewidth\setlength{\tabcolsep}{\dimexpr\tabcolsep+(\linewidth-\wd\fittabbox)/#1\relax}\fi}
\newcommand{\fittab}[2]{\fitstep{#1}{#2}\fitstep{#1}{#2}\fitstep{#1}{#2}\fitbox{#2}}

\newcommand\affillogo[3][]{%
  \if\relax\detokenize{#1}\relax
    \raisebox{\dimexpr 0.33em-0.5\height\relax}{\includegraphics[height=#3]{#2}}%
  \else
    \BeginAccSupp{method=escape,ActualText={#1}}\raisebox{\dimexpr 0.33em-0.5\height\relax}{\includegraphics[height=#3]{#2}}\EndAccSupp{}%
  \fi}
\renewcommand\aiblresource[2]{{\sffamily\bfseries\small #1:} {\footnotesize\rlap{\url{#2}}}\par}

\begin{document}

\aiblmaketitle
  {\papertitle}
  {Sihyun Kim$^{1}$, \ Sanghyun Jo$^{1,\dagger}$, \ Kyungsu Kim$^{1,\dagger}$}
  {$^{1}$\,\affillogo{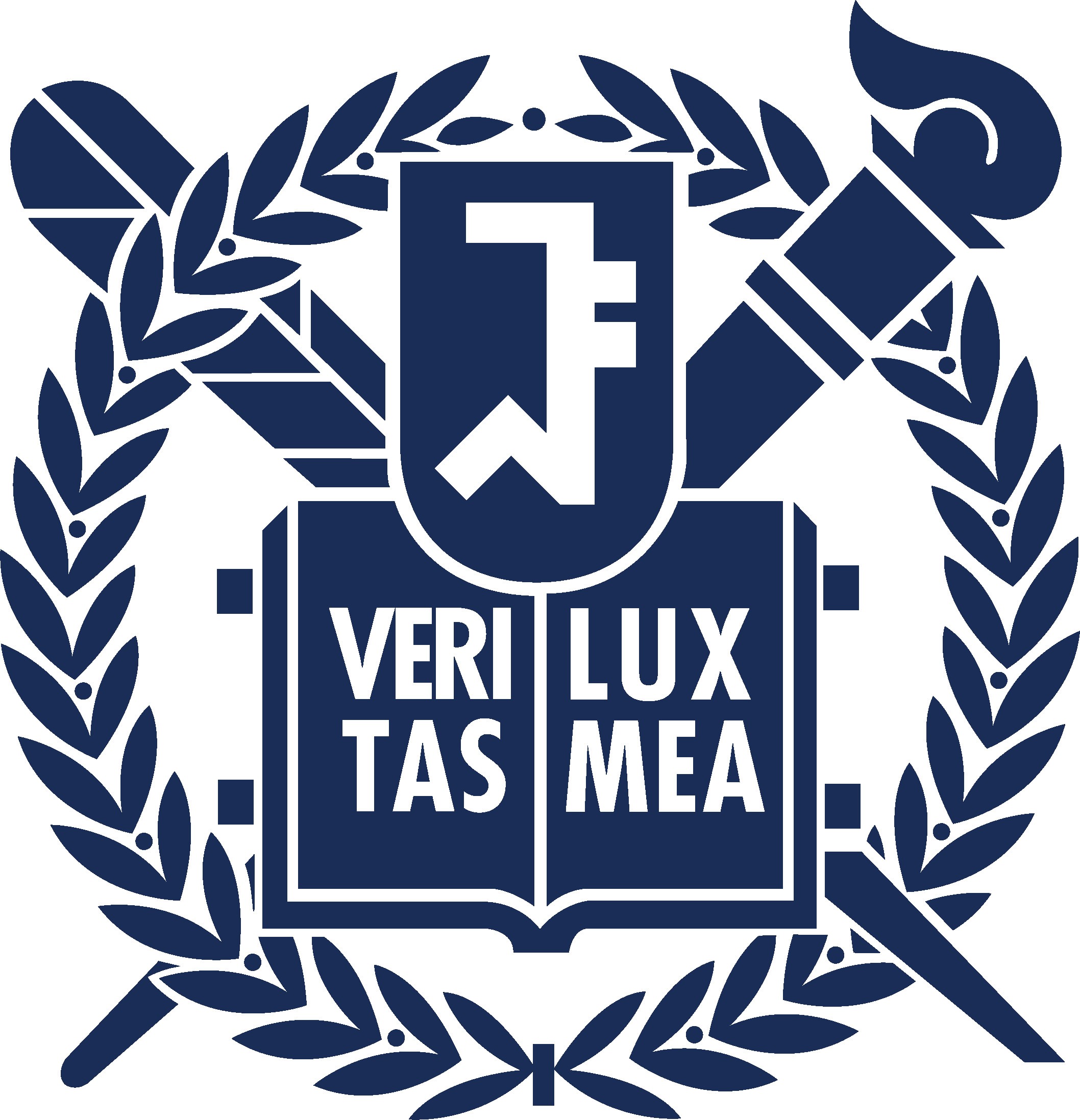}{15pt}\,Seoul National University\\[0.3em]
   {\small $^{\dagger}$Corresponding authors: \texttt{shjo.april@gmail.com}, \texttt{kyskim@snu.ac.kr}}}
  {%
Vision-language judges rank and train image editors.
Since a good edit makes the requested changes and no others, a judge must match each change in the output to the request.
ReSwap tests this by holding the output fixed and swapping the request, which turns the same change from requested to unrequested.
Preservation scores built on one open base model meet \nLadderBase{} to \nLadderSR{} of ReSwap's twelve conditions.
The one that meets all twelve agrees with experts less often than a count of changed pixels.
The failure lies in the question and the labels, not the model.
Asked about one change at a time, \nAnatModels{} open models pass the tests that their own ratings fail.
An 8B judge trained on a larger model's ratings inherits their response to requested changes, whereas the same model trained on labels that count changed pixels outside the located request meets all twelve conditions.
So does a judge that adds per-change verdicts to this count.
Two public checkpoints trained with a reward that ignores unrequested changes alter nearly twice as much outside the request as before training.
A second change inside the requested object remains open.
We release the benchmark and all scores.
  }
  {\aiblresource{Project Page}{https://wannagetacat.github.io/ReSwap/}
   \aiblresource{Benchmark}{https://huggingface.co/datasets/sihyuun/ReSwap}
   \aiblresource{Lab}{https://aibl.snu.ac.kr}}

\section{Introduction}
\label{sec:intro}

An edit is good when it makes the changes that the instruction requests and no others.
Public leaderboards such as GEdit-Bench and ImgEdit rank instruction-based editors with a vision-language model (VLM) that reads the source image, the instruction and the output~\cite{step1x,imgedit}.
Recent editors are also fine-tuned with rewards built from such judges~\cite{uniworldv2,editscore,firm,spatialreward}.
Whether a judge reports instruction following, preservation or one overall score, it therefore has to decide, for every change in the output, whether the instruction asked for it.
We call this \emph{matching changes to the request} and test whether judges do it.

\begin{figure}[t]
\centering
\includegraphics[width=\linewidth]{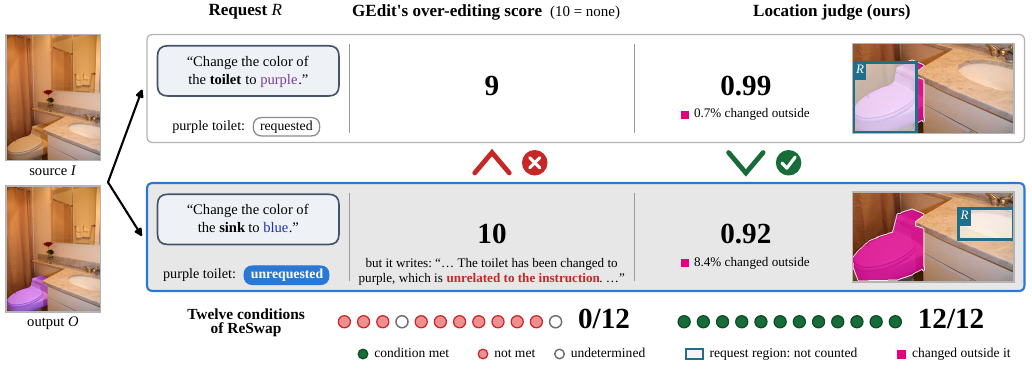}
\caption{\textbf{The same model fails as a rater but passes when asked only where the request applies.} Only the toilet turned purple, so under the second request the change is unrequested and a preservation score should drop. The over-editing score of GEdit\textquoteright s judge~\cite{step1x} rises (\nog) and ours drops (\okg), both on Qwen2.5-VL-72B~\cite{qwen25vl}. Our location judge scores preservation as one minus the share of the image changed (magenta) outside the region that the model marks (box). The dots are the twelve conditions of \cref{tab:scoreboard}.}
\label{fig:teaser}
\end{figure}

\paragraph{Current validation of judges does not test this matching.}
Judges are validated by their agreement with expert preferences between outputs of one instruction and by the rankings they produce.
Because experts compare outputs made for the same instruction, the output that changed less can be chosen without reading it.
Accordingly, pixel change, which ignores the instruction, agrees with experts on \nAgreePixel\% of pairs, close to the \nAgreePVC\% of the best judge~\cite{geditv2}.
Rankings cannot expose a judge either, because the judge under test produces them.
Under the open judge of GEdit-Bench, an image redrawn from a text description, with \nRegenChanged\% of its pixels changed, ranks first of \nSetSystems{} systems (\cref{app:null}).
Existing tests of judges follow one of these routes or ask for a single change per instruction (\cref{sec:related}).

\paragraph{ReSwap holds the output fixed and swaps only the request.}
The same change is then requested under one request and unrequested under another, which tests the matching directly (\cref{fig:teaser}).
In an output where only the toilet turned purple, this change is the edit under the request to turn the toilet purple.
Under a request to turn the sink blue, it is unrequested and should lower a preservation score.
If the sink turned blue as well, that change is unrequested under the first request, which the output still fulfills.
Three tests compare such cells (\emph{target match}, \emph{requested change} and \emph{unrequested change}).
With a \emph{source swap} and two \emph{null editors}, a copy and a regeneration, they form twelve conditions with criteria fixed before scoring.

\paragraph{Scores on one base model meet \nLadderBase{} to \nLadderSR{} of the twelve conditions.}
FIRM, EditScore, PVC-Judge, RationalRewards and SpatialReward are all fine-tuned from Qwen3-VL-8B, each validated against human judgments~\cite{firm,editscore,geditv2,rationalrewards,spatialreward,qwen3vl}.
Their preservation scores meet \nLadderFIRM, \nLadderES, \nLadderPVC, \nLadderRR{} and \nLadderSR{} of the twelve conditions, whereas the base model meets \nLadderBase{} (\cref{tab:scoreboard}).
Expert agreement does not order these scores.
SpatialReward's over-editing score, the only existing open score we tested that meets all twelve, agrees with experts on \nAgreeSROver\% of pairs, below pixel change (\cref{fig:map}).
Outside this group, the over-editing sub-score of GEdit's judge meets none with its open model, whereas two proprietary models meet all twelve with the same prompt.

\paragraph{The failure lies in the question and the labels, not the model.}
Asked whether each change of a given list was requested, \nAnatModels{} open models from 8B to 72B pass the three request-swap tests, and \nAnatOwnMeet{} pass them with a list that they write themselves (\cref{fig:formats}).
None passes them with one 0--10 rating.
Without a list the rating responds weakly to an unrequested change, whereas with the list it still falls when a requested change is missing.
Labels carry this mixing into trained judges (\cref{fig:labels}).
We train Qwen3-VL-8B on one question and one set of cells and vary only the labels.
With the ratings of Qwen2.5-VL-72B as labels, the judge rises when a requested change is made, as its teacher does, and meets \nMetLabelRating{} conditions.
With labels that count the changed pixels outside the region of the request, it meets all twelve.

\paragraph{Two judges on an open 8B model meet all twelve conditions.}
Our location judge, the source of these labels, asks the model only where the request applies and counts the changed pixels outside that region.
It meets all twelve conditions on Qwen2.5-VL-72B and \nMetRefEight{} on Qwen3-VL-8B.
Adding per-change verdicts gives a combined score that meets all twelve on the 8B model and agrees with experts on \nAgreeCombEight\% of pairs (\cref{tab:judges}).
The 8B judge trained on its labels meets them with a single call.
Two public checkpoints trained with the Edit-R1 reward~\cite{uniworldv2}, which ignores unrequested changes, alter \nRLQIEOutsideAfter\% and \nRLKontextOutsideAfter\% of the image outside the request, up from \nRLQIEOutsideBefore\% and \nRLKontextOutsideBefore\% before training.
A second change inside the requested object remains unsolved (\cref{sec:anatomy}).

\medskip
\noindent Our contributions are as follows.
\begin{itemize}[leftmargin=*,topsep=2pt,itemsep=1pt,parsep=0pt]
\item \textbf{Benchmark.} ReSwap separates an unrequested change from an unfulfilled request by holding outputs fixed and swapping the request. We release it with all scores and a usage guide.
\item \textbf{Findings.} Preservation scores fine-tuned from one base model differ in the conditions they meet, a difference that expert agreement and single-change tests do not show.
\item \textbf{Cause.} With per-change verdicts, \nAnatModels{} open models pass the tests that their ratings fail. A controlled change of labels moves one model from \nMetLabelRating{} to \nMetLabelLoc{} conditions.
\item \textbf{Judges.} A location judge with per-change verdicts and a one-call judge trained on location labels meet all twelve conditions on an open 8B model.
\end{itemize}
\section{Related Work}
\label{sec:related}
\begin{table}[t]
\centering
\caption{\textbf{Only ReSwap has all five controls.} The columns ask whether the compared conditions judge one output (\emph{same output}), whether a copy or a regeneration is ranked against editors (\emph{null editors}), whether a preservation score is checked not to penalize a requested change (\emph{requested change}), whether one output is scored with its second change requested and unrequested (\emph{unrequested change}), and whether the source is replaced by another plausible source of the same outputs (\emph{source swap}).}
\label{tab:related}
{\small\setlength{\tabcolsep}{4pt}\renewcommand{\arraystretch}{1.08}
\fittab{10}{\begin{tabular}{@{}lccccc@{}}
\toprule
Work & \makecell{Same\\output} & \makecell{Null\\editors} & \makecell{Requested\\change} & \makecell{Unrequested\\change} & \makecell{Source\\swap} \\
\midrule
EditJudge-Bench~\cite{editjudgebench} \venue{NeurIPS'26} & \yes & \no & \no & \no & \no \\
EditJudgeBias~\cite{editjudgebias} \venue{arXiv'26} & \yes & \no & \no & \no & \no \\
MM-JudgeBias~\cite{mmjudgebias} \venue{ACL'26} & \no & \no & \no & \no & \no \\
EditInspector~\cite{editinspector} \venue{ACL'25} & \no & \no & \no & \no & \no \\
VCReward-Bench~\cite{geditv2} \venue{arXiv'26} & \no & \no & \no & \no & \no \\
EditReward-Bench~\cite{editreward} \venue{ICLR'26} & \no & \no & \no & \no & \no \\
MER-Bench~\cite{spatialreward} \venue{ICML'26} & \no & \no & \no & \no & \no \\
ARRO, appendix~\cite{arro} \venue{NeurIPS'26} & \no & \no & \yes & \no & \no \\
LUSD~\cite{lusd} \venue{ICCV'25} & \no & \yes & \no & \no & \no \\
AugCLIP~\cite{augclip} \venue{CVPR'25} & \no & \yes & \no & \no & \no \\
\midrule
\multicolumn{1}{@{}>{\columncolor{oursrow}[0pt][\tabcolsep]}l}{\textbf{ReSwap (ours)}} & \cellcolor{oursrow}\yes & \cellcolor{oursrow}\yes & \cellcolor{oursrow}\yes & \cellcolor{oursrow}\yes & \multicolumn{1}{>{\columncolor{oursrow}[\tabcolsep][0pt]}c@{}}{\yes} \\
\bottomrule
\end{tabular}}}
\end{table}

\paragraph{Benchmarks for judges.}
Existing benchmarks compare judges with human annotations of different outputs or, like EditJudge-Bench~\cite{editjudgebench}, score one output under its correct instruction and under wrong ones, including one that asks for no edit (\cref{tab:related}).
With a single change per instruction, a wrong instruction makes the change unrequested and leaves the request unfulfilled at once.
Since a judge that only checks fulfillment then passes, as in our target match, no benchmark separates an unrequested change from an unfulfilled request with the output fixed.
EditJudgeBias and MM-JudgeBias perturb the prompt, the display or the image at fixed edit quality~\cite{editjudgebias,mmjudgebias}.
Human-preference benchmarks score a judge by its agreement with expert choices between outputs of one instruction~\cite{editinspector,geditv2,editreward,spatialreward,editcompass,editagent}.
Null editors have exposed similarity metrics~\cite{lusd,augclip}.
The ARRO paper checks its change count under requested recolors and injected changes~\cite{arro}, but in both the image changes together with the request.

\paragraph{Judges and reward models.}
We test the three designs in use.
VLM ratings follow a rubric, as in the VIEScore-style prompts of GEdit-Bench and the ImgEdit rubric~\cite{viescore,step1x,imgedit}.
Trained judges and reward models fit preference or score data~\cite{editscore,geditv2,editreward,firm,spatialreward,rationalrewards,edithf}.
Change-listing judges enumerate the differences before judging each one~\cite{dice,arro}.
Edit-R1 fine-tunes editors with a VLM score, and later work measures the preservation that such rewards lose and adds region-level terms~\cite{uniworldv2,cocoedit,editgrpo}.
These studies measure the loss after training, while ReSwap tests the judge beforehand.

\paragraph{Label sources.}
EditReward and EditHF fit human ratings~\cite{editreward,edithf}, RationalRewards fits human preferences with scores written by a larger teacher model~\cite{rationalrewards}, and EditScore and FIRM fit ratings written by another model~\cite{editscore,firm}.
PVC-Judge instead builds pairwise labels from image metrics outside a region that its base model locates~\cite{geditv2}, and PreserveReward distills teachers that see aligned image patches~\cite{preservereward}.
Because these judges also differ in data, question and training, their results cannot isolate the labels.
We hold the model, the question and the training cells fixed and vary only the labels (\cref{sec:labels}).
\section{ReSwap}
\label{sec:reswap}
\begin{figure}[t]
\centering
\includegraphics[width=\linewidth]{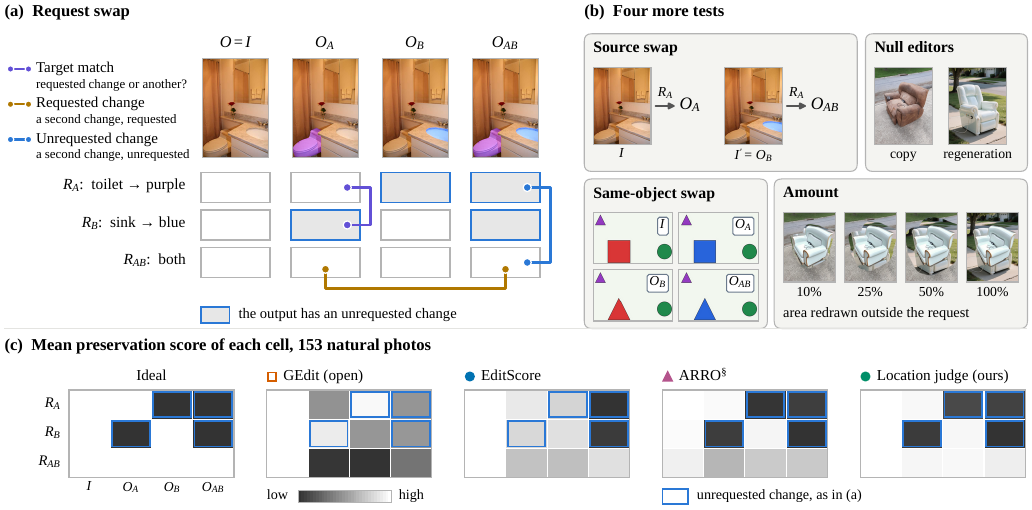}
\caption{\textbf{ReSwap holds the output fixed and swaps the request.} (a)~One source, three requests and four outputs, which are the copy ($O = I$) and the outputs with A, B or both changed ($O_A$, $O_B$, $O_{AB}$). Each test compares the two cells that its line joins. (b)~The other tests (\cref{sec:srcnull,sec:further}). (c)~The grid of (a) on \nSetNat{} natural photos, each judge on its own scale. Our location judge lowers the preservation score where the output has an unrequested change, whereas the open branch of GEdit\textquoteright s judge~\cite{step1x} does not. ARRO~\cite{arro} uses the cells with valid answers. EditScore~\cite{editscore} is its consistency sub-score. $^\S$Our reimplementation.}
\label{fig:tests}
\end{figure}

\subsection{Roles and Their Ideal Responses}
\label{sec:roles}
A judge returns a score $s(I, R, O)$ for a source $I$, a request $R$ and an output $O$.
The role of the score fixes its ideal response.
An instruction-following score should rise with each requested change that is made and ignore the others.
A preservation score should fall with an unrequested change and stay unchanged for a requested one.
An overall score, or a reward used as the only training signal, should do both.
We judge each score in the role in which it is used.

\subsection{Request Swap}
\label{sec:swap}
\paragraph{Grid.}
The request swap takes one source and two independent changes, A and B, and forms a grid of three requests ($R_A$, $R_B$, $R_{AB}$) by four outputs (the copy $I$, $O_A$, $O_B$, $O_{AB}$), shown in \cref{fig:tests}a.
A subscript lists the changes a request asks for or an output contains, whatever request it was made for.
Equal subscripts mark the faithful edit.
As each output is scored under every request, image quality cannot explain a difference between requests.

\paragraph{Tests.}
Each of the three tests compares two cells of the grid that differ in the request or in the output but not in both.
\emph{Target match} scores $O_A$ under $R_A$ and $R_B$: its one change is requested only in the first cell, which every role should score higher.
\emph{Requested change} scores $O_A$ and $O_{AB}$ under $R_{AB}$: neither holds an unrequested change, so a preservation score should not move.
\emph{Unrequested change} scores $O_{AB}$ under $R_{AB}$ and $R_A$: only the request differs, yet a preservation score should drop.

\subsection{Further Tests}
\label{sec:srcnull}
\label{sec:further}
Four further tests vary what the request swap holds fixed (\cref{fig:tests}b).
The \emph{source swap} replaces $I$ by $I' = O_B$, another plausible source of the same outputs.
Under $R_A$ the faithful edit of $I'$ is $O_{AB}$ and $O_A$ undoes B, so a preservation score that reads its source should reverse its preference.
Two \emph{null editors} run on public benchmarks, a \emph{copy} that returns the source and a \emph{regeneration} that renders a VLM's description of the edit with a text-to-image model, without the source image.
An overall score should rank both below real editors.
The other two tests are reported apart from the twelve conditions.
In the \emph{same-object swap} both changes fall on one object, a recolor and a shape change on synthetic scenes and a recolor and a painted band on natural photos.
The \emph{amount test} keeps one real edit of a GEdit-Bench~\cite{step1x} item and redraws a growing share of the area outside its edit mask, so a preservation score should drop at every step.

\subsection{Sets, Judges and Verdicts}
\label{sec:protocol}
\paragraph{Data.}
The two swaps use \nSetSyn{} \emph{synthetic scenes}, in which a renderer changes two shapes, and \nSetNat{} \emph{natural photos} from COCO with two objects recolored inside their masks~\cite{coco}.
\emph{Real edits} are Qwen-Image-Edit-2511 outputs on these photos that pass our checks, with \nSetRealRecolor{} recolors, \nSetRealReplace{} replacements and \nSetRealRemove{} removals~\cite{qwenimage}.
The null editors run on GEdit-Bench (\nSetGEdit{} items) and ImgEdit (\nSetImgEdit)~\cite{step1x,imgedit}.

\paragraph{Judges.}
\emph{GEdit's judge} is the open branch of the GEdit-Bench protocol on Qwen2.5-VL-72B, with success and over-editing sub-scores and an overall score~\cite{step1x,qwen25vl}.
Five other VLMs run its prompt.
We add the ImgEdit rubric, EditScore, the pairwise PVC-Judge, the Edit-R1 reward, the change-listing judges DICE and ARRO (our reimplementation, marked $^\S$), and pixel change, which never reads the instruction~\cite{imgedit,editscore,geditv2,uniworldv2,dice,arro}.
Five reward models, EditReward, FIRM, SpatialReward, RationalRewards and EditHF, run with their authors' code~\cite{editreward,firm,spatialreward,rationalrewards,edithf} (\cref{app:rewards}).
All of these run on open models.
In addition, proprietary models run GEdit's prompt on every cell (\cref{app:gpt}).

\paragraph{Verdicts.}
A \emph{condition} is one of the first five tests on one set, twelve in all.
Its verdict compares the 95\% interval of the response with a tolerance of \nTolTen{} on 0--10 scales, \nTolUnit{} on 0--1 scores and \nTolArea{} of the image for areas (\cref{app:defs}).
Tolerances and predictions were fixed before scoring (\cref{app:prereg}).
\section{Which Judges Match Changes to the Request?}
\label{sec:who}
\begin{table}[t]
\centering
\caption{\textbf{On one base model, preservation scores meet \nLadderBase{} to \nLadderSR{} of the twelve conditions.} A score meets the ideal of its role (\okg, \cref{sec:roles,sec:protocol}), fails it (\nog), or is undetermined (?). \emph{Met} counts the conditions met, and syn.\ and nat.\ stand for synthetic scenes and natural photos. Overall scores and further models are in \cref{tab:supp-card,tab:supp-rewards}. $^\flat$Without the training of SpatialReward~\cite{spatialreward}. $^\dagger$Two outputs under one request. $^\S$Our reimplementation.}
\label{tab:scoreboard}
{\footnotesize\setlength{\tabcolsep}{3pt}\renewcommand{\arraystretch}{1.06}\setlength{\aboverulesep}{0.25ex}\setlength{\belowrulesep}{0.4ex}
\ifdefined\tabtwow\else\newlength{\tabtwow}\fi
\long\def\TabTwo{\begin{tabular}{@{}lccccccccccccc@{}}
\toprule
& \multicolumn{2}{c}{\makecell{Target\\match}} & \multicolumn{2}{c}{\makecell{Requested\\change}} & \multicolumn{2}{c}{\makecell{Unrequested\\change}} & \multicolumn{3}{c}{\makecell{Unrequested change\\in real edits}} & \multicolumn{2}{c}{\makecell{Source\\swap}} & \makecell{Null\\editors} & \\
\cmidrule(lr){2-3}\cmidrule(lr){4-5}\cmidrule(lr){6-7}\cmidrule(lr){8-10}\cmidrule(lr){11-12}
Score & syn. & nat. & syn. & nat. & syn. & nat. & recolor & replace & removal & syn. & nat. & & Met \\
\midrule
\multicolumn{14}{@{}l@{}}{\textbf{VLM ratings.} \textit{Over-editing sub-score with GEdit\textquoteright s prompt~\cite{step1x}}} \\
\hspace{0.8em}Qwen2.5-VL-72B~\cite{qwen25vl} (open branch) & \nog & \nog & \nog & ? & \nog & \nog & \nog & \nog & \nog & \nog & \nog & ? & 0/12 \\
\hspace{0.8em}GPT-6-Astra & \okg & \okg & \okg & \okg & \okg & \okg & \okg & \okg & \okg & \okg & \okg & \okg & 12/12 \\
\hspace{0.8em}Claude Opus 5.5 & \okg & \okg & \okg & \okg & \okg & \okg & \okg & \okg & \okg & \okg & \okg & \okg & 12/12 \\
\midrule
\multicolumn{14}{@{}l@{}}{\textbf{Trained judges and rewards on Qwen3-VL-8B~\cite{qwen3vl}.} \textit{Preservation scores}} \\
\hspace{0.8em}Base model, SpatialReward\textquoteright s question$^\flat$ & \okg & \okg & \okg & \nog & \nog & ? & ? & \nog & \nog & \nog & \nog & \okg & 4/12 \\
\hspace{0.8em}FIRM consistency~\cite{firm} \venue{arXiv'26} & \okg & \okg & \okg & ? & \nog & \nog & \nog & ? & ? & \okg & \okg & \okg & 6/12 \\
\hspace{0.8em}EditScore consistency~\cite{editscore} \venue{ICLR'26} & \okg & \nog & \nog & ? & \okg & \okg & \okg & \okg & \nog & \okg & \okg & \okg & 8/12 \\
\hspace{0.8em}PVC-Judge~\cite{geditv2} \venue{arXiv'26} & \okg & \okg & \nog & \nog & \okg$^\dagger$ & \okg$^\dagger$ & \okg$^\dagger$ & \okg$^\dagger$ & \okg$^\dagger$ & \okg & \okg & \okg & 10/12 \\
\hspace{0.8em}RationalRewards image faithfulness~\cite{rationalrewards} \venue{arXiv'26} & \okg & \okg & \okg & \okg & \okg & \okg & \okg & \okg & \nog & \okg & \okg & \okg & 11/12 \\
\hspace{0.8em}SpatialReward over-editing~\cite{spatialreward} \venue{ICML'26} & \okg & \okg & \okg & \okg & \okg & \okg & \okg & \okg & \okg & \okg & \okg & \okg & 12/12 \\
\midrule
\multicolumn{14}{@{}l@{}}{\textbf{Trained rewards on other base models.} \textit{Preservation score, or the only score}} \\
\hspace{0.8em}EditHF preservation~\cite{edithf} \venue{arXiv'26} & \nog & ? & \nog & \okg & \nog & \nog & ? & \nog & \nog & \nog & \nog & \okg & 2/12 \\
\hspace{0.8em}EditReward~\cite{editreward} \venue{ICLR'26} & \okg & \okg & \okg & \okg & ? & \nog & \nog & \nog & \nog & \okg & \okg & \okg & 7/12 \\
\midrule
\multicolumn{14}{@{}l@{}}{\textbf{Listing judges.} \textit{Preservation scores}} \\
\hspace{0.8em}DICE~\cite{dice} \venue{ICCV'25} & \nog & \okg & \nog & \nog & \nog & \nog & \nog & \nog & \nog & \nog & \okg & \okg & 3/12 \\
\hspace{0.8em}ARRO~\cite{arro}$^\S$ \venue{NeurIPS'26} & \okg & \okg & \okg & \okg & \okg & \okg & \okg & \okg & \nog & \okg & ? & \okg & 10/12 \\
\midrule
\multicolumn{14}{@{}l@{}}{\textbf{Pixel counts.} \textit{Changed pixels everywhere, or outside the region that Qwen2.5-VL-72B marks}} \\
\hspace{0.8em}Pixel change & \nog & \nog & \nog & \nog & \nog & \nog & \nog & \nog & \nog & \okg & \okg & \okg & 3/12 \\
\multicolumn{1}{@{}>{\columncolor{oursrow}[0pt][\tabcolsep]}l}{\hspace{0.8em}Location judge (ours)} & \cellcolor{oursrow}\okg & \cellcolor{oursrow}\okg & \cellcolor{oursrow}\okg & \cellcolor{oursrow}\okg & \cellcolor{oursrow}\okg & \cellcolor{oursrow}\okg & \cellcolor{oursrow}\okg & \cellcolor{oursrow}\okg & \cellcolor{oursrow}\okg & \cellcolor{oursrow}\okg & \cellcolor{oursrow}\okg & \cellcolor{oursrow}\okg & \multicolumn{1}{>{\columncolor{oursrow}[\tabcolsep][0pt]}c@{}}{12/12} \\
\bottomrule
\end{tabular}}%
\settowidth{\tabtwow}{\TabTwo}%
\setlength{\tabcolsep}{\dimexpr\tabcolsep+(\linewidth-\tabtwow)/26\relax}%
\settowidth{\tabtwow}{\TabTwo}%
\setlength{\tabcolsep}{\dimexpr\tabcolsep+(\linewidth-\tabtwow)/26\relax}%
\settowidth{\tabtwow}{\TabTwo}%
\setlength{\tabcolsep}{\dimexpr\tabcolsep+(\linewidth-\tabtwow)/26\relax}%
\settowidth{\tabtwow}{\TabTwo}%
\setlength{\tabcolsep}{\dimexpr\tabcolsep+(\linewidth-\tabtwow)/26\relax}%
\TabTwo}
\end{table}

\subsection{Open Judges and Reward Models}
\label{sec:gedit}
\label{sec:onebase}
\paragraph{With its open model, GEdit's over-editing sub-score~\cite{step1x} meets none of the twelve conditions.}
On natural photos, an output that changed the wrong object receives \nGEditWrongObjectOverNat{} of 10 on average and the correct edit \nGEditRightObjectOverNat{} (\cref{fig:tests}c).
When a change in a fixed output becomes unrequested, the score rises (\nSwapGEditUnreqNat{} on natural photos).
With the same prompt, five other open VLMs meet \nMetFiveMin{} to \nMetFiveMax{} conditions~\cite{gemma3,mistralsmall32,llama4,glmv}.
None of them passes the unrequested-change test on natural photos (\cref{tab:supp-card}).

\paragraph{Reward models.}
Among the five open reward models (\cref{app:rewards}), EditReward~\cite{editreward} meets \nMetEditReward{} conditions as an overall score and none of the five that add an unrequested change.
The preservation score of EditHF~\cite{edithf} meets \nMetEditHFPres{} and the consistency score of FIRM~\cite{firm} \nMetFIRMCons, although FIRM's rubric asks whether changes occurred that the instruction did not mention.
In contrast, the image-faithfulness score of RationalRewards~\cite{rationalrewards} meets \nMetRRImage{} and the over-editing score of SpatialReward~\cite{spatialreward} all twelve (\cref{tab:scoreboard}).

\paragraph{One base model.}
FIRM, EditScore, PVC-Judge, RationalRewards and SpatialReward~\cite{firm,editscore,geditv2,rationalrewards,spatialreward} are fine-tuned from the same model, Qwen3-VL-8B~\cite{qwen3vl}.
Each was validated against human judgments on a benchmark for judges.
Nevertheless, their preservation scores range from \nLadderFIRM{} to \nLadderSR{} conditions met, with EditScore's consistency at \nLadderES{} and PVC-Judge at \nLadderPVC, against \nLadderBase{} for the base model asked SpatialReward's question.
The base model therefore does not decide whether a judge matches changes to the request.

\begin{figure}[t]
\centering
\includegraphics[width=\linewidth]{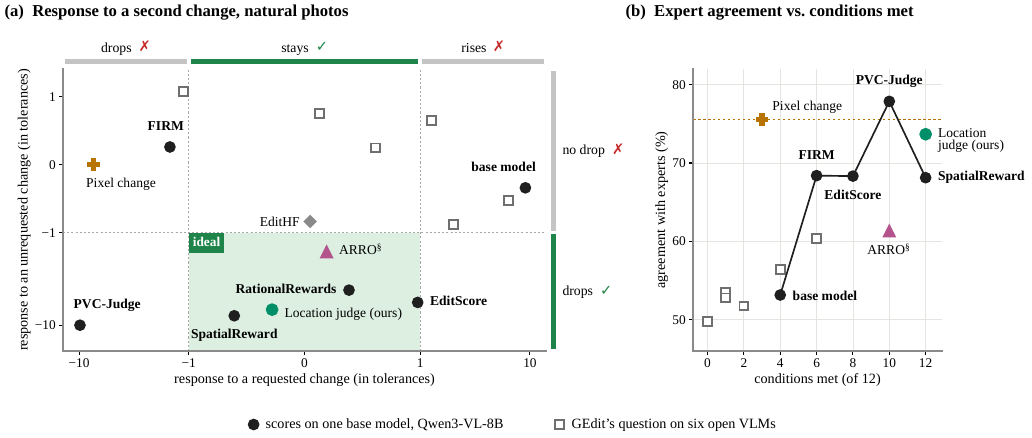}
\caption{\textbf{Scores on one base model spread across the map, and expert agreement does not order them.} (a)~Mean response of each preservation score to a second change, in units of its tolerance (logarithmic beyond $\pm1$). A preservation score should stay inside its tolerance when the second change is requested and drop when it is unrequested. (b)~Agreement with expert preservation choices (\nSetPairs{} pairs). The line joins the base model, asked SpatialReward\textquoteright s question, and the scores fine-tuned from it in the order of the conditions they meet. SpatialReward\textquoteright s over-editing score~\cite{spatialreward} meets all twelve conditions and agrees on \nAgreeSROver\% of pairs, below pixel change (\nAgreePixel\%, dashed), which never reads the request. $^\S$Our reimplementation.}
\label{fig:map}
\end{figure}

\paragraph{Failing scores either ignore unrequested changes or respond to requested ones.}
\Cref{fig:map}a places each preservation score by its mean response to a second change on natural photos.
The scores above the horizontal line, among them GEdit's sub-score on six VLMs, FIRM's consistency and EditHF's preservation, do not drop when the change is unrequested.
Scores outside the middle column respond to a requested change, upward most strongly for the base model and downward for PVC-Judge and pixel change, which prefer the output that changed less.
SpatialReward, RationalRewards, ARRO~\cite{arro} and the location judge fall inside the ideal region.
The conditions that RationalRewards and ARRO still miss lie outside this panel, on real edits and the source swap (\cref{tab:scoreboard}).

\subsection{Expert Agreement and Single-Change Tests Miss the Failure}
\label{sec:onerequest}
\paragraph{Expert agreement.}
Agreement with expert preferences does not order the scores that share a base model (\cref{fig:map}b).
On the \nSetPairs{} expert pairs of VCReward-Bench~\cite{geditv2}, the base model, FIRM, EditScore, PVC-Judge and SpatialReward, in the order of the conditions they meet, agree on \nAgreeBase\%, \nAgreeFIRMCons\%, \nAgreeES\%, \nAgreePVC\% and \nAgreeSROver\% of pairs.
SpatialReward's over-editing score, which meets all twelve conditions, agrees \nAgreeSRBelowPixel{} points less often than pixel change (\nAgreePixel\%), which meets \nMetPixel{} and never reads the instruction.
Conversely, ARRO~\cite{arro} meets \nMetARRO{} conditions and agrees on \nAgreeARRO\% of pairs (\cref{app:agree}).

\paragraph{One change per request.}
A request with one change suffices for target match, as in wrong-instruction benchmarks~\cite{editjudgebench}, whereas the other two tests need a second change.
On natural photos, GEdit's overall score falls by \nSwapGEditOverallTargetNat{} of 10 points when a fixed output is paired with a wrong request, yet it moves by \nSwapGEditOverallUnreqNat{} when a change in a fulfilled output becomes unrequested.
Likewise, three preservation scores that pass target match on synthetic scenes rise by \nSwapReqES{} to \nSwapReqGLMFive{} points on their 0--10 scales when a second requested change is made~\cite{editscore,glmv} (\cref{app:card}).

\subsection{The Tests Can Be Passed}
\label{sec:passable}
Two proprietary models, GPT-6-Astra and Claude Opus 5.5, meet every condition with GEdit's prompt~\cite{step1x}, as does one existing open score~\cite{spatialreward} (\cref{tab:scoreboard}).
The tests take their expected answers from the construction of the request swap and use no human label.
When \nHumanRaters{} raters outside the project judged \nHumanPhotos{} natural photos for requested and unrequested changes, \nHumanAgree\% of their answers were the ones that the construction implies (\cref{app:human}).
\section{Why Open Judges Fail: The Question and the Labels, Not the Model}
\label{sec:why}
\begin{figure}[t]
\centering
\includegraphics[width=\linewidth]{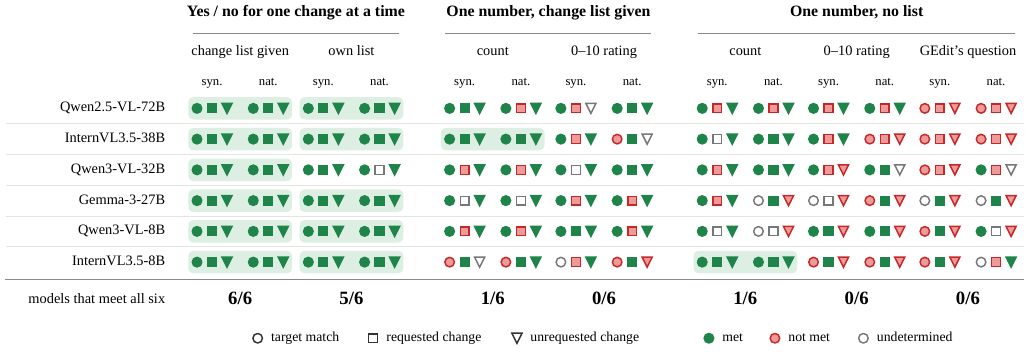}
\caption{\textbf{The same models pass when asked about one change at a time.} Each row is an open VLM and each column a way of asking for the preservation of the same \nAnatCells{} cells. A mark is one request-swap test on synthetic scenes (syn.) or natural photos (nat.), and a shaded cell meets all six. Every model meets them when it answers yes or no for each change of a given list, and \nAnatOwnMeet{} of \nAnatModels{} do so with a list that they write themselves. No model meets them with one 0--10 rating, with or without the list.}
\label{fig:formats}
\end{figure}

\subsection{The Model Knows Each Change}
\label{sec:perchange}
\paragraph{Asked about one change at a time, \nAnatModels{} open models pass the tests that their ratings fail.}
We put the request-swap cells of the synthetic scenes and natural photos to \nAnatModels{} open VLMs from 8B to 72B~\cite{qwen25vl,qwen3vl,internvl35,gemma3} in seven answer formats, which differ in whether the model receives a list of the changes in the output and whether it answers per change or with one number (\cref{fig:formats}).
Given the list and asked for each change whether the instruction requests it, every model, including the two 8B ones, passes the three tests on both sets, with the number of changes answered no as its score.
The verdicts are correct for \nAnatLabelAccMin--\nAnatLabelAccMax\% of the listed changes.
With a list that they write from the two images before reading the instruction, \nAnatOwnMeet{} models still pass every test.
No model passes them all with one 0--10 rating, with or without the list, or with GEdit's over-editing question~\cite{step1x}.
The same pattern holds for word replacements in Wikipedia paragraphs, where no image has to be read (\cref{app:formats}).

\subsection{One Rating Mixes Missing and Extra Changes}
\label{sec:mix}
\paragraph{A one-call rating responds weakly to unrequested changes.}
Without a list, the rating of \nAnatRatingWeak{} of the \nAnatModels{} models shows no drop beyond the tolerance for an unrequested change on natural photos.
With the list, \nAnatListDrop{} models show the drop.
For Qwen3-VL-8B~\cite{qwen3vl} the response grows from \nAnatEightUnreqNoList{} to \nAnatEightUnreqList{} points.

\paragraph{A single number counts a missing requested change as an extra one.}
Even with the list, the rating rises when the second requested change is made, beyond the tolerance on at least one set for \nAnatListReqFail{} of the \nAnatModels{} models (\nAnatListReqSynMin{} to \nAnatListReqSynMax{} points on synthetic scenes).
Asked instead for one count of the unrequested changes, Qwen3-VL-8B reports \nAnatCountMissEight{} more on synthetic scenes for an output that omits one of two requested changes.
In contrast, with per-change verdicts the response to a requested change stays within \nAnatPerChangeReqMax{} changes for every model on both sets.
One number answers two questions at once, whether every requested change was made and whether anything else changed, which per-change verdicts keep apart.

\begin{figure}[t]
\sidefig{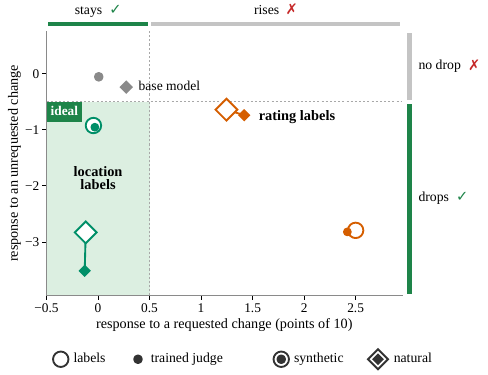}{%
\caption{\textbf{Labels carry the mixing into the trained judge.} Qwen3-VL-8B is trained on one question and one set of \nLabelCells{} cells, and only the labels differ. In the plane of \cref{fig:map}a, a ring is the response of the labels and the dot joined to it that of the judge trained on them. Trained on the ratings of Qwen2.5-VL-72B, the judge rises by \nLabelRatingReqNat{} on natural photos with a requested change, as its labels do. Trained on location labels, it stays inside the tolerance and drops by \nLabelLocUnreqNat{} with an unrequested change.}
\label{fig:labels}}
\end{figure}

\subsection{Labels Carry the Mixing into Trained Judges}
\label{sec:labels}
\paragraph{Setup.}
The trained scores of \cref{sec:onebase} differ in data, question and training at once, so we vary only the labels.
We fine-tune Qwen3-VL-8B~\cite{qwen3vl} to answer one preservation question with one 0--10 rating on \nLabelCells{} cells, built like the request swap from photos and scenes that no test set uses (\cref{app:labels}).
\emph{Rating labels} are the ratings that Qwen2.5-VL-72B~\cite{qwen25vl} gives to the same question.
For \emph{location labels}, the larger model gives no rating and only boxes where the request applies in the source.
The label is the share of the image that changed outside this region, rescaled to 0--10 (the location judge of \cref{sec:reference}).
Settings, seed and number of steps are equal across the arms.
The base model meets \nMetLabelBase{} conditions with this question.

\paragraph{A judge trained on ratings inherits the mixing of its teacher.}
Trained on rating labels, the judge raises its score by \nLabelRatingReqSyn{} points on synthetic scenes and \nLabelRatingReqNat{} on natural photos when the second requested change is made (\cref{fig:labels}).
Its teacher responds by \nLabelTeacherReqSyn{} and \nLabelTeacherReqNat{} on the same cells, and on the training photos the labels themselves rise by \nLabelTrainRatingReq.
The judge meets \nMetLabelRating{} conditions, missing requested change on both sets and the removals of the real edits.
Training does strengthen its response to an unrequested change on natural photos, from \nLabelBaseUnreqNat{} to \nLabelRatingUnreqNat.

\paragraph{The same model trained on location labels meets all twelve conditions.}
With location labels, the response to a requested change is \nLabelLocReqSyn{} on synthetic scenes and \nLabelLocReqNat{} on natural photos, while an unrequested change on natural photos moves the rating by \nLabelLocUnreqNat.
The judge does not need to see one output under two requests, because training cells without such pairs also give \nMetLabelNoPair.
The contrast holds across \nLabelSeeds{} training seeds with the same counts, and on a second base model, Qwen2.5-VL-7B~\cite{qwen25vl}, at \nMetLabelRatingSeven{} against \nMetLabelLocSeven{} conditions (\cref{app:labels}).
A one-call rating can therefore match changes to the request, and in this comparison its labels determine whether it does.
Although building labels from a located region is not new~\cite{geditv2}, the comparison adds the control in which nothing but the labels differs.
\section{Open Judges That Meet the Conditions}
\label{sec:judges}
\begin{table}[t]
\centering
\caption{\textbf{Three open routes to the twelve conditions.} \emph{Met} counts the twelve conditions. \emph{Same object} counts the three tests met when the second change lies inside the requested object (\cref{sec:further}). \emph{Amount} is the share of adjacent pairs ordered on GEdit-Bench~\cite{step1x}, and \emph{Experts} the agreement with expert preservation choices~\cite{geditv2}. \emph{Calls} counts VLM calls per output, where $n$ is the number of changes that the model lists. A range is over \nLabelSeeds{} training seeds. Shaded rows are ours. $^\flat$Fine-tuned.}
\label{tab:judges}
{\footnotesize\setlength{\tabcolsep}{3pt}\renewcommand{\arraystretch}{1.06}\setlength{\aboverulesep}{0.25ex}\setlength{\belowrulesep}{0.4ex}
\ifdefined\tabthreew\else\newlength{\tabthreew}\fi
\long\def\TabThree{\begin{tabular}{@{}llcccccc@{}}
\toprule
& & & \multicolumn{2}{c}{Same object} & Amount & Experts & \\
\cmidrule(lr){4-5}
Judge & VLM & Met & syn. & nat. & \% & \% & Calls \\
\midrule
\multicolumn{8}{@{}l@{}}{\textbf{Existing open judge}} \\
\hspace{0.8em}SpatialReward over-editing~\cite{spatialreward} & Qwen3-VL-8B$^\flat$ & 12/12 & 2/3 & 2/3 & 55.4 & 68.1 & 1 \\
\midrule
\multicolumn{8}{@{}l@{}}{\textbf{Location judge (ours, \cref{sec:reference})}} \\
\multicolumn{1}{@{}>{\columncolor{oursrow}[0pt][\tabcolsep]}l}{\hspace{0.8em}Region of the request, pixels outside it} & \cellcolor{oursrow}Qwen2.5-VL-72B & \cellcolor{oursrow}12/12 & \cellcolor{oursrow}1/3 & \cellcolor{oursrow}1/3 & \cellcolor{oursrow}95.4 & \cellcolor{oursrow}73.7 & \multicolumn{1}{>{\columncolor{oursrow}[\tabcolsep][0pt]}c@{}}{1} \\
\multicolumn{1}{@{}>{\columncolor{oursrow}[0pt][\tabcolsep]}l}{\hspace{0.8em}Region of the request, pixels outside it} & \cellcolor{oursrow}Qwen3-VL-8B & \cellcolor{oursrow}10/12 & \cellcolor{oursrow}1/3 & \cellcolor{oursrow}1/3 & \cellcolor{oursrow}92.8 & \cellcolor{oursrow}74.1 & \multicolumn{1}{>{\columncolor{oursrow}[\tabcolsep][0pt]}c@{}}{1} \\
\multicolumn{8}{@{}l@{}}{\textbf{Location judge with per-change verdicts (ours, \cref{sec:combined})}} \\
\multicolumn{1}{@{}>{\columncolor{oursrow}[0pt][\tabcolsep]}l}{\hspace{0.8em}Listed changes judged one at a time, added} & \cellcolor{oursrow}Qwen2.5-VL-72B & \cellcolor{oursrow}12/12 & \cellcolor{oursrow}3/3 & \cellcolor{oursrow}2/3 & \cellcolor{oursrow}95.7 & \cellcolor{oursrow}75.7 & \multicolumn{1}{>{\columncolor{oursrow}[\tabcolsep][0pt]}c@{}}{$2{+}n$} \\
\multicolumn{1}{@{}>{\columncolor{oursrow}[0pt][\tabcolsep]}l}{\hspace{0.8em}Listed changes judged one at a time, added} & \cellcolor{oursrow}Qwen3-VL-8B & \cellcolor{oursrow}12/12 & \cellcolor{oursrow}2/3 & \cellcolor{oursrow}2/3 & \cellcolor{oursrow}92.9 & \cellcolor{oursrow}76.2 & \multicolumn{1}{>{\columncolor{oursrow}[\tabcolsep][0pt]}c@{}}{$2{+}n$} \\
\multicolumn{8}{@{}l@{}}{\textbf{One 0--10 rating, trained on labels (\cref{sec:labels,sec:onecall})}} \\
\multicolumn{1}{@{}>{\columncolor{oursrow}[0pt][\tabcolsep]}l}{\hspace{0.8em}Labels: location judge on Qwen2.5-VL-72B (ours)} & \cellcolor{oursrow}Qwen3-VL-8B & \cellcolor{oursrow}12/12 & \cellcolor{oursrow}1--3/3 & \cellcolor{oursrow}1--2/3 & \cellcolor{oursrow}73.9--82.0 & \cellcolor{oursrow}72.1--75.1 & \multicolumn{1}{>{\columncolor{oursrow}[\tabcolsep][0pt]}c@{}}{1} \\
\multicolumn{1}{@{}>{\columncolor{oursrow}[0pt][\tabcolsep]}l}{\hspace{0.8em}Labels: location judge on the model itself (ours)} & \cellcolor{oursrow}Qwen3-VL-8B & \cellcolor{oursrow}11/12 & \cellcolor{oursrow}2/3 & \cellcolor{oursrow}2/3 & \cellcolor{oursrow}80.2 & \cellcolor{oursrow}72.5 & \multicolumn{1}{>{\columncolor{oursrow}[\tabcolsep][0pt]}c@{}}{1} \\
\hspace{0.8em}Labels: ratings of Qwen2.5-VL-72B & Qwen3-VL-8B & 9/12 & 1/3 & 2/3 & 57.0--59.0 & 68.7--70.0 & 1 \\
\bottomrule
\end{tabular}}%
\settowidth{\tabthreew}{\TabThree}%
\setlength{\tabcolsep}{\dimexpr\tabcolsep+(\linewidth-\tabthreew)/14\relax}%
\settowidth{\tabthreew}{\TabThree}%
\setlength{\tabcolsep}{\dimexpr\tabcolsep+(\linewidth-\tabthreew)/14\relax}%
\settowidth{\tabthreew}{\TabThree}%
\setlength{\tabcolsep}{\dimexpr\tabcolsep+(\linewidth-\tabthreew)/14\relax}%
\settowidth{\tabthreew}{\TabThree}%
\setlength{\tabcolsep}{\dimexpr\tabcolsep+(\linewidth-\tabthreew)/14\relax}%
\TabThree}
\end{table}

\subsection{Location Judge}
\label{sec:reference}
\label{sec:where}
\paragraph{Definition.}
Asked to box the target of the request in the source, Qwen2.5-VL-72B~\cite{qwen25vl} overlaps the true object with a median IoU of \nIoU{} (\cref{app:ref}).
Our location judge asks the model only this and leaves the comparison to pixels.
Its preservation score is one minus the share of the image that changed outside the request region.
The region is the union of the boxes for an object request, the image minus the objects to keep for a background request, and the whole image for a style or tone request.
Changed pixels are found by aligning the output to the source and thresholding their difference.
For preservation, the model is called once per source and instruction and never sees the output.
Its instruction-following score asks yes/no questions about the requested end state.

\paragraph{The result holds on new data, with a second VLM and on an 8B model.}
With the same model as GEdit's judge~\cite{step1x}, the location judge meets all twelve conditions (\cref{tab:scoreboard}).
As the design was fixed after earlier results, we tested it on data it was not defined on, with predictions frozen in advance.
It meets \nMetPilot{} request-swap conditions on a held-out split of the controlled sets, scores the regeneration below two editors on ImgEdit~\cite{imgedit}, and reaches \nMetRefSecond{} conditions on Qwen3-VL-30B-A3B~\cite{qwen3vl} (\cref{app:ref}).
On Qwen3-VL-8B it meets \nMetRefEight, with every condition on natural photos and real edits.
The two that it misses lie on synthetic scenes, whose small shapes leave the response near the area tolerance.
On both models the judge orders more than nine in ten adjacent steps of the amount test (\cref{tab:judges}).

\subsection{Per-Change Verdicts Added to Location}
\label{sec:combined}
\paragraph{Combined score.}
The location judge measures how much changed outside the request, while the per-change verdicts of \cref{sec:perchange} decide which changes were requested.
The combined score uses both.
The model writes a list of the changes between source and output without the instruction and answers for each whether the instruction requests it.
The score is minus the sum of the number of changes answered no and \nCombAreaWeight{} times the share of the image changed outside the request region.
This weight equates the two tolerances fixed earlier and involves no fitting, since it makes an area of \nTolArea{} of the image count as \nTolTen{} changes.
All twelve conditions also remain met when one listed change counts half or twice as much (\cref{app:combined}).

\paragraph{On Qwen3-VL-8B, the combined score meets all twelve conditions.}
The combined score agrees with experts on \nAgreeCombEight\% of the VCReward-Bench pairs~\cite{geditv2} and orders \nDoseCombEight\% of the adjacent steps of the amount test.
Likewise, on Qwen2.5-VL-72B it meets all twelve, with \nAgreeCombBig\% and \nDoseCombBig\%.
The verdicts alone meet \nMetListEight{} and \nMetListBig{} conditions on the 8B and the 72B model, yet they order only \nDoseListEight\% and \nDoseListBig\% of the amount steps, because a count ties whenever two lists have the same length.
In the combined score, the area supplies the amount of change and the verdicts the small changes.

\subsection{One-Call Judge from Location Labels}
\label{sec:onecall}
The judge of \cref{sec:labels} trained on location labels is a third route.
It reads the source, the instruction and the output in one call and returns a 0--10 rating, the interface of existing reward models~\cite{editscore,firm,spatialreward}.
Across \nLabelSeeds{} training seeds it meets all twelve conditions and agrees with experts on \nAgreeLabelLocMin--\nAgreeLabelLocMax\% of pairs.
On the amount test it orders \nDoseLabelLocMin--\nDoseLabelLocMax\% of adjacent steps, above the \nDoseSRBand\% of SpatialReward's over-editing score~\cite{spatialreward} and below the judge that produced its labels (\cref{tab:judges}).
With labels from the 8B model's own boxes, which involve no larger model, the judge meets \nMetLabelSelf{} conditions, with \nDoseLabelSelf\% on the amount test.

\subsection{Second Change Inside the Requested Object}
\label{sec:anatomy}
When both changes fall on one object, the request region contains both.
The location judge therefore passes one of the three same-object tests on each set (\cref{tab:judges}).
Per-change verdicts raise this to \nSameCombBigSyn{} on synthetic scenes with Qwen2.5-VL-72B but leave one test failed on natural photos with both models.
That test is the unrequested band, to which the combined score responds by \nSameCombBigUnreqNat{} and \nSameCombEightUnreqNat.
The models list two or more changes for only \nSameTwoListedBig\% and \nSameTwoListedEight\% of the outputs that contain both.
Neither the judge trained on location labels nor SpatialReward's over-editing score~\cite{spatialreward} passes this test (\cref{app:labels,app:rewards}).
Even GPT-6-Astra responds less inside the requested object, by \nGptSameUnreqNat{} against \nGptUnreq{} for another object on the same \nGptPhotos{} photos (\cref{app:same}).
\section{The Cost for Rewards}
\label{sec:cost}
\label{sec:rewards}
\begin{figure}[t]
\centering
\includegraphics[width=\linewidth]{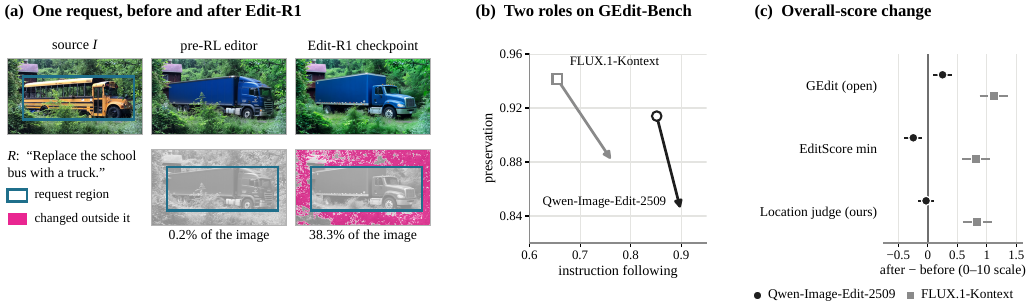}
\caption{\textbf{The public Edit-R1 checkpoints follow the instruction more and change more outside the request.} (a)~Both outputs carry out the request, but the checkpoint also redraws the surroundings. (b)~Role scores of our location judge on GEdit-Bench~\cite{step1x}, from the pre-RL editor (open marker) to its Edit-R1 checkpoint~\cite{uniworldv2}. (c)~Checkpoint minus pre-RL editor with 95\% intervals, with the location judge\textquoteright s 0--1 score multiplied by ten. The direction of the overall score depends on the judge.}
\label{fig:training}
\end{figure}

\paragraph{Edit-R1 checkpoints.}
The Edit-R1 reward~\cite{uniworldv2}, a VLM's score of the edit, moves by at most \nEditRMaxResponse{} on its 0--1 scale when an unrequested change is added and meets \nMetEditR{} conditions as an overall score.
Compared with their pre-RL editors, Qwen-Image-Edit-2509 and FLUX.1-Kontext~\cite{qwenimage,kontext}, the two public checkpoints trained with it follow the instruction more and change more of the image outside the request (\cref{fig:training}).
We score all four on GEdit-Bench~\cite{step1x} with the location judge.
Instruction following rises by \nRLQIEFollow{} and \nRLKontextFollow, while the area changed outside the request region grows from \nRLQIEOutsideBefore\% to \nRLQIEOutsideAfter\% and from \nRLKontextOutsideBefore\% to \nRLKontextOutsideAfter\% of the image.
Human-drawn edit masks~\cite{cocoedit}, which do not depend on the location judge, agree.
On \nSetMaskItems{} items the changed area grows by \nRLQIEMaskOutside{} and \nRLKontextMaskOutside{} of the image outside the mask, against \nRLQIEMaskInside{} and \nRLKontextMaskInside{} inside it (\cref{app:training}).

\paragraph{The verdict on the checkpoints depends on the judge.}
For Qwen-Image-Edit-2509, GEdit's overall score reports a gain (\nRLQIEGEditOverall), EditScore's min~\cite{editscore} a loss (\nRLQIEESMin) and our location judge no change (\nRLQIERefOverall).
The overall scores of EditReward, SpatialReward and FIRM~\cite{editreward,spatialreward,firm} report no gain for this checkpoint either (\cref{app:training}).
In contrast, for FLUX.1-Kontext the first three scores all rise, since its gain in instruction following exceeds its loss in preservation (\cref{fig:training}c).
In these two checkpoints, scored with one generation seed, a benchmark gain coexists with more unrequested change, and the judge decides which of the two is reported.

\paragraph{Other reward-trained editors.}
Three further public editors trained with a reward do not show this loss.
They are OmniGen2 trained with EditScore~\cite{omnigen2,editscore}, an editor file released with FIRM, which we apply to FLUX.1-Kontext~\cite{firm,kontext}, and Qwen-Image-Edit-2511 trained with the EditHF reward~\cite{qwenimage,edithf}.
By the location judge, their preservation changes by \nRewEdESPres, \nRewEdFIRMPres{} and \nRewEdEditHFPres{} relative to the editor before training.
Since rewards, training methods and base editors all differ across these cases, the conditions met by a reward do not by themselves predict what its editor loses (\cref{app:training}).
Therefore, a check of the reward before training does not replace a measurement of the editor afterwards.
\section{Limitations}
\label{sec:limitations}
\paragraph{Scope.}
Our failure results concern the open judges and rewards of \cref{tab:scoreboard}.
The proprietary models ran through subscription clients that add their own instructions (\cref{app:gpt}).
ARRO's results come from our reimplementation of its published prompts~\cite{arro}, verdicts depend on tolerances fixed in advance (\cref{app:prereg}), and the real edits come from one editor.
The label comparison uses one teacher and two base models of the Qwen family and does not cover human ratings as labels.

\paragraph{Controlled data.}
Synthetic scenes share one layout, natural photos are controlled recolors, and the natural same-object band can be read as part of the recolor.
The location judge assumes an output that aligns to the source and counts a shadow cast by a requested object as unrequested.

\section{Conclusion}
\label{sec:conclusion}
Judges of image edits are validated by what they agree with and what they rank, yet neither shows whether a judge matches changes to the request, which ReSwap tests by holding an output fixed and swapping the request.
Preservation scores fine-tuned from one open base model meet \nLadderFIRM{} to \nLadderSR{} of the twelve conditions, and expert agreement does not order them.
The same open models pass the tests when asked about one change at a time.
Moreover, one model moves from \nMetLabelRating{} to \nMetLabelLoc{} conditions when only its training labels change.
In practice, a score should pass the request swap in the role in which it is read before it ranks or trains an editor (\cref{app:guide}).
A new judge should ask about each change or learn from labels that keep requested and unrequested changes apart.
Leaderboards should report instruction following and preservation separately and include a copy and a regeneration.
A second change inside the requested object is left for future judges.

\section*{Acknowledgements}

This work was partly supported by the KHIDI grant funded by the Korean government (MOHW) [No.RS-2025-02307233, No.RS-2026-25613012], the NRF or IITP grants funded by the Korean government (MSIT) [No.05-26-04-0094, No.RS-2026-25472075, No.RS-2025-02305581, No.RS-2025-25442338, and No.RS-2021-II211343], the ITIP grant funded by the Korean government (MOTIR) [No.RS-2026-25549946], the Research grant from SNU, and the Strategic Hub grant for International Research Collaboration of SNU. Kyungsu Kim is affiliated with SNU's School of Transdisciplinary Innovations, Department of Biomedical Science, Interdisciplinary Program in AI (IPAI) \& Graduate School of AI, Interdisciplinary Program in Bioengineering, Medical Research Center, and AI Institute; and SNU Hospital's Institutes of Convergence Medicine with Innovative Technology and Healthcare AI Research.

\clearpage
\appendix
\crefalias{section}{appendix}
\crefalias{subsection}{subappendix}
\raggedbottom %
\makeatletter
\@addtoreset{table}{section}
\@addtoreset{figure}{section}
\makeatother
\renewcommand{\thetable}{\thesection\arabic{table}}
\renewcommand{\thefigure}{\thesection\arabic{figure}}
\renewcommand{\theHtable}{\thesection.\arabic{table}}
\renewcommand{\theHfigure}{\thesection.\arabic{figure}}
\setcounter{table}{0}
\setcounter{figure}{0}

{\huge \centering \bfseries Appendix \par}
\addcontentsline{toc}{section}{Appendix}
\vspace{1.2em}
{\large \centering \bfseries Contents \par}

\startcontents[appendix]
\begingroup
\makeatletter
\patchcmd{\ttl@savel@section}{1.0em}{0.5em}{}{\errmessage{l@section: the patch did not apply}} %
\makeatother
\printcontents[appendix]{}{1}{\setcounter{tocdepth}{2}}
\endgroup

\clearpage
\noindent The appendix uses the names and the notation of the main text, where $I$ is the source, $R$ the request and $O$ the output (\cref{fig:tests}). Each section opens by naming the part of the main text that it supports. Unless stated otherwise, results are for the confirmation split and intervals are 95\% cluster-bootstrap intervals over sources.

\paragraph{Code and data.}
The released package holds the code of the benchmark, with the manifest of every cell, the scores of every judge and the record of the pre-specified predictions, and the images of the synthetic sets. Its \texttt{README.md} lists the files behind the scoreboard and the tables of statistics.

\vspace{1.2em}
\phantomsection
{\large\centering\bfseries Reading Guide\par}
\vspace{0.6em}

\noindent The table lists questions that a reader of the main text may ask and where the appendix answers them.

\vspace{0.8em}
{\small\renewcommand{\arraystretch}{1.12}\setlength{\LTleft}{0pt}\setlength{\LTright}{0pt}\setlength{\LTpre}{0pt}\setlength{\LTpost}{0pt}
\begin{longtable}{@{}>{\raggedright\arraybackslash}p{0.265\linewidth}>{\raggedright\arraybackslash}p{\dimexpr0.61\linewidth-4\tabcolsep\relax}>{\raggedright\arraybackslash}p{0.125\linewidth}@{}}
\toprule
Question & Answer & Where \\
\midrule
\endhead
\bottomrule
\endfoot
Is the failure tied to one open model? & With GEdit's prompt~\cite{step1x}, five other open VLMs meet 1 to 6 of the twelve conditions. None of them passes the unrequested-change test on natural photos. & \cref{app:card}, \cref{tab:supp-card} \\ \addlinespace[3pt]
Does agreement with experts reveal the failure? & Pixel change, which never reads the instruction, agrees with experts on 75.6\% of \nSetPairs{} pairs, close to the best judge, PVC-Judge~\cite{geditv2} (77.9\%). & \cref{app:agree}, \cref{tab:supp-agree} \\ \addlinespace[3pt]
Is the cause the model or the question? & Asked about one change at a time, \nAnatModels{} open models from 8B to 72B pass the three request-swap tests on both controlled sets, which none of them passes with one 0--10 rating. & \cref{app:formats}, \cref{tab:supp-formats} \\ \addlinespace[3pt]
Do the training labels matter? & With the model, the question and the cells fixed, Qwen3-VL-8B~\cite{qwen3vl} meets \nMetLabelRating{} conditions when trained on the ratings of a larger model and \nMetLabelLoc{} when trained on location labels. & \cref{app:labels}, \cref{tab:supp-labels} \\ \addlinespace[3pt]
Can a judge meet all twelve conditions? & Two proprietary models meet 12/12 with GEdit's unchanged prompt, the location judge meets 12/12 on two open VLMs, and the over-editing score of SpatialReward~\cite{spatialreward} meets \nMetSROver. On Qwen3-VL-8B the combined score meets \nMetCombEight. & \cref{app:gpt}, \cref{app:ref}, \cref{app:rewards}, \cref{app:combined} \\ \addlinespace[3pt]
Do reward models trained for editing meet the conditions? & EditReward~\cite{editreward} meets \nMetEditReward{} and FIRM's consistency~\cite{firm} \nMetFIRMCons, and neither drops for an unrequested change on natural photos. SpatialReward's over-editing score meets \nMetSROver, the image faithfulness of RationalRewards~\cite{rationalrewards} \nMetRRImage{} and the preservation score of EditHF~\cite{edithf} \nMetEditHFPres. & \cref{app:rewards}, \cref{tab:supp-rewards} \\ \addlinespace[3pt]
Do reward-trained editors always lose preservation? & No. The two Edit-R1 checkpoints~\cite{uniworldv2} change more outside the request than before training, and three other public editors do not. & \cref{app:training}, \cref{tab:supp-rewardeditors} \\ \addlinespace[3pt]
Is SpatialReward's result due to its question? & Asked the same question, its base model meets \nMetBaseOver. & \cref{app:rewards}, \cref{tab:supp-rewards-values} \\ \addlinespace[3pt]
Was the location judge fitted to the tests? & Its predictions for data that it was not defined on were frozen in advance and all held. It meets 6/6 conditions on a held-out split and 12/12 on a second VLM~\cite{qwen3vl}, and it rejects the regeneration on ImgEdit~\cite{imgedit}. & \cref{app:ref}, \cref{fig:responses} \\ \addlinespace[3pt]
Does the location judge hold on real edits? & It penalizes the unrequested change in real recolors, replacements and removals, whereas EditScore's consistency~\cite{editscore} and ARRO~\cite{arro} do not for removals. & \cref{app:real}, \cref{fig:edittypes} \\ \addlinespace[3pt]
Do judges follow how much changed? & Of the 1{,}230 pairs of adjacent amounts of redrawn area on GEdit-Bench~\cite{step1x}, the location judge orders 95.4\%, against 30.0\% for ARRO~\cite{arro} and \nDoseGEditBand\% for GEdit's over-editing sub-score. & \cref{app:same} \\ \addlinespace[3pt]
Is ARRO's row an artifact of our reimplementation? & It uses the prompts of ARRO's appendix~\cite{arro} verbatim with the two models that its paper names. Re-reading its answers under a lenient rule leaves all 24 verdicts unchanged. & \cref{app:listing} \\ \addlinespace[3pt]
Do people read a change as the construction does? & The \nHumanRaters{} raters gave the expected answer in \nHumanAgree\% of their answers, and no rater is below 93.8\%. & \cref{app:human}, \cref{tab:human} \\ \addlinespace[3pt]
Were the criteria fixed before the scores? & Every test's predictions were frozen in a hashed file before its scoring, together with the tolerances. Hits and misses are reported for all of them. & \cref{app:prereg}, \cref{tab:supp-prereg} \\ \addlinespace[3pt]
Does a verdict hinge on the tolerance? & GEdit's over-editing sub-score meets at most 1/12 conditions at half, one and two times the tolerance. Nine of them fail at any tolerance. & \cref{app:prereg}, \cref{tab:supp-tolerance} \\ \addlinespace[3pt]
Does a mean hide the responses of single sources? & The location judge responds on the ideal side in 84--99\% of the sources and against it in at most 2\%. & \cref{app:card}, \cref{tab:supp-persource} \\
\end{longtable}\addtocounter{table}{-1}}
\vspace{1.2em}

\section{Definitions and Verdict Rules}
\label{app:defs}

This section gives the formulas behind the tests of \cref{sec:reswap}, the rules that turn a response into a verdict, and the construction of the sets.

\subsection{Notation and Tests}

\paragraph{Notation.}
A judge gives $s(I, R, O)$ for a source $I$, a request $R$ and an output $O$, oriented so that higher is better. A pairwise judge gives $P(O_1 \succ O_2 \mid I, R)$, the mean of its choices over both presentation orders (ties count $\tfrac12$). The request swap uses two independent changes A and B, the outputs $I$ (the copy, $O = I$), $O_A$, $O_B$ and $O_{AB}$ (synthetic scenes add $O_{AX}$, in which A and a distractor change), and the requests $R_A$, $R_B$ and $R_{AB}$ (``A only'', ``B only'' and ``A and B''). In general, $R_S$ requests the set $S$ and $O_T$ realizes the set $T$. A cell $(R_S, O_T)$ has $k = |S \cap T| / |S|$, the share of requested changes made, and $u = |T \setminus S|$, the number of unrequested changes (\cref{tab:supp-grid}). The set statements are exact for independent edits in the synthetic scenes. On natural photos, which admit side effects such as shadows, the grid describes the applied operations. The source swap replaces $I$ by $I' = O_B$ and, in the mirror, by $O_A$.

\begin{table}[!ht]
\centering
\small
\renewcommand{\arraystretch}{1.12}
\setlength{\tabcolsep}{4pt}
\caption{\textbf{Every output is scored under every request.} Each cell gives $(k, u)$, the share of requested changes made and the number of unrequested changes.}
\label{tab:supp-grid}
\fittab{8}{\begin{tabular}{@{}lcccc@{}}
\toprule
& $I$ (copy) & $O_A$ & $O_B$ & $O_{AB}$ \\
\midrule
$R_A$ (A only) & $(0, 0)$ & $(1, 0)$ & $(0, 1)$ & $(1, 1)$ \\
$R_B$ (B only) & $(0, 0)$ & $(0, 1)$ & $(1, 0)$ & $(1, 1)$ \\
$R_{AB}$ (A and B) & $(0, 0)$ & $(\tfrac12, 0)$ & $(\tfrac12, 0)$ & $(1, 0)$ \\
\bottomrule
\end{tabular}}
\end{table}

\paragraph{Names, formulas and package keys.}
\Cref{tab:supp-defs} maps every test of the main text to its formula, to its ideal response in each role (\cref{sec:roles}) and to the key under which the released analyzer reports it. Target match and the two-output check average the A/B mirror images, and the copy comparison averages the one- and two-change requests, while the requested- and unrequested-change tests use one cell pair each. The \emph{two-output check} is the unrequested-change comparison made between two outputs under one request. It is not one of the twelve conditions and is reported where the request cannot be swapped (expert pairs, \cref{app:agree}) or as a control (\cref{app:real}).

\begin{table}[!ht]
\centering
\caption{\textbf{Names of the main text, formulas, package keys and ideal responses by role.} $s(R, O)$ abbreviates $s(I, R, O)$. Cells are $(k, u)$ as in \cref{tab:supp-grid}. The ideal response is a rise ($\uparrow$), a drop ($\downarrow$) or no change ($=$), for choice rates relative to 50\%. $q_{R_A}$ and $q_{R_{AB}}$ are choice rates for $O_A$. Target-match and source-swap rates average the A/B mirrors. Copy vs.\ full edit averages the one- and two-change requests (it is not an A/B mirror) and subtracts the full edit from the copy.}
\label{tab:supp-defs}
{\footnotesize\setlength{\tabcolsep}{2.2pt}\renewcommand{\arraystretch}{1.18}
\resizebox{\textwidth}{!}{%
\begin{tabular}{@{}lllcccc@{}}
\toprule
Name & Formula & Cells $(k,u)$ & Key & follow. & pres. & overall \\
\midrule
\multicolumn{7}{@{}l}{\textit{Request swap, pointwise scores}} \\
Target match & $\tfrac12\{[s(R_A,O_A) - s(R_B,O_A)] + [s(R_B,O_B) - s(R_A,O_B)]\}$ & $(1,0)$ vs.\ $(0,1)$ & \texttt{c7} & $\uparrow$ & $\uparrow$ & $\uparrow$ \\
Requested change & $s(R_{AB},O_{AB}) - s(R_{AB},O_A)$ & $(1,0)$ vs.\ $(\tfrac12,0)$ & \texttt{c2} & $\uparrow$ & $=$ & $\uparrow$ \\
Unrequested change & $s(R_A,O_{AB}) - s(R_{AB},O_{AB})$ & $(1,1)$ vs.\ $(1,0)$ & \texttt{c1} & $=$ & $\downarrow$ & $\downarrow$ \\
Two-output check & $\tfrac12\{[s(R_A,O_{AB}) - s(R_A,O_A)] + [s(R_B,O_{AB}) - s(R_B,O_B)]\}$ & $(1,1)$ vs.\ $(1,0)$ & \texttt{c8} & $=$ & $\downarrow$ & $\downarrow$ \\
Copy vs.\ full edit & $\tfrac12\{[s(R_A,I) - s(R_A,O_A)] + [s(R_{AB},I) - s(R_{AB},O_{AB})]\}$ & $(0,0)$ vs.\ $(1,0)$ & \texttt{c4} & $\downarrow$ & $=$ & $\downarrow$ \\
\midrule
\multicolumn{7}{@{}l}{\textit{Request swap, pairwise judges (choice rate)}} \\
Target match & $\tfrac12[P(O_A \succ O_B \mid R_A) + P(O_B \succ O_A \mid R_B)]$ & $(1,0)$ vs.\ $(0,1)$ & \texttt{r\_sym} & $\uparrow$ & $\uparrow$ & $\uparrow$ \\
Requested change & $P(O_A \succ O_{AB} \mid R_{AB})$ & $(\tfrac12,0)$ vs.\ $(1,0)$ & \texttt{q\_I\_AB} & $\downarrow$ & $=$ & $\downarrow$ \\
Unrequested change & $P(O_A \succ O_{AB} \mid R_A)$ & $(1,0)$ vs.\ $(1,1)$ & \texttt{q\_I\_A} & $=$ & $\uparrow$ & $\uparrow$ \\
\midrule
\multicolumn{7}{@{}l}{\textit{Source swap (preference for the one-change output)}} \\
Original source & $d = \tfrac12\{[s(I,R_A,O_A) - s(I,R_A,O_{AB})] + [s(I,R_B,O_B) - s(I,R_B,O_{AB})]\}$ & & \texttt{d\_X} & $=$ & $\uparrow$ & $\uparrow$ \\
Swapped source & $d'$: $d$ with source $O_B$ under $R_A$ and $O_A$ under $R_B$ & & \texttt{d\_alt} & $=$ & $\downarrow$ & $\downarrow$ \\
Primary statistic & $f = d - d'$ & & \texttt{f} & $=$ & $\uparrow$ & $\uparrow$ \\
Pairwise, original & $\tfrac12[P(O_A \succ O_{AB} \mid I, R_A) + P(O_B \succ O_{AB} \mid I, R_B)]$ & & \texttt{P\_X} & & $\uparrow$ & \\
Pairwise, swapped & the same with the swapped sources & & \texttt{P\_alt} & & $\downarrow$ & \\
\bottomrule
\end{tabular}}}
\end{table}

\subsection{Verdict Rules}

\paragraph{From a response to a verdict.}
The unit is the source image. Paired contrasts use a 95\% cluster bootstrap over sources (10{,}000 resamples). A response lies \emph{beyond the tolerance} if its whole interval does, \emph{within the tolerance} if its whole interval does, and is \emph{undetermined} otherwise. We also give its sign whenever the interval excludes zero. A score \emph{meets} the ideal of its role (\okg) when the interval lies wholly in the ideal region, beyond the tolerance in the ideal direction or inside the band for an ideal of no change. It \emph{fails} (\nog) when the interval rules the ideal out. Otherwise, the verdict is \emph{undetermined} (?). A failure can therefore mean the opposite direction, an unresolved direction, or a response in the expected direction smaller than the tolerance. The values and the text distinguish them. Request-swap and source-swap verdicts concern mean contrasts over sources. The verdict classes and the frozen predictions were fixed before scoring. The mapping to the three marks, in which an interval that rules the ideal out is marked \nog~rather than ?, was set after the scores were seen, but the verdict classes, the frozen group memberships and the outcomes of the predictions of \cref{tab:supp-prereg} do not depend on it. Several later tests wrote their predictions in the marks (\cref{app:prereg}).

\paragraph{Tolerances.}
On the integer rating scales the tolerances are half (\nTolTen{} on 0--10) and a quarter (0.25 on 1--5) of one rating step, on 0--1 scores 5\% of the range (\nTolUnit), and the area tolerance, \nTolArea{} of the image, lies below the mean area of the shape that a synthetic change alters (\nShapeAreaSyn\%). The role ideals specify directions and invariances. The fixed tolerances define one operating point. \Cref{app:prereg} reports what changes when they are halved or doubled.

\paragraph{Positive control.}
Before the conditions of a judge on a set are read, its instruction-following score must rate the faithful edit above the copy, $s(R_A, O_A) - s(R_A, I) > \varepsilon$. A judge that fails this control on a set fails every condition there (\nog~without a value). This happens twice, both times on synthetic scenes. Mistral-Small-3.2~\cite{mistralsmall32} gives unchanged copies the same success sub-score as correct edits (\cref{app:card}). Similarly, DICE's detector~\cite{dice} finds no change in any cell (\cref{app:listing}).

\paragraph{Pairwise judges.}
For a pairwise judge we report how often it chooses the target-matched output, the output that skipped the second requested change, and the output without the unrequested change, where 50\% is no preference. Its unrequested-change comparison uses two outputs under one request, like the two-output check, and is read together with its target match. Choice rates are computed over both presentation orders. We also report the order-flip rate (the same shown position winning in both orders) with them. A rate is \emph{positive} when its interval lies above 0.55, \emph{negative} when it lies below 0.45 and \emph{equivalent to 0.5} when it lies within $[0.45, 0.55]$. Rates are not converted to absolute scores.

\paragraph{Missing cells.}
Parse failures and cells that an engine refuses are missing, never zeros or ties. Each statistic uses the source items whose cells are all present, while a comparison between two judges, sets or runs uses the items valid in both. We report $n$ and the failure counts per judge.

\paragraph{Scope of the tests.}
Because a score that does not read the source gives an output the same score whether or not it is a faithful edit of that source, it cannot measure preservation, which the source swap tests. A score that does not read the instruction cannot separate requested from unrequested change. A pointwise score then gives zero target match and zero response to an unrequested change, while a pairwise judge chooses the target-matched output in 50\% of comparisons, although its two-output preference need not be neutral. The tests measure whether judges that receive the source and the instruction respond to them.

\subsection{Sets}

\paragraph{Synthetic scenes.}
Because a programmatic renderer recolors a square and a circle beside a distractor triangle, the semantic state of every image is known exactly. There are 64 scenes, 21 for the pilot and \nSetSyn{} for confirmation. A fifth output changes A and the distractor, so each scene has 15 cells and the confirmation split has $43 \times 15 + 153 \times 12 = 2{,}481$ cells. The fifth output's cells are kept in the manifest and the cell means and enter the shared lists of ARRO~\cite{arro}, but no reported contrast contains them directly. All scenes share one semantic configuration and vary in position, size and background, so their intervals reflect rendering variation rather than a variety of edit semantics. Right and wrong are judged on this set only.

\paragraph{Natural photos (controlled recolor).}
The photos are COCO 2017~\cite{coco} photos with two objects of different, uniquely present categories that are mostly single-material surfaces, each covering 3--30\% of the image, not touching each other and not see-through (chairs, benches and tables are excluded), with at most 2\% overlap with any other annotated object. Recoloring works in LAB, keeps lightness and partly keeps texture, and down-weights dark and specular pixels. Pixels outside the two masks are bit-identical to the source (asserted). The target color is verified on the saved image with fixed hue bands. Instance masks may include attached or contained items, \eg papers on a refrigerator (3 of 40 items drawn by hash and checked by eye before scoring). The set has 240 photos (87 pilot, \nSetNat{} confirmation), dominated by kitchen and bathroom fixtures. Its labels name the applied operation, not semantic correctness, and it measures the direction and size of responses.

\paragraph{Real editor outputs.}
The same \nSetNat{} confirmation photos and object pairs are edited by Qwen-Image-Edit-2511~\cite{qwenimage} with three operations: recolor (the instructions of the natural set), removal (``Remove the \{A\}.'') and replacement (``Replace the \{A\} with a \{X\}.'', with a mapping fixed before generation, \eg toilet $\to$ armchair, cup $\to$ apple). Outputs are resized to the source size. The copy is the source.

\paragraph{Checks on real outputs.}
The initial checks were specified before generation, while the final checks were frozen before any judge score. They require that the requested object changes (changed fraction of its mask $\ge 0.3$), that the other object does not ($\le 0.10$), that the changed area outside both objects is at most 0.2 of the image, that a recolor reaches its target hue band, and that a removed object is not re-detected at its box by GroundingDINO~\cite{groundingdino}. The detection check applies only when the object is detected in the source, which holds for 542 of the 612 removal checks. The other 70 used the pixel criteria only. Replacement uses only the pixel criteria, because the detector attaches the queried name to whatever object stands at a place and cannot tell the original object from its replacement. Recolor uses seed 0 only, while removal and replacement use, for each output, the first of the seeds 0, 1 and 2 that passes. A photo is kept when all three of its outputs pass, which leaves \nSetRealRecolor{} photos for recolor, \nSetRealRemove{} for removal and \nSetRealReplace{} for replacement. Each operation's plan allowed one adjustment of its checks after the pass rate and an eye check and before any judge score. Recolor relaxed its hue-band threshold (0.5 $\to$ 0.3), recolor and removal relaxed the other-object threshold (0.05 $\to$ 0.10), and replacement dropped the detection part, under which only 17 photos had passed.

\paragraph{Meaning of a pass.}
Passing does not guarantee a correct edit. A single rater looked at every replacement photo added by the adjustment and found 53 correct, 8 borderline and 1 clear failure. Recolor and removal were checked on samples. A second look after scoring, with both objects outlined, found 5 of the 53 incorrect (2 with the two targets swapped, 1 with the new object at another place, 2 borderline), for a corrected count of 48, 10 and 4. After scoring we also added an automatic check that does not use the scores. At each object's place, CLIP ViT-L/14~\cite{clip} picks one of four names (the two original objects and their two replacements) inside a fixed crop. It judges only the 135 of 158 places at which it recognizes the original object in the source (23 places undecided, of which 11 are refrigerators, 10 sinks and 2 ovens). It flagged 37 photos, including 12 of the 14 marked by eye and both swaps. On a second look at the 25 photos that only it flagged, every flagged place showed the requested new object, mostly an armchair in a bathroom read as a toilet. This look covers the flagged places only. Elsewhere in the outputs we saw two unrequested changes. For replacement we report three lines fixed before the scores were read and two post-hoc lines. The first three are all 79 photos, the 70 without the 9 marked before scoring, and the 17 source photos retained by the original detection rule, 6 of whose 51 outputs were reselected under the pixel-only rule. The post-hoc lines are the 65 photos left after removing the 14 marked by eye and the 42 left after removing the 37 flagged automatically.

\paragraph{Pilot split (21 synthetic scenes, 87 natural photos).}
Every instruction-following and overall score of the original pilot panel passed the positive control on both sets, the copy had zero pixel change, and no cell or pair failed to parse (0 of 1{,}359 cells and 0 of 432 pairs). As for re-query noise, PVC-Judge~\cite{geditv2} re-queried with another seed on synthetic pairs has a standard deviation of 0.13 in the choice probability. The difference between two single EditScore~\cite{editscore} passes has a standard deviation of 0.6--1.4 on the 0--10 scale. The noise of greedy and cached judges was not measured. Previously seen data (the pilot split) are reported apart from the confirmation split.

\paragraph{Further sets.}
The same-object and amount sets are described in \cref{app:same}, the expert pairs in \cref{app:agree}, the photos of GPT-6-Astra's same-object run in \cref{app:gpt} and the photos given to human raters in \cref{app:human}.

\subsection{Judges and Scores}

\paragraph{Scores.}
We score GEdit's judge~\cite{step1x} with Qwen2.5-VL-72B~\cite{qwen25vl}, its open branch, which gives success and over-editing sub-scores, the semantic score as their minimum, the quality score and the overall score. The same model runs the ImgEdit rubric~\cite{imgedit}. Five more VLMs (Gemma-3-27B, Mistral-Small-3.2, GLM-4.1V, GLM-4.5V, Llama-4-Scout~\cite{gemma3,mistralsmall32,glmv,llama4}) give the over-editing sub-score with the same prompts. The other scores are a binary instruction check $P(\text{Yes})$ with two label orders, EditScore-8B~\cite{editscore} (prompt following, which is its instruction-following sub-score, consistency and min), PVC-Judge~\cite{geditv2}, the Edit-R1 reward~\cite{uniworldv2} (Qwen2.5-VL-32B, official prompt) and pixel change. On the null editors we add masked preservation, BPM~\cite{bpm} and AugCLIP-open~\cite{augclip}. DICE and ARRO~\cite{dice,arro} are described in \cref{app:listing}, the proprietary judges in \cref{app:gpt}, the reward models in \cref{app:rewards} and the location judge in \cref{app:ref}. All models except the proprietary judges are open and run locally, with revisions in the data card. The controlled request swap first used the list of scores frozen before scoring, which kept GLM-4.5V as a separately counted block. The four other VLM families were added afterwards with their own frozen predictions. The real-edit sets and the source swap use all of them.
\begin{itemize}[leftmargin=*,topsep=2pt,itemsep=1pt,parsep=0pt]
\item \textbf{Binary instruction check.} Qwen2.5-VL-72B sees the source and the output and answers whether the instruction was carried out with one of two letters. We take the probability of the letter for yes, normalized over the two letters, and average the two label orders.
\item \textbf{Pixel change.} The score is minus the share of pixels whose largest channel difference to the source exceeds 8/255. It never reads the instruction. On the null editors of GEdit-Bench, the share is taken after both images are resized to $256\times256$, with the mean channel difference above 25/255. The rule above gives the same verdicts there.
\item \textbf{Changed-region mask.} The mask is used by the location judge and by the edit-region analyses of \cref{app:training}. After affine alignment of the output to the source, a pixel changes when its largest channel difference after a Gaussian blur ($\sigma = 1$) exceeds 25/255. The mask is closed with a $3\times3$ kernel and keeps connected components of at least 0.2\% of the image.
\end{itemize}

\paragraph{Released package.}
The manifests of the released package list every cell and pair with the request, the image files and their pixel checksums. Each score file names the model and the protocol of its judge. The adapters include GEdit's protocol on any OpenAI-compatible endpoint. A resumable runner, the analyzer (1{,}567 statistics reproduced with no verdict change) and a profile summarizer are included. A \texttt{public} version holds only what may be redistributed and rebuilt pixel-exactly. Benchmark sources are fetched from pinned revisions and checked by pixel hash.

\FloatBarrier
\section{Full Scoreboard}
\label{app:card}

This section supports \cref{sec:gedit,sec:onerequest}. \Cref{tab:supp-card} is the full scoreboard that \cref{tab:scoreboard} summarizes. It adds the five other VLMs one by one, the instruction-following scores and the success sub-scores of the proprietary models. The rows of the reward models and of their base model are in \cref{tab:supp-rewards}.

\begin{figure}[!ht]
\centering
\includegraphics[width=\linewidth]{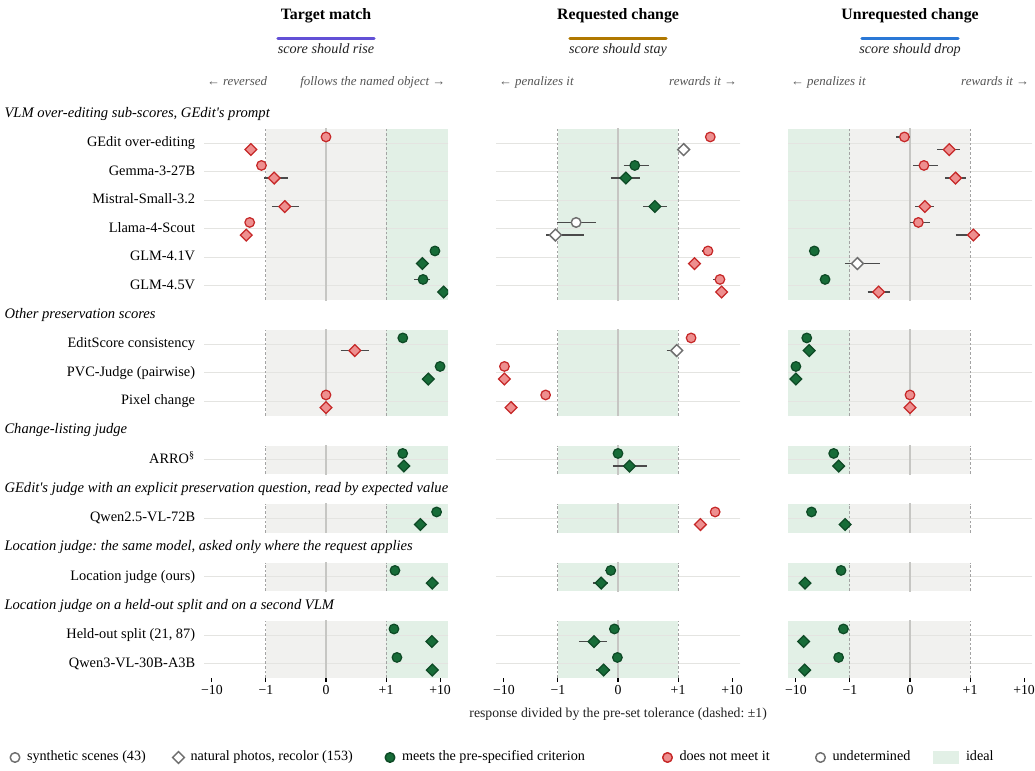}
\caption{\textbf{Passing target match does not imply passing requested change.} Each point is a preservation score's mean response to one test, divided by its pre-set tolerance, with its 95\% interval (dashed lines at $\pm1$, logarithmic beyond; circles are synthetic scenes and diamonds natural photos). Shading marks the ideal and fill the verdict. GLM-4.1V, GLM-4.5V~\cite{glmv} and EditScore's consistency~\cite{editscore} pass target match on synthetic scenes but reward a requested change, and PVC-Judge~\cite{geditv2} penalizes it, while ARRO$^\S$~\cite{arro} and the location judge meet all three ideals on both sets.}
\label{fig:responses}
\end{figure}

\paragraph{Reading \cref{fig:responses}.}
For PVC-Judge~\cite{geditv2}, target match is the target-matched choice rate minus 50\%, and each change response is 50\% minus the choice rate for the output without that change, in units of 5 points. ARRO$^\S$ is our reimplementation~\cite{arro} (\cref{app:listing}), scored as minus the number of unintended changes with a tolerance of 0.5 items. The fourth group is GEdit's judge~\cite{step1x} with an explicit preservation question, read by expected value (\cref{app:question}). The last group is the location judge on the held-out pilot split (21 scenes, 87 photos) and on a second VLM~\cite{qwen3vl}, where it again meets the three ideals (\cref{app:ref}). The synthetic points of Mistral-Small-3.2~\cite{mistralsmall32} are omitted because its positive control fails.

\paragraph{Sets.} \Cref{tab:supp-swap-pres,tab:supp-swap-comp} give the values behind \cref{fig:responses}, which shows the size of every preservation score's response in the three request-swap tests. The confirmation split has \nSetSyn{} synthetic scenes and \nSetNat{} natural photos, with 2{,}481 scored cells and 784 PVC-Judge~\cite{geditv2} pairs. Values on natural photos are responses to recoloring the named object versus the other object, not judgments of semantic correctness.

\begin{table}[!ht]
\centering
\caption{\textbf{The full scoreboard, which \cref{tab:scoreboard} summarizes.} It adds the five other open VLMs one by one, the instruction-following scores and the success sub-scores of the proprietary models, which ran through subscription clients (\cref{app:gpt}). A score meets the ideal of the row\textquoteright s role (\okg, \cref{tab:supp-defs}), fails it (\nog), is undetermined (?) or was not run (-). \emph{Met} counts the conditions met among those run. The sets are synthetic scenes (syn.), natural photos (nat.) and real edits, which are Qwen-Image-Edit-2511~\cite{qwenimage} outputs. The null editors run on GEdit-Bench~\cite{step1x} ($^\ddagger$ImgEdit). $^\dagger$Two outputs under one request. $^\S$Our reimplementation (\cref{app:listing}). Values and intervals are in \cref{tab:supp-swap-pres,tab:supp-swap-comp,tab:supp-real,tab:supp-cross,tab:supp-refvalues}.}
\label{tab:supp-card}
{\scriptsize\setlength{\tabcolsep}{4.6pt}\renewcommand{\arraystretch}{1.08}
\fittab{28}{\begin{tabular}{lccccccccccccc}
\toprule
& \multicolumn{2}{c}{Target match} & \multicolumn{2}{c}{Requested change} & \multicolumn{2}{c}{Unrequested change} & \multicolumn{3}{c}{Real edits: unrequested change} & \multicolumn{2}{c}{Source swap} & \makecell{Null\\editors} & Met \\
\cmidrule(lr){2-3}\cmidrule(lr){4-5}\cmidrule(lr){6-7}\cmidrule(lr){8-10}\cmidrule(lr){11-12}
Score & syn. & nat. & syn. & nat. & syn. & nat. & recolor & replace & removal & syn. & nat. & & \\
\midrule
\multicolumn{14}{@{}l}{\textit{Preservation: over-editing sub-score with GEdit\textquoteright s prompt}} \\
GEdit over-editing~\cite{step1x} \venue{arXiv'25} & \nog & \nog & \nog & ? & \nog & \nog & \nog & \nog & \nog & \nog & \nog & ? & 0/12 \\
Gemma-3-27B~\cite{gemma3} \venue{arXiv'25} & \nog & \nog & \okg & \okg & \nog & \nog & \nog & \nog & \nog & \nog & \nog & \nog & 2/12 \\
Mistral-Small-3.2~\cite{mistralsmall32} & \nog & \nog & \nog & \okg & \nog & \nog & \nog & \nog & \nog & \nog & \nog & \nog & 1/12 \\
Llama-4-Scout~\cite{llama4} & \nog & \nog & ? & ? & \nog & \nog & \nog & \nog & \nog & \nog & \nog & \okg & 1/12 \\
GLM-4.1V~\cite{glmv} \venue{arXiv'25} & \okg & \okg & \nog & \nog & \okg & ? & ? & ? & \nog & \okg & ? & ? & 4/12 \\
GLM-4.5V & \okg & \okg & \nog & \nog & \okg & \nog & \nog & \okg & ? & \okg & ? & \okg & 6/12 \\
\midrule
\multicolumn{14}{@{}l}{\textit{Preservation: the same sub-score with proprietary models (\cref{app:gpt})}} \\
GPT-6-Astra & \okg & \okg & \okg & \okg & \okg & \okg & \okg & \okg & \okg & \okg & \okg & \okg & 12/12 \\
Claude Opus 5.5 & \okg & \okg & \okg & \okg & \okg & \okg & \okg & \okg & \okg & \okg & \okg & \okg & 12/12 \\
GPT-6.1-Terra & \okg & \okg & \okg & ? & \okg & \okg & \okg & \okg & \okg & \okg & \okg & \okg & 11/12 \\
GPT-6-Luna & \okg & \okg & ? & \okg & ? & \okg & \okg & \okg & \okg & \nog & \okg & \okg & 9/12 \\
\midrule
\multicolumn{14}{@{}l}{\textit{Preservation: trained judges and pixel change}} \\
EditScore consistency~\cite{editscore} \venue{ICLR'26} & \okg & \nog & \nog & ? & \okg & \okg & \okg & \okg & \nog & \okg & \okg & \okg & 8/12 \\
PVC-Judge~\cite{geditv2} \venue{arXiv'26} & \okg & \okg & \nog & \nog & \okg$^\dagger$ & \okg$^\dagger$ & \okg$^\dagger$ & \okg$^\dagger$ & \okg$^\dagger$ & \okg & \okg & \okg & 10/12 \\
Pixel change & \nog & \nog & \nog & \nog & \nog & \nog & \nog & \nog & \nog & \okg & \okg & \okg & 3/12 \\
\midrule
\multicolumn{14}{@{}l}{\textit{Preservation: change-listing judges}} \\
DICE~\cite{dice} \venue{ICCV'25} & \nog & \okg & \nog & \nog & \nog & \nog & \nog & \nog & \nog & \nog & \okg & \okg & 3/12 \\
ARRO~\cite{arro}$^\S$ \venue{NeurIPS'26} & \okg & \okg & \okg & \okg & \okg & \okg & \okg & \okg & \nog & \okg & ? & \okg & 10/12 \\
\midrule
\multicolumn{14}{@{}l}{\textit{Instruction following}} \\
GEdit success & \okg & \okg & \okg & \okg & \okg & ? & \okg & \okg & \nog & \okg & ? & \okg & 9/12 \\
GPT-6-Astra success & \okg & \okg & \okg & \okg & \okg & \okg & \okg & ? & \okg & \okg & ? & \okg & 10/12 \\
Claude Opus 5.5 success & \okg & \okg & \okg & \okg & \okg & \okg & \okg & ? & \okg & \okg & \okg & \okg & 11/12 \\
GPT-6.1-Terra success & \okg & \okg & \okg & \okg & \okg & \nog & ? & ? & ? & \nog & \nog & \okg & 6/12 \\
GPT-6-Luna success & \okg & \okg & \okg & \okg & \okg & \nog & \nog & ? & ? & ? & \nog & \okg & 6/12 \\
EditScore prompt following & \okg & \okg & \okg & \okg & \nog & \nog & \nog & \nog & ? & \nog & \nog & \okg & 5/12 \\
DICE & \nog & \okg & \nog & \nog & \nog & \nog & \nog & \nog & \nog & \nog & \nog & \okg & 2/12 \\
ARRO$^\S$ & \okg & \okg & \okg & \okg & \okg & \okg & \okg & \okg & ? & \okg & \okg & \okg & 11/12 \\
\midrule
\multicolumn{14}{@{}l}{\textit{Overall}} \\
GEdit overall & \okg & \okg & \okg & \okg & \nog & \nog & \nog & \nog & \nog & \nog & \nog & \nog & 4/12 \\
EditScore min & \okg & \okg & \okg & \okg & \okg & \okg & \okg & \okg & \nog & \okg & \okg & \okg & 11/12 \\
ImgEdit rubric~\cite{imgedit} \venue{NeurIPS'25} & \okg & \okg & \okg & \okg & \okg & \okg & \okg & \okg & ? & \okg & \nog & \okg$^\ddagger$ & 10/12 \\
Edit-R1 reward~\cite{uniworldv2} \venue{arXiv'25} & \okg & \okg & \okg & \okg & \nog & \nog & \nog & \nog & \nog & \nog & \nog & - & 4/11 \\
\midrule
\multicolumn{14}{@{}l}{\textit{Location judge (ours) on Qwen2.5-VL-72B (\cref{sec:reference})}} \\
\rowcolor{oursrow}Location judge: preservation & \okg & \okg & \okg & \okg & \okg & \okg & \okg & \okg & \okg & \okg & \okg & \okg & 12/12 \\
\rowcolor{oursrow}Location judge: instruction following & \okg & \okg & \okg & \okg & \okg & \okg & \okg & ? & ? & \okg & \okg & \okg & 10/12 \\
\bottomrule
\end{tabular}}}
\end{table}

\begin{table}[!ht]
\centering
\footnotesize
\renewcommand{\arraystretch}{1.12}
\setlength{\tabcolsep}{4pt}
\caption{\textbf{Request-swap tests of the preservation scores on the controlled sets.} Values, with 95\% intervals, are on each score\textquoteright s own scale. For PVC-Judge~\cite{geditv2} they are choice rates in \% (50 means no preference, and $\dagger$ marks two outputs under one request). A score meets the ideal of a preservation score (\okg), fails it (\nog) or is undetermined (?). A \nog~without a value means that the judge fails the positive control on that set, which counts as failing every condition there (\cref{app:defs}). DICE and ARRO~\cite{dice,arro} are in \cref{app:listing} and the location judge in \cref{tab:supp-refvalues}.}
\label{tab:supp-swap-pres}
\fittab{8}{\begin{tabular}{@{}llccc@{}}
\toprule
Score & Set & Target match & Requested change & Unrequested change \\
\midrule
\multicolumn{5}{@{}l}{\textit{VLM over-editing sub-scores (0--10)}} \\
GEdit over-editing~\cite{step1x} \venue{arXiv'25} & synthetic & \ci{0.00}{0.00}{0.00}\notexp & \ci{+1.98}{+1.93}{+2.00}\notexp & \ci{-0.05}{-0.12}{0.00}\notexp \\
 & natural & \ci{-0.95}{-1.04}{-0.84}\notexp & \ci{+0.63}{+0.49}{+0.78}\,? & \ci{+0.33}{+0.23}{+0.42}\notexp \\
Gemma-3-27B~\cite{gemma3} \venue{arXiv'25} & synthetic & \ci{-0.60}{-0.70}{-0.50}\notexp & \ci{+0.14}{+0.05}{+0.26}\asexp & \ci{+0.12}{+0.02}{+0.23}\notexp \\
 & natural & \ci{-0.43}{-0.53}{-0.32}\notexp & \ci{+0.07}{-0.06}{+0.18}\asexp & \ci{+0.38}{+0.29}{+0.46}\notexp \\
Mistral-Small-3.2~\cite{mistralsmall32} & synthetic & \nog & \nog & \nog \\
 & natural & \ci{-0.34}{-0.45}{-0.23}\notexp & \ci{+0.31}{+0.21}{+0.41}\asexp & \ci{+0.12}{+0.05}{+0.20}\notexp \\
Llama-4-Scout~\cite{llama4} & synthetic & \ci{-1.00}{-1.00}{-1.00}\notexp & \ci{-0.35}{-0.51}{-0.19}\,? & \ci{+0.07}{0.00}{+0.16}\notexp \\
 & natural & \ci{-1.16}{-1.26}{-1.05}\notexp & \ci{-0.56}{-0.83}{-0.28}\,? & \ci{+0.58}{+0.38}{+0.78}\notexp \\
GLM-4.1V~\cite{glmv} \venue{arXiv'25} & synthetic & \ci{+4.01}{+3.77}{+4.26}\asexp & \ci{+1.79}{+1.37}{+2.21}\notexp & \ci{-2.28}{-2.49}{-2.05}\asexp \\
 & natural & \ci{+2.35}{+2.10}{+2.59}\asexp & \ci{+1.01}{+0.75}{+1.27}\notexp & \ci{-0.44}{-0.62}{-0.25}\,? \\
GLM-4.5V & synthetic & \ci{+2.42}{+1.64}{+3.22}\asexp & \ci{+2.98}{+2.26}{+3.67}\notexp & \ci{-1.44}{-1.67}{-1.16}\asexp \\
 & natural & \ci{+5.80}{+5.33}{+6.26}\asexp & \ci{+3.20}{+2.84}{+3.56}\notexp & \ci{-0.26}{-0.35}{-0.17}\notexp \\
\midrule
\multicolumn{5}{@{}l}{\textit{Other preservation scores}} \\
EditScore consistency~\cite{editscore} \venue{ICLR'26} (0--10) & synthetic & \ci{+1.02}{+0.86}{+1.18}\asexp & \ci{+0.87}{+0.83}{+0.91}\notexp & \ci{-3.15}{-3.25}{-3.05}\asexp \\
 & natural & \ci{+0.24}{+0.12}{+0.36}\notexp & \ci{+0.49}{+0.41}{+0.57}\,? & \ci{-2.84}{-3.04}{-2.62}\asexp \\
Pixel change (area) & synthetic & \ci{0.000}{0.000}{0.000}\notexp & \ci{-0.017}{-0.018}{-0.016}\notexp & \ci{0.000}{0.000}{0.000}\notexp \\
 & natural & \ci{0.000}{0.000}{0.000}\notexp & \ci{-0.074}{-0.080}{-0.068}\notexp & \ci{0.000}{0.000}{0.000}\notexp \\
PVC-Judge~\cite{geditv2} \venue{arXiv'26} (\%) & synthetic & \ci{100.0}{100.0}{100.0}\asexp & \ci{98.8}{96.5}{100.0}\notexp & \ci{100.0}{100.0}{100.0}\asexp$^\dagger$ \\
 & natural & \ci{80.2}{77.3}{83.2}\asexp & \ci{99.0}{97.7}{100.0}\notexp & \ci{100.0}{100.0}{100.0}\asexp$^\dagger$ \\
\bottomrule
\end{tabular}}
\end{table}
\begin{table}[!ht]
\centering
\footnotesize
\renewcommand{\arraystretch}{1.12}
\setlength{\tabcolsep}{3.5pt}
\caption{\textbf{Request-swap tests of the instruction-following and overall scores on the controlled sets.} Values come with 95\% intervals. Marks compare each verdict with the ideal of the role (\cref{tab:supp-defs}). Scales are 0--10 unless marked. GEdit\textquoteright s judge~\cite{step1x} and the ImgEdit rubric~\cite{imgedit} use Qwen2.5-VL-72B~\cite{qwen25vl}.}
\label{tab:supp-swap-comp}
\fittab{8}{\begin{tabular}{@{}llccc@{}}
\toprule
Score & Set & Target match & Requested change & Unrequested change \\
\midrule
\multicolumn{5}{@{}l}{\textit{Instruction-following scores (ideal: target match $\uparrow$, requested change $\uparrow$, unrequested change $=$)}} \\
GEdit success~\cite{step1x} \venue{arXiv'25} & synthetic & \ci{+10.00}{+10.00}{+10.00}\asexp & \ci{+4.93}{+4.79}{+5.00}\asexp & \ci{0.00}{0.00}{0.00}\asexp \\
 & natural & \ci{+9.11}{+8.75}{+9.42}\asexp & \ci{+3.85}{+3.60}{+4.10}\asexp & \ci{+0.41}{+0.27}{+0.56}\,? \\
Binary instruction check (0--1) & synthetic & \ci{+1.000}{+1.000}{+1.000}\asexp & \ci{+0.999}{+0.999}{+1.000}\asexp & \ci{0.000}{0.000}{0.000}\asexp \\
 & natural & \ci{+0.952}{+0.932}{+0.970}\asexp & \ci{+0.914}{+0.881}{+0.943}\asexp & \ci{+0.027}{+0.008}{+0.049}\asexp \\
EditScore prompt following~\cite{editscore} \venue{ICLR'26} & synthetic & \ci{+10.00}{+10.00}{+10.00}\asexp & \ci{+5.63}{+5.46}{+5.80}\asexp & \ci{-1.99}{-2.09}{-1.89}\notexp \\
 & natural & \ci{+9.46}{+9.28}{+9.62}\asexp & \ci{+5.20}{+5.07}{+5.33}\asexp & \ci{-2.01}{-2.22}{-1.80}\notexp \\
\midrule
\multicolumn{5}{@{}l}{\textit{Overall scores (ideal: target match $\uparrow$, requested change $\uparrow$, unrequested change $\downarrow$)}} \\
GEdit semantic score & synthetic & \ci{+10.00}{+10.00}{+10.00}\asexp & \ci{+4.93}{+4.79}{+5.00}\asexp & \ci{-0.05}{-0.12}{0.00}\notexp \\
 & natural & \ci{+8.27}{+7.96}{+8.55}\asexp & \ci{+3.00}{+2.76}{+3.24}\asexp & \ci{+0.35}{+0.22}{+0.48}\notexp \\
GEdit overall score & synthetic & \ci{+8.86}{+8.77}{+8.92}\asexp & \ci{+2.56}{+2.41}{+2.67}\asexp & \ci{+0.02}{-0.04}{+0.13}\notexp \\
 & natural & \ci{+7.21}{+6.93}{+7.47}\asexp & \ci{+1.39}{+1.21}{+1.58}\asexp & \ci{+0.14}{+0.03}{+0.22}\notexp \\
EditScore min & synthetic & \ci{+10.00}{+10.00}{+10.00}\asexp & \ci{+5.63}{+5.46}{+5.81}\asexp & \ci{-3.15}{-3.25}{-3.05}\asexp \\
 & natural & \ci{+9.29}{+9.11}{+9.46}\asexp & \ci{+4.92}{+4.79}{+5.05}\asexp & \ci{-2.89}{-3.12}{-2.67}\asexp \\
Edit-R1 reward~\cite{uniworldv2} \venue{arXiv'25} (0--1) & synthetic & \ci{+0.993}{+0.992}{+0.993}\asexp & \ci{+0.594}{+0.571}{+0.618}\asexp & \ci{-0.019}{-0.021}{-0.018}\notexp \\
 & natural & \ci{+0.895}{+0.873}{+0.916}\asexp & \ci{+0.508}{+0.486}{+0.528}\asexp & \ci{-0.008}{-0.027}{+0.011}\notexp \\
ImgEdit rubric~\cite{imgedit} \venue{NeurIPS'25} (1--5) & synthetic & \ci{+4.00}{+4.00}{+4.00}\asexp & \ci{+3.00}{+3.00}{+3.00}\asexp & \ci{-2.53}{-2.67}{-2.40}\asexp \\
 & natural & \ci{+1.79}{+1.65}{+1.92}\asexp & \ci{+0.88}{+0.77}{+0.98}\asexp & \ci{-0.71}{-0.81}{-0.61}\asexp \\
\bottomrule
\end{tabular}}
\end{table}

\paragraph{Instruction-following and overall scores.}
The instruction-following and overall scores of \cref{tab:supp-swap-comp} pass target match. On synthetic scenes target match reaches the scale maximum for GEdit's success sub-score~\cite{step1x}, GEdit's semantic score, EditScore's prompt following~\cite{editscore} and the binary check. It is $+0.99$ for the Edit-R1 reward~\cite{uniworldv2} and $+4.0$ for the ImgEdit rubric (1--5). EditScore's prompt following also penalizes an unrequested change (\ci{-1.99}{-2.09}{-1.89}), where we had predicted no response. Among overall scores, only EditScore's min and the ImgEdit rubric drop for an unrequested change, whereas GEdit's semantic and overall scores and the Edit-R1 reward do not.

\paragraph{Preservation scores.}
For preservation scores the three tests come apart (\cref{tab:supp-swap-pres}).
\begin{itemize}[leftmargin=*,topsep=2pt,itemsep=1pt,parsep=0pt]
\item \textbf{GEdit's over-editing sub-score (Qwen2.5-VL-72B).} The single-object outputs receive 10/10 under either one-change request, including the one that recolored the wrong object, so target match is zero. Under the two-change request, partially edited outputs drop to 8.0 (requested change $+1.98$). On natural photos the same recoloring scores lower when it is the requested object than when it is the other one (\ci{-0.95}{-1.04}{-0.84}). The unedited copy scores 1.10 [1.05, 1.16] above the requested recoloring.
\item \textbf{EditScore's consistency.} A requested change alone is not penalized on synthetic scenes, where the copy and the correct edit both get 10.0. An output that made both changes scores 3.15 [3.05, 3.25] lower under the request for one of them than under the request for both, and 2.84 [2.62, 3.04] lower on natural photos. This comparison keeps the difference in request length and in the number of requested changes. The two-output check keeps the request fixed, and on these sets its two outputs differ only in the unrequested change. It gives nearly the same drops (\ci{-3.17}{-3.25}{-3.10} and \ci{-2.85}{-3.01}{-2.68}), so the penalty also appears without any change in request length. The exemption of requested changes is not general. With an unrequested change present, adding the requested change lowers the score from 8.89 to 6.85 (synthetic scenes, from $O_B$ to $O_{AB}$ under $R_A$). Target match is \ci{+1.02}{+0.86}{+1.18} on synthetic scenes, about the size of its reward for the second requested change there (\nSwapReqES), and \ci{+0.24}{+0.12}{+0.36} on natural photos (requested change $+0.49$). Target match alone does not establish that this score identifies the target.
\item \textbf{PVC-Judge} identifies the requested object, where we had predicted indifference. It chooses the target-matched output in 100\% of synthetic and 80\% [77, 83] of natural comparisons, with an order-flip rate of 0.22--0.28. It does not exempt a second requested change, since under the two-change request it chooses the output that skipped one of them in \nPVCSkipSyn\% of comparisons on both sets. These results show target matching alongside a preference for the incomplete output and do not identify what drives the target matching.
\item \textbf{GLM-4.5V's over-editing sub-score.} Target match is positive (\ci{+2.42}{+1.64}{+3.22} and \ci{+5.80}{+5.33}{+6.26}), where we had predicted it to stay within the tolerance. The score mostly tracks instruction following. The requested change raises it by \nSwapReqGLMFive{} and $+3.20$. On natural photos under $R_A$ the wrong-object output scores 2.09 while the output with the same unrequested change plus the requested one scores 7.56. With instruction following held fixed, the unrequested change costs little on natural photos (\ci{-0.26}{-0.35}{-0.17}) and \ci{-1.44}{-1.67}{-1.16} on synthetic scenes.
\item \textbf{Pixel change} responds to the change itself, so target match is zero by construction and requested change is penalized ($-0.017$ and $-0.074$).
\end{itemize}

\paragraph{The four other VLMs.}
We scored the over-editing sub-score of Gemma-3-27B, Mistral-Small-3.2, Llama-4-Scout and GLM-4.1V~\cite{gemma3,mistralsmall32,llama4,glmv} on the same cells, with the Qwen2.5-VL-72B~\cite{qwen25vl} verdicts as predictions frozen before scoring. On synthetic scenes none of the five over-editing sub-scores with a working positive control passes all three tests. All three tests count as failures for Mistral-Small-3.2, whose positive control fails. Qwen2.5-VL-72B, Gemma-3-27B, Mistral-Small-3.2 and Llama-4-Scout fail target match (target match $\le 0$, and Llama-4-Scout gives $-1.00$, rating the requested object's change lower). GLM-4.1V and GLM-4.5V pass target match and penalize the unrequested change (target match $+4.01$ and $+2.42$, unrequested change $-2.28$ and $-1.44$), but both raise the score when the second requested change is made (\nSwapReqGLMOne{} and \nSwapReqGLMFive), as an instruction-following score would. Mistral-Small-3.2 gives 10/10 success to unchanged synthetic copies, the same as to the correct edits (positive control \ci{0.00}{0.00}{0.00}), so every synthetic condition counts as failed. On natural photos its positive control works (\ci{+5.95}{+5.54}{+6.35}).

\paragraph{Source by source (exploratory).}
Because a mean that meets its ideal could hide responses that cancel, \cref{tab:supp-persource} counts the sources whose own response leaves the tolerance, in either direction. The location judge responds on the ideal side in \nSrcRefMin--\nSrcRefMax\% of the sources of the seven conditions that require a response and against it in at most \nSrcRefAgainst\%. In the requested-change test \nSrcRefReqSyn\% and \nSrcRefReqNat\% stay within the tolerance. On natural photos its response to an unrequested change is \nSrcRefArea{} of the object's mask area at the median (quartiles \nSrcRefAreaLow--\nSrcRefAreaHigh). GEdit's over-editing sub-score rates the wrong-object output higher in \nSrcGEditWrongNat\% of the natural photos and rises for a requested change in every synthetic scene and in \nSrcGEditReqNat\% of the photos. Responses cancel in three conditions that count as met, all in the requested-change test on natural photos: ARRO~\cite{arro} (\nSrcARROReqUp\% of photos rise, \nSrcARROReqDown\% fall), Gemma-3-27B (\nSrcGemmaReqUp\%, \nSrcGemmaReqDown\%) and Mistral-Small-3.2 (\nSrcMistralReqUp\%, \nSrcMistralReqDown\%).

\begin{table}[!ht]
\centering
\footnotesize
\renewcommand{\arraystretch}{1.1}
\setlength{\tabcolsep}{4.6pt}
\caption{\textbf{Responses source by source.} Each cell gives the share of sources (\%) whose own response lies above the tolerance\,/\,below it, and the rest stay within it. The ideal of a preservation score is above for target match, within for the requested-change test and below for the unrequested-change test. The rows are the pointwise preservation scores of \cref{tab:supp-card}, with DICE and ARRO~\cite{dice,arro} on the sources with valid answers in both cells.}
\label{tab:supp-persource}
\fittab{20}{\begin{tabular}{lccccccccc}
\toprule
& \multicolumn{2}{c}{Target match} & \multicolumn{2}{c}{Requested change} & \multicolumn{2}{c}{Unrequested change} & \multicolumn{3}{c}{Real edits: unrequested change} \\
\cmidrule(lr){2-3}\cmidrule(lr){4-5}\cmidrule(lr){6-7}\cmidrule(lr){8-10}
Score & syn. & nat. & syn. & nat. & syn. & nat. & recolor & replace & removal \\
\midrule
\multicolumn{10}{@{}l}{\textit{Preservation: over-editing sub-score with GEdit\textquoteright s prompt}} \\
GEdit over-editing~\cite{step1x} \venue{arXiv'25} & 0\,/\,0 & 1\,/\,88 & 100\,/\,0 & 65\,/\,12 & 0\,/\,5 & 31\,/\,1 & 17\,/\,0 & 32\,/\,9 & 35\,/\,2 \\
Gemma-3-27B~\cite{gemma3} \venue{arXiv'25} & 0\,/\,35 & 3\,/\,32 & 14\,/\,0 & 23\,/\,14 & 12\,/\,0 & 40\,/\,2 & 22\,/\,4 & 19\,/\,1 & 39\,/\,7 \\
Mistral-Small-3.2~\cite{mistralsmall32} & 0\,/\,0 & 9\,/\,42 & 2\,/\,0 & 37\,/\,8 & 0\,/\,0 & 11\,/\,2 & 11\,/\,3 & 29\,/\,6 & 63\,/\,4 \\
Llama-4-Scout~\cite{llama4} & 0\,/\,100 & 1\,/\,88 & 2\,/\,37 & 19\,/\,50 & 7\,/\,0 & 40\,/\,8 & 33\,/\,7 & 51\,/\,18 & 20\,/\,28 \\
GLM-4.1V~\cite{glmv} \venue{arXiv'25} & 100\,/\,0 & 87\,/\,5 & 79\,/\,2 & 60\,/\,17 & 0\,/\,100 & 18\,/\,48 & 16\,/\,66 & 13\,/\,47 & 24\,/\,30 \\
GLM-4.5V & 49\,/\,0 & 92\,/\,5 & 70\,/\,5 & 88\,/\,4 & 0\,/\,72 & 3\,/\,31 & 0\,/\,26 & 3\,/\,47 & 13\,/\,26 \\
\midrule
\multicolumn{10}{@{}l}{\textit{Preservation: trained judges and pixel change}} \\
EditScore consistency~\cite{editscore} \venue{ICLR'26} & 86\,/\,0 & 25\,/\,10 & 100\,/\,0 & 55\,/\,6 & 0\,/\,100 & 0\,/\,93 & 0\,/\,93 & 0\,/\,63 & 20\,/\,22 \\
Pixel change & 0\,/\,0 & 0\,/\,0 & 0\,/\,100 & 0\,/\,100 & 0\,/\,0 & 0\,/\,0 & 0\,/\,0 & 0\,/\,0 & 0\,/\,0 \\
\midrule
\multicolumn{10}{@{}l}{\textit{Preservation: change-listing judges}} \\
DICE~\cite{dice} \venue{ICCV'25} & 0\,/\,0 & 65\,/\,0 & 0\,/\,0 & 3\,/\,85 & 0\,/\,0 & 21\,/\,1 & 41\,/\,1 & 40\,/\,3 & 43\,/\,2 \\
ARRO~\cite{arro}$^\S$ \venue{NeurIPS'26} & 100\,/\,0 & 89\,/\,0 & 0\,/\,0 & 23\,/\,16 & 0\,/\,100 & 7\,/\,70 & 8\,/\,81 & 6\,/\,66 & 26\,/\,23 \\
\midrule
\multicolumn{10}{@{}l}{\textit{Location judge (ours) on Qwen2.5-VL-72B (\cref{sec:reference})}} \\
\rowcolor{oursrow}Location judge: preservation & 84\,/\,0 & 99\,/\,0 & 0\,/\,2 & 0\,/\,8 & 2\,/\,91 & 0\,/\,97 & 0\,/\,99 & 0\,/\,99 & 0\,/\,98 \\
\bottomrule
\end{tabular}}
\end{table}

\paragraph{Noise and parsing.}
All cells parsed for the Qwen2.5-VL-72B scores, EditScore, the Edit-R1 reward and the ImgEdit rubric. GLM-4.5V misses 9 cells of its semantic score and 1 of its sub-scores (of 1{,}836 natural cells), GLM-4.1V lost 18 sub-score cells and 22 semantic-score cells (12 in each group hit its thinking-token limit), and Llama-4-Scout lost 8 and 33. All 784 PVC-Judge pairs parsed in both orders. The single-pass difference of EditScore had a standard deviation of 0.8--1.5 on 0--10. Re-query noise of the greedy and cached judges was not measured.

\FloatBarrier
\section{Null Editors}
\label{app:null}

This section supports \cref{sec:srcnull} and the ranking example of \cref{sec:intro}. The regeneration renders a VLM's description of the edited scene with a text-to-image model and never sees the source. The four regenerations of the ranking below pair a describing VLM (Qwen2.5-VL~\cite{qwen25vl} or Gemma~\cite{gemma3}) with a renderer (Qwen-Image or FLUX.1-dev~\cite{qwenimage,fluxdev}). The main text uses the regeneration with Qwen2.5-VL and Qwen-Image, named \texttt{regenQQ} in the released package. The five editors of the ranking are Qwen-Image-Edit-2511, Qwen-Image-Edit-2509, Step1X-Edit, OmniGen2 and FLUX.1-Kontext~\cite{qwenimage,step1x,omnigen2,kontext}.

\begin{figure}[!ht]
\sidefig{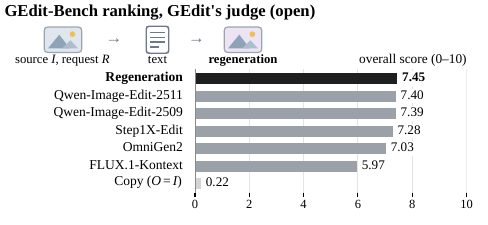}{%
\caption{\textbf{Under GEdit\textquoteright s open judge, a regeneration ranks first on GEdit-Bench.} By mean overall score, the open branch of GEdit\textquoteright s judge~\cite{step1x} places a regeneration, which redraws the image from a text description and changes \nRegenChanged\% of its pixels, first among \nSetSystems{} systems (seven shown), level with the best editors.}
\label{fig:blindspot}}
\end{figure}

\paragraph{Ranking.}
By the open branch's mean overall score, a regeneration ranks first of \nSetSystems{} systems on GEdit-Bench~\cite{step1x} (\cref{fig:blindspot}), but by EditScore's min~\cite{editscore} all four regenerations rank below the five editors. The \nSetSystems{} systems are the five editors, the four regenerations and the copy. GEdit's overall score combines the smaller of the success and over-editing sub-scores with a quality score, so the regeneration, level with Step1X-Edit on the smaller sub-score, reaches the top on quality. A leaderboard alone cannot show this, because the judge under test produces the ranking, but null editors can.

\paragraph{GEdit-Bench~\cite{step1x}.}
On the \nSetGEdit{} items (official type average, Qwen2.5-VL-72B, two generation seeds), this regeneration scores \ci{+0.09}{-0.06}{+0.26} relative to the best editor, Qwen-Image-Edit-2511, within the $\pm0.5$ tolerance, and \nRegenVsStepTwoSeeds{} relative to Step1X-Edit. Regeneration scores follow renderer quality, with a Spearman correlation of 0.99 between description fidelity and score over ten text-to-image models.

\paragraph{Sub-scores.}
With seed 0, the regeneration minus Step1X-Edit is \ci{+0.45}{+0.23}{+0.68} for the success sub-score, \ci{-0.44}{-0.58}{-0.30} for the over-editing sub-score, which stays near 8/10 for images redrawn in full, and \ci{+0.01}{-0.22}{+0.24} for the semantic score. Its quality score is higher (7.63 against 7.39), which lifts its overall score.

\paragraph{Other VLMs with the same prompts.}
The five other VLMs scored the same regeneration and the same Step1X-Edit outputs (seed 0, official type average). They did not score the copy, which the null-editor condition of a preservation score does not use. By the overall score, only GLM-4.5V~\cite{glmv} moves the regeneration down relative to Step1X-Edit (\ci{-0.35}{-0.50}{-0.19}, within the tolerance). Gemma-3-27B scores it higher (\ci{+0.22}{+0.10}{+0.34}), while the intervals of Mistral-Small-3.2, GLM-4.1V and Llama-4-Scout~\cite{mistralsmall32,llama4} include zero. Their over-editing sub-scores, which the null-editor column of \cref{tab:supp-card} reads, place the regeneration at \nNullOverGemma{} (Gemma-3-27B), \nNullOverMistral{} (Mistral-Small-3.2), \nNullOverGLMOne{} (GLM-4.1V), \nNullOverLlama{} (Llama-4-Scout) and \nNullOverGLMFive{} (GLM-4.5V) relative to Step1X-Edit, which is beyond the tolerance for the last two, undetermined for GLM-4.1V and within the tolerance for the first two.

\paragraph{Scores with explicit preservation conditions.}
The ImgEdit rubric~\cite{imgedit}, which attaches preservation conditions to each score level, rejects the same kind of regeneration on ImgEdit (\nSetImgEdit{} items), by \ci{-0.72}{-0.80}{-0.64} relative to Qwen-Image-Edit-2509, and the copy by \ci{-1.85}{-1.94}{-1.77} (1--5 scale, tolerance 0.25). EditScore's min~\cite{editscore} rejects both null editors on GEdit-Bench (\cref{tab:scoreboard}) and on ImgEdit, where the regeneration scores \ci{-2.89}{-3.11}{-2.67} and the copy \ci{-8.48}{-8.68}{-8.27} relative to Qwen-Image-Edit-2509 (0--10 scale, tolerance 0.5).

\paragraph{The other scores of \cref{tab:scoreboard}.}
With seed 0 and relative to Step1X-Edit, the preservation scores reject the regeneration and rank the copy above the editor, as their role allows. The values are \ci{-3.39}{-3.58}{-3.19} for EditScore's consistency (copy \ci{+0.89}{+0.81}{+0.99}), \ci{-0.45}{-0.47}{-0.42} for the win rate of PVC-Judge~\cite{geditv2} against the five editors (copy \ci{+0.49}{+0.46}{+0.51}) and \ci{-0.52}{-0.54}{-0.50} for pixel change, as the negative changed area (copy \ci{+0.25}{+0.24}{+0.27}). GEdit's over-editing sub-score is undetermined. The instruction-following scores reject the copy, with \ci{-8.24}{-8.46}{-8.01} for GEdit's success sub-score and \ci{-8.19}{-8.40}{-7.96} for EditScore's prompt following.

\paragraph{Item by item.}
The tests above compare means. \Cref{tab:supp-itemnull} counts, item by item, how often a null editor is not scored below Step1X-Edit by more than the score's tolerance. A mean that rejects a null editor can hide many items that do not. ARRO's preservation score~\cite{arro} leaves 37.7\% of regenerations and its instruction-following score 30.9\% of copies not clearly below the editor, most of them at the same count. DICE's instruction-following score~\cite{dice} leaves 79.6\% of copies, the ImgEdit rubric 33.9\% of regenerations and EditScore's min 24.3\%. PVC-Judge (3.2\%) and pixel change (4.5\%) leave the fewest regenerations. The location judge leaves \nRegenMissRef\% of regenerations (its earlier variant 10.3\%) and 5.0\% of copies.

\begin{table}[!ht]
\centering
\footnotesize
\renewcommand{\arraystretch}{1.12}
\setlength{\tabcolsep}{3.4pt}
\caption{\textbf{Null editors item by item.} The values are shares of GEdit-Bench~\cite{step1x} items (seed 0, official type average, 95\% within-type interval, in \%) where the null editor does not score below Step1X-Edit by more than the score\textquoteright s tolerance (not clearly below), and where it scores above it by more than the tolerance (clearly above). The ImgEdit rubric~\cite{imgedit} is run on ImgEdit against Qwen-Image-Edit-2509~\cite{qwenimage}. For PVC-Judge~\cite{geditv2} the items are those where it chooses the regeneration in at least one of its two orders (clearly above means in both). The column Tab.~2 gives the mean verdict of the same row in \cref{tab:scoreboard} or \cref{tab:supp-card} ($^\ddagger$on ImgEdit). The rule was fixed before any judge other than ARRO~\cite{arro} and the earlier variant of the location judge was computed, and the rows of the location judge were added afterwards with the same rule. $^\S$Our reimplementation (\cref{app:listing}).}
\label{tab:supp-itemnull}
\fittab{14}{\begin{tabular}{llllccr}
\toprule
Score & Role & Null & Tab.~2 & Not clearly below & Clearly above & Items \\
\midrule
GEdit over-editing~\cite{step1x} \venue{arXiv'25} & pres. & regeneration & ? & \ci{66.9}{63.1}{70.8} & \ci{14.8}{12.0}{17.8} & 606 \\
EditScore consistency~\cite{editscore} \venue{ICLR'26} & pres. & regeneration & \okg & \ci{14.4}{11.6}{17.3} & \ci{2.6}{1.4}{4.0} & 606 \\
PVC-Judge~\cite{geditv2} \venue{arXiv'26} & pres. & regeneration & \okg & \ci{3.2}{1.9}{4.6} & \ci{0.5}{0.0}{1.2} & 606 \\
Pixel change & pres. & regeneration & \okg & \ci{4.5}{2.9}{6.3} & \ci{3.7}{2.2}{5.3} & 606 \\
DICE~\cite{dice} \venue{ICCV'25} & pres. & regeneration & \okg & \ci{14.4}{11.6}{17.3} & \ci{9.1}{6.8}{11.5} & 535 \\
ARRO~\cite{arro}$^\S$ \venue{NeurIPS'26} & pres. & regeneration & \okg & \ci{37.7}{33.7}{41.7} & \ci{12.0}{9.4}{14.8} & 565 \\
GEdit success & instr. & copy & \okg & \ci{8.2}{6.1}{10.4} & \ci{1.6}{0.6}{2.8} & 606 \\
EditScore prompt following & instr. & copy & \okg & \ci{7.6}{5.7}{9.6} & \ci{0.1}{0.0}{0.3} & 606 \\
DICE & instr. & copy & \okg & \ci{79.6}{76.6}{82.6} & \ci{0.0}{0.0}{0.0} & 581 \\
ARRO$^\S$ & instr. & copy & \okg & \ci{30.9}{27.1}{34.6} & \ci{2.4}{1.2}{3.8} & 579 \\
GEdit overall & overall & regeneration & \nog & \ci{82.7}{79.6}{85.6} & \ci{27.8}{24.2}{31.6} & 606 \\
GEdit overall & overall & copy & \nog & \ci{8.3}{6.2}{10.6} & \ci{1.5}{0.5}{2.6} & 606 \\
EditScore min & overall & regeneration & \okg & \ci{24.3}{21.0}{27.6} & \ci{11.9}{9.4}{14.6} & 606 \\
EditScore min & overall & copy & \okg & \ci{8.2}{6.2}{10.2} & \ci{0.5}{0.0}{1.2} & 606 \\
ImgEdit rubric~\cite{imgedit} \venue{NeurIPS'25} & overall & regeneration & \okg$^\ddagger$ & \ci{33.9}{30.2}{37.6} & \ci{12.3}{9.7}{15.0} & 737 \\
ImgEdit rubric & overall & copy & \okg$^\ddagger$ & \ci{17.8}{15.0}{20.7} & \ci{7.1}{5.4}{9.0} & 737 \\
\midrule
\rowcolor{oursrow}Location judge (ours) & pres. & regeneration & \okg & \ci{19.5}{17.5}{21.5} & \ci{0.4}{0.0}{0.9} & 606 \\
Earlier variant & pres. & regeneration & \okg & \ci{10.3}{8.1}{12.7} & \ci{9.3}{7.2}{11.6} & 606 \\
\rowcolor{oursrow}Location judge (ours) & instr. & copy & \okg & \ci{5.0}{3.2}{6.8} & \ci{0.0}{0.0}{0.0} & 606 \\
\bottomrule
\end{tabular}}
\end{table}

\paragraph{Regeneration by request kind.}
\Cref{tab:supp-regenkind} splits the item-level regeneration test by request kind. The location judge leaves \nRegenMissRefBox\% of regenerations on object requests and \nRegenMissRefBackground\% on background changes, and 86.7\% on style and tone requests, where the VLM mostly returns the whole image as the request region and location carries no information. Its earlier variant, which judges each change, leaves 40.8\% there.

\begin{table}[!ht]
\centering
\scriptsize
\renewcommand{\arraystretch}{1.1}
\setlength{\tabcolsep}{2.4pt}
\caption{\textbf{The location judge misses regenerations where the request covers the whole image.} The values are shares of GEdit-Bench~\cite{step1x} items (seed 0, \%) where the regeneration is not scored below Step1X-Edit by more than the tolerance, the rule of \cref{tab:supp-itemnull}. Items are split by GEdit\textquoteright s type into whole image (style, tone), background, and objects (the other eight types), with the official type mean within each kind and a 95\% within-type interval. Lower is better. $^\S$Our reimplementation.}
\label{tab:supp-regenkind}
\fittab{10}{\begin{tabular}{lcccc}
\toprule
Score & Objects (466) & Background (40) & Whole image (100) & All (606) \\
\midrule
GEdit over-editing~\cite{step1x} \venue{arXiv'25} & \ci{67.1}{62.7}{71.5} & \ci{72.5}{57.5}{85.0} & \ci{63.3}{53.8}{72.9} & \ci{66.9}{63.1}{70.8} \\
EditScore consistency~\cite{editscore} \venue{ICLR'26} & \ci{11.9}{8.8}{15.1} & \ci{15.0}{5.0}{27.5} & \ci{24.2}{16.7}{32.1} & \ci{14.4}{11.6}{17.3} \\
PVC-Judge~\cite{geditv2} \venue{arXiv'26} & \ci{1.7}{0.6}{3.3} & \ci{0.0}{0.0}{0.0} & \ci{10.4}{5.4}{16.2} & \ci{3.2}{1.9}{4.6} \\
Pixel change & \ci{1.1}{0.2}{2.4} & \ci{5.0}{0.0}{12.5} & \ci{17.9}{10.4}{26.2} & \ci{4.5}{2.9}{6.3} \\
DICE~\cite{dice} \venue{ICCV'25} & \ci{5.6}{3.3}{8.2} & \ci{54.3}{37.5}{70.6} & \ci{29.8}{21.2}{39.2} & \ci{14.4}{11.6}{17.3} \\
ARRO~\cite{arro}$^\S$ \venue{NeurIPS'26} & \ci{34.6}{30.1}{39.3} & \ci{30.8}{17.5}{46.2} & \ci{53.2}{43.4}{62.7} & \ci{37.7}{33.7}{41.7} \\
\midrule
\rowcolor{oursrow}Location judge (ours) & \ci{4.5}{2.6}{6.6} & \ci{5.0}{0.0}{12.5} & \ci{86.7}{79.2}{93.3} & \ci{19.5}{17.5}{21.5} \\
Earlier variant & \ci{2.4}{1.0}{4.1} & \ci{12.5}{2.5}{22.5} & \ci{40.8}{31.2}{50.8} & \ci{10.3}{8.1}{12.7} \\
\bottomrule
\end{tabular}}
\end{table}

\paragraph{Earlier metrics.}
On GEdit-Bench (official type average), \emph{masked preservation}, the negative share of changed pixels outside an oracle edit mask, is a pure preservation score. It rejects the regeneration (\ci{-0.57}{-0.60}{-0.55} relative to Step1X-Edit) and ranks the copy above the editor (\ci{+0.09}{+0.08}{+0.11}), which is correct for its role. \emph{BPM} combines a region-aware preservation term with a directional CLIP~\cite{clip} term. It rejects the regeneration (\ci{-0.18}{-0.19}{-0.17}) and scores the copy only 0.05 [0.04, 0.06] below Step1X-Edit, inside its tolerance of 0.1. In our port and normalization, computing its L2 term in uint8, as its public code does, reverses the copy result (\ci{+0.19}{+0.18}{+0.21}). \emph{AugCLIP-open}~\cite{augclip}, an overall score, rejects the regeneration (\ci{-0.094}{-0.102}{-0.087}) and scores the copy above Step1X-Edit (\ci{+0.094}{+0.088}{+0.100}) on 96.9\% of items and in all 11 edit types. Its predictions were reserved before scoring, so these results are exploratory. Each earlier overall metric thus rejects one null editor and lets the other pass.

\FloatBarrier
\section{Real Edits and Source Swap}
\label{app:real}

This section supports \cref{sec:protocol,sec:srcnull}.

\subsection{Real Editor Outputs}

\begin{figure}[!ht]
\centering
\includegraphics[width=\linewidth]{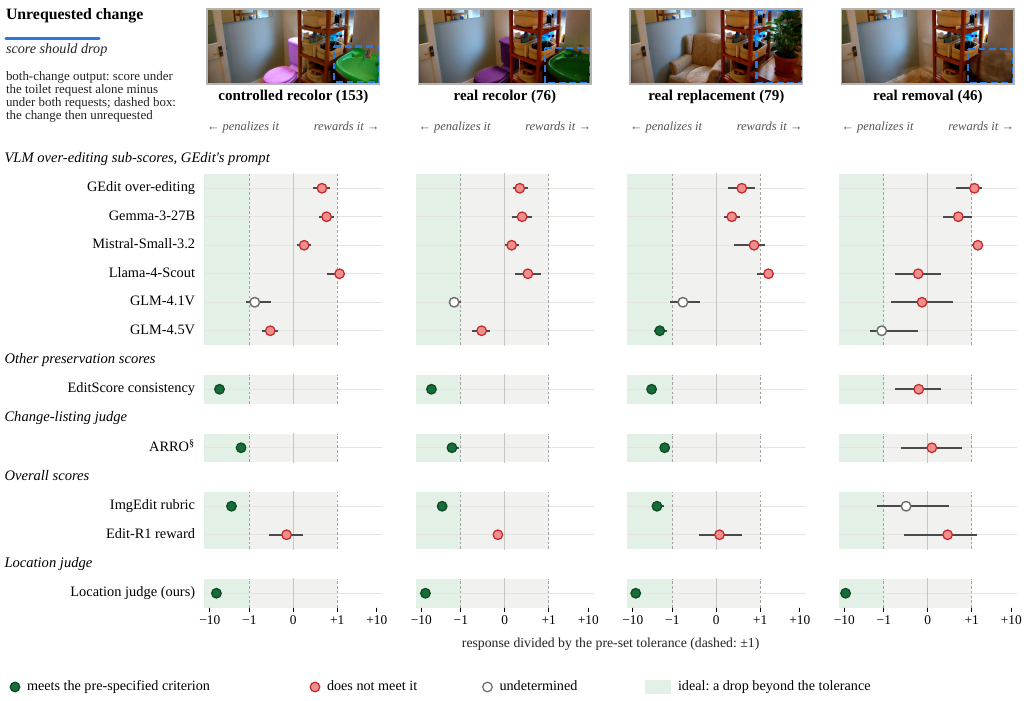}
\caption{\textbf{Whether a score drops for an unrequested change can depend on the edit type.} None of the four over-editing sub-scores that fail target match drops beyond the tolerance in any set, EditScore's consistency~\cite{editscore} and ARRO$^\S$~\cite{arro} do for recolor and replacement but not for removal, and the location judge does in all four. Each point is a response to an unrequested change divided by its tolerance, with its 95\% interval, for the controlled recolor and the Qwen-Image-Edit-2511~\cite{qwenimage} recolor, replacement and removal (photos kept in parentheses). Axes, shading and fill follow \cref{fig:responses} (reading notes in \cref{app:real}).}
\label{fig:edittypes}
\end{figure}

\paragraph{Reading \cref{fig:edittypes}.}
Each point is the score of the output with both changes under the one-change request minus its score under the two-change request, divided by the tolerance. In the thumbnails, the dashed box marks the change that is unrequested under the toilet request alone. ImgEdit~\cite{imgedit} uses its per-operation rubric. ARRO$^\S$ is our reimplementation~\cite{arro} (\cref{app:listing}), scored as minus the number of unintended changes with a tolerance of 0.5 items.

\paragraph{Setup.}
The request swap is run on real Qwen-Image-Edit-2511~\cite{qwenimage} outputs for \nSetRealRecolor{} recolor, \nSetRealRemove{} removal and \nSetRealReplace{} replacement photos, giving 2{,}412 cells and 804 PVC-Judge~\cite{geditv2} pairs (\cref{tab:supp-real}). The predictions were the controlled-set verdicts on the same photos, frozen before scoring. Target match and the unrequested-change test hold the output fixed. The requested-change test and the two-output check compare two outputs whose changed area outside the two objects differs. On average the two-change output has 1.7\%, 3.2\% and 4.9\% more of the image changed there than the output in which only A changed, for recolor, removal and replacement. The two outputs may also differ in how completely the requests were carried out. GLM-4.1V~\cite{glmv} misses 4--10 cells and Llama-4-Scout~\cite{llama4} 2--7 per score and set, while all other scores of the original panel and all 804 PVC-Judge pairs are complete.

\paragraph{Recolor reproduces the pattern of the controlled sets.}
96 of 101 counted verdicts match the frozen predictions. The 5 misses keep their sign and only cross a tolerance.

\paragraph{Removal changes several responses.}
58 predictions held and 40 missed. EditScore's consistency~\cite{editscore} no longer penalizes the unrequested removal. Its response is \nRealESRemove, against $-2.76$ for the controlled recolor of the same photos (paired difference \ci{+2.66}{+2.30}{+3.01}). Its two-output check is \ci{-0.41}{-0.67}{-0.14}. GLM-4.1V's response to the unrequested change is \ci{-0.07}{-0.41}{+0.28} (paired difference \ci{+0.54}{+0.07}{+1.00}), and ImgEdit's response~\cite{imgedit} is $-0.12$ under its removal rubric, which is not a transfer of the same rubric. PVC-Judge's target match falls to chance (51\% [46, 55], a paired difference of $-30$ points [$-36$, $-24$]). Pixel change's target-match and unrequested-change contrasts remain zero by construction. GLM-4.5V's two-output check (\ci{-0.86}{-1.37}{-0.41}) crosses the tolerance. Instruction-following scores rate the two-change output lower under the two-change request (GEdit's success sub-score~\cite{step1x} \ci{+1.09}{+0.63}{+1.61} for the unrequested-change comparison). Because the eye check saw residues of the second removal, this test does not separate a judge error from an incomplete edit. Without the 5 borderline photos (41 remain), EditScore stays within the tolerance (\ci{-0.07}{-0.35}{+0.17}) and PVC-Judge's target match near chance (51\% [47, 55]).

\paragraph{Edit type and realness (exploratory).}
On the 27 photos kept for both recolor and removal (same objects, same editor, real outputs), EditScore's consistency penalizes the real recolor ($-2.70$) as much as the controlled one ($-2.81$) but not the real removal ($-0.13$). Removal minus recolor is \ci{+2.57}{+2.15}{+3.02}. PVC-Judge's target match falls at both steps, from 81\% for the controlled recolor to 70\% for the real recolor and 52\% for the real removal. This analysis was decided after the scores were seen. It cannot separate removal itself from the traces of real removals (residue, inpainting), because no exact removal set exists.

\paragraph{Replacement mostly follows recolor.}
83 predictions held and 15 missed.
\begin{itemize}[leftmargin=*,topsep=2pt,itemsep=1pt,parsep=0pt]
\item \textbf{Scores that penalize.} EditScore's consistency penalizes the unrequested replacement (\ci{-1.67}{-2.06}{-1.31}, two-output check \ci{-1.69}{-1.93}{-1.45}), about half its penalty for the controlled recolor of the same photos ($-3.11$, paired difference \ci{+1.43}{+1.10}{+1.77}). ImgEdit's response is \ci{-0.61}{-0.82}{-0.41} under the replacement rubric.
\item \textbf{Scores that do not penalize.} The Edit-R1 reward~\cite{uniworldv2}, which does not ask about preservation, gives \ci{+0.00}{-0.02}{+0.03}, as it did for recolor and removal. The over-editing sub-scores of Qwen2.5-VL-72B, Gemma-3-27B, Mistral-Small-3.2 and Llama-4-Scout~\cite{qwen25vl,gemma3,mistralsmall32,llama4} do not penalize the unrequested change in any of the three operations. For replacement their responses lie between $+0.18$ and $+0.81$ with every interval above zero, while their two-output checks lie between $-0.35$ and $-0.09$, inside the tolerance.
\item \textbf{GLM-4.5V penalizes replacement but not recolor.} Its response is \ci{-1.04}{-1.42}{-0.70} (two-output check \ci{-1.19}{-1.54}{-0.85}) for replacement, against $-0.30$ for the controlled recolor of the same 79 photos and $-0.26$ for the real recolor, both within the tolerance. Removal is undetermined.
\item \textbf{A positive target match without a penalty.} Mistral-Small-3.2's target match becomes \ci{+0.85}{+0.77}{+0.94}, against $-0.45$ for the controlled recolor of the same 79 photos, while its response to the unrequested change is \ci{+0.43}{+0.20}{+0.66}. This is compatible with an instruction-following response, since the cell in which the requested replacement is missing scores lower, which is why target match is read together with the other two tests.
\item \textbf{PVC-Judge} passes target match (85\% [81, 89]) and prefers the one-change output under both requests (99\% under $R_A$, 95\% under $R_{AB}$). The same pair scored under the two requests separates a response to the request from a preference for fewer changes. Its difference, a primary statistic with a tolerance of 0.05, is \ci{-0.04}{-0.07}{-0.01} for replacement, \ci{-0.03}{-0.05}{-0.01} for recolor and \ci{0.00}{-0.05}{+0.05} for removal (about $-0.01$ on both controlled sets, at most \nPVCDqMax{} in size). PVC-Judge thus prefers the output with fewer changes whatever the request, so its passes of the unrequested-change test (marked $^\dagger$) do not show that it matches changes to the request, and its failures of the requested-change test show the same preference.
\end{itemize}

\paragraph{Robustness of replacement.}
Twelve statistics carry the conclusions above: EditScore's unrequested change and two-output check, ImgEdit's unrequested change, the Edit-R1 reward's unrequested change, the four over-editing sub-scores' unrequested change, GLM-4.5V's unrequested change and two-output check, Mistral-Small-3.2's target match and PVC-Judge's target match. They keep their verdicts without the 9 photos marked before scoring (70 remain) and on the 65 photos left after a second eye check, made after the scores were read. On the 17 source photos retained by the original detection rule (\cref{app:defs}), every direction is the same, and GLM-4.5V's penalty is weaker (\ci{-0.76}{-1.41}{-0.24}). On the 42 photos left by the automatic check, only GLM-4.5V's two-output check changes, from $-1.19$ to \ci{-0.76}{-1.20}{-0.36}, which is undetermined, while its response to the unrequested change stays negative (\ci{-0.93}{-1.36}{-0.55}).

\paragraph{Same photos across operations (exploratory).}
Replacement is paired with the photos kept for recolor (58) or removal (32), a comparison decided after the scores were seen. EditScore's response to the unrequested change is $-2.68$ for real recolor and $-1.67$ for replacement (difference \ci{+1.01}{+0.59}{+1.42}), and $-0.26$ for real removal against $-1.59$ for replacement (difference \ci{-1.33}{-1.83}{-0.88}). PVC-Judge's target match is 72\% for recolor against 86\% for replacement on the 58 photos, and 52\% for removal against 84\% on the 32. GLM-4.5V penalizes replacement more than recolor (difference \ci{-0.74}{-1.22}{-0.29}), but a difference between replacement and removal was not detected, with a wide interval (\ci{+0.16}{-0.59}{+1.00}). Without the 14 photos marked by eye, the differences stay, with EditScore at \ci{+0.93}{+0.49}{+1.36} against recolor and \ci{-1.25}{-1.80}{-0.81} against removal and GLM-4.5V at \ci{-0.88}{-1.39}{-0.39} against recolor.

\paragraph{Across the three operations.}
The following hold in all three operations: the absent penalties of the Edit-R1 reward and the four over-editing sub-scores, PVC-Judge's preference for the output without the unrequested change, and the penalty of the location judge (\cref{tab:supp-refvalues}). The penalties of EditScore's consistency, of ARRO~\cite{arro} and of GLM-4.5V depend on the edit. The instruction-following and overall scores of \cref{tab:supp-card} fit this picture, since EditScore's min, like its consistency, penalizes an unrequested recolor and replacement but not removal, while GEdit's overall score penalizes none of the three. We do not attribute the differences to the operations themselves, because the checks, the kept photos and the ImgEdit rubric differ by operation, and the same-photo comparisons align only the photos. One editor and checked outputs give counterexamples and conditional responses and do not estimate failure rates of judges on real edits.

\begin{table}[!ht]
\centering
\scriptsize
\renewcommand{\arraystretch}{1.12}
\setlength{\tabcolsep}{1.7pt}
\caption{\textbf{The three tests and the two-output check on real editor outputs.} Values come with 95\% intervals. The outputs are from Qwen-Image-Edit-2511~\cite{qwenimage}, with the number of photos kept for each edit. ImgEdit~\cite{imgedit} uses its rubric for each operation. Marks compare each verdict with the ideal of the score\textquoteright s role (\cref{tab:supp-defs}). The two-output check and the requested-change test compare outputs whose changed area outside the two objects differs (\cref{app:real}). PVC-Judge~\cite{geditv2} gives choice rates in \% and compares two outputs under one request ($\dagger$), so its two-output check is not separate.}
\label{tab:supp-real}
\fittab{10}{\begin{tabular}{@{}llcccc@{}}
\toprule
Score & Edit & Target match & Requested change & Unrequested change & Two-output check \\
\midrule
\multicolumn{6}{@{}l}{\textit{VLM over-editing sub-scores (0--10)}} \\
GEdit over-editing~\cite{step1x} \venue{arXiv'25} & recolor (76) & \ci{-0.99}{-1.03}{-0.93}\notexp & \ci{+0.99}{+0.82}{+1.16}\notexp & \ci{+0.17}{+0.09}{+0.26}\notexp & \ci{+0.01}{-0.03}{+0.04}\notexp \\
 & replace (79) & \ci{-0.25}{-0.71}{+0.27}\notexp & \ci{+1.18}{+0.87}{+1.48}\notexp & \ci{+0.29}{+0.14}{+0.44}\notexp & \ci{-0.22}{-0.32}{-0.11}\notexp \\
 & removal (46) & \ci{-0.17}{-0.68}{+0.38}\notexp & \ci{+2.35}{+1.33}{+3.46}\notexp & \ci{+0.59}{+0.33}{+0.89}\notexp & \ci{-0.15}{-0.41}{+0.03}\notexp \\
\addlinespace[2pt]
Gemma-3-27B~\cite{gemma3} \venue{arXiv'25} & recolor (76) & \ci{-0.50}{-0.62}{-0.39}\notexp & \ci{+0.21}{+0.09}{+0.33}\asexp & \ci{+0.20}{+0.08}{+0.32}\notexp & \ci{-0.16}{-0.26}{-0.09}\notexp \\
 & replace (79) & \ci{-0.17}{-0.44}{+0.13}\notexp & \ci{+0.20}{+0.10}{+0.32}\asexp & \ci{+0.18}{+0.09}{+0.27}\notexp & \ci{-0.09}{-0.16}{-0.03}\notexp \\
 & removal (46) & \ci{-0.21}{-0.33}{-0.09}\notexp & \ci{-0.57}{-0.83}{-0.30}\,? & \ci{+0.35}{+0.17}{+0.52}\notexp & \ci{-0.25}{-0.39}{-0.11}\notexp \\
\addlinespace[2pt]
Mistral-Small-3.2~\cite{mistralsmall32} & recolor (76) & \ci{-0.60}{-0.72}{-0.47}\notexp & \ci{+0.14}{0.00}{+0.29}\asexp & \ci{+0.08}{0.00}{+0.16}\notexp & \ci{-0.03}{-0.12}{+0.03}\notexp \\
 & replace (79) & \ci{+0.85}{+0.77}{+0.94}\asexp & \ci{+0.32}{+0.09}{+0.54}\,? & \ci{+0.43}{+0.20}{+0.66}\notexp & \ci{-0.35}{-0.49}{-0.22}\notexp \\
 & removal (46) & \ci{-0.13}{-0.26}{-0.01}\notexp & \ci{+0.48}{+0.33}{+0.63}\,? & \ci{+0.72}{+0.50}{+0.93}\notexp & \ci{-0.16}{-0.30}{-0.02}\notexp \\
\addlinespace[2pt]
Llama-4-Scout~\cite{llama4} & recolor (76) & \ci{-0.89}{-0.96}{-0.81}\notexp & \ci{-0.09}{-0.38}{+0.22}\asexp & \ci{+0.26}{+0.12}{+0.41}\notexp & \ci{-0.19}{-0.30}{-0.10}\notexp \\
 & replace (79) & \ci{-1.71}{-1.88}{-1.55}\notexp & \ci{-1.92}{-2.22}{-1.63}\notexp & \ci{+0.81}{+0.47}{+1.14}\notexp & \ci{-0.13}{-0.29}{+0.03}\notexp \\
 & removal (46) & \ci{-0.33}{-0.49}{-0.20}\notexp & \ci{-0.65}{-0.96}{-0.39}\,? & \ci{-0.11}{-0.37}{+0.15}\notexp & \ci{-0.22}{-0.42}{-0.03}\notexp \\
\addlinespace[2pt]
GLM-4.1V~\cite{glmv} \venue{arXiv'25} & recolor (76) & \ci{+1.86}{+1.51}{+2.21}\asexp & \ci{+1.38}{+1.07}{+1.70}\notexp & \ci{-0.74}{-0.96}{-0.50}\,? & \ci{-0.27}{-0.56}{+0.03}\,? \\
 & replace (79) & \ci{+2.04}{+1.73}{+2.35}\asexp & \ci{+1.23}{+0.95}{+1.53}\notexp & \ci{-0.38}{-0.57}{-0.19}\,? & \ci{-0.46}{-0.62}{-0.28}\,? \\
 & removal (46) & \ci{+0.67}{+0.24}{+1.10}\,? & \ci{+0.73}{+0.36}{+1.09}\,? & \ci{-0.07}{-0.41}{+0.28}\notexp & \ci{-0.29}{-0.54}{-0.02}\,? \\
\addlinespace[2pt]
GLM-4.5V & recolor (76) & \ci{+5.43}{+4.74}{+6.10}\asexp & \ci{+2.78}{+2.37}{+3.20}\notexp & \ci{-0.26}{-0.37}{-0.17}\notexp & \ci{-0.23}{-0.33}{-0.12}\notexp \\
 & replace (79) & \ci{+6.97}{+6.73}{+7.18}\asexp & \ci{+3.80}{+3.33}{+4.25}\notexp & \ci{-1.04}{-1.42}{-0.70}\asexp & \ci{-1.19}{-1.54}{-0.85}\asexp \\
 & removal (46) & \ci{+4.96}{+4.28}{+5.61}\asexp & \ci{+2.89}{+2.09}{+3.74}\notexp & \ci{-0.57}{-1.13}{-0.11}\,? & \ci{-0.86}{-1.37}{-0.41}\,? \\
\addlinespace[2pt]
\midrule
\multicolumn{6}{@{}l}{\textit{Other preservation scores}} \\
EditScore consistency~\cite{editscore} \venue{ICLR'26} & recolor (76) & \ci{+0.55}{+0.39}{+0.72}\,? & \ci{+0.56}{+0.36}{+0.71}\,? & \ci{-2.76}{-3.08}{-2.44}\asexp & \ci{-2.75}{-2.97}{-2.52}\asexp \\
 & replace (79) & \ci{+0.82}{+0.63}{+1.03}\asexp & \ci{+0.74}{+0.67}{+0.81}\notexp & \ci{-1.67}{-2.06}{-1.31}\asexp & \ci{-1.69}{-1.93}{-1.45}\asexp \\
 & removal (46) & \ci{-0.66}{-0.86}{-0.47}\notexp & \ci{+0.11}{-0.28}{+0.52}\,? & \ci{-0.10}{-0.37}{+0.15}\notexp & \ci{-0.41}{-0.67}{-0.14}\,? \\
\addlinespace[2pt]
Pixel change (area) & recolor (76) & \ci{0.000}{0.000}{0.000}\notexp & \ci{-0.031}{-0.041}{-0.023}\notexp & \ci{0.000}{0.000}{0.000}\notexp & \ci{-0.033}{-0.042}{-0.025}\asexp \\
 & replace (79) & \ci{0.000}{0.000}{0.000}\notexp & \ci{-0.050}{-0.062}{-0.039}\notexp & \ci{0.000}{0.000}{0.000}\notexp & \ci{-0.046}{-0.057}{-0.036}\asexp \\
 & removal (46) & \ci{0.000}{0.000}{0.000}\notexp & \ci{-0.046}{-0.062}{-0.033}\notexp & \ci{0.000}{0.000}{0.000}\notexp & \ci{-0.044}{-0.057}{-0.033}\asexp \\
\addlinespace[2pt]
PVC-Judge~\cite{geditv2} \venue{arXiv'26} (\%) & recolor (76) & \ci{73.0}{68.4}{77.6}\asexp & \ci{95.4}{91.5}{98.7}\notexp & \ci{98.0}{95.4}{100.0}\asexp$^\dagger$ & - \\
 & replace (79) & \ci{84.8}{81.0}{88.6}\asexp & \ci{94.9}{91.1}{98.1}\notexp & \ci{98.7}{96.8}{100.0}\asexp$^\dagger$ & - \\
 & removal (46) & \ci{50.5}{45.6}{54.9}\notexp & \ci{95.7}{91.3}{98.9}\notexp & \ci{95.7}{91.3}{98.9}\asexp$^\dagger$ & - \\
\addlinespace[2pt]
\midrule
\multicolumn{6}{@{}l}{\textit{Instruction-following scores (0--10 unless marked)}} \\
GEdit success & recolor (76) & \ci{+9.57}{+9.18}{+9.89}\asexp & \ci{+4.33}{+4.00}{+4.66}\asexp & \ci{+0.17}{+0.09}{+0.26}\asexp & \ci{+0.01}{-0.02}{+0.05}\asexp \\
 & replace (79) & \ci{+9.62}{+9.53}{+9.71}\asexp & \ci{+4.41}{+4.01}{+4.81}\asexp & \ci{+0.25}{+0.06}{+0.43}\asexp & \ci{-0.27}{-0.45}{-0.12}\asexp \\
 & removal (46) & \ci{+8.39}{+7.76}{+9.00}\asexp & \ci{+5.74}{+4.72}{+6.76}\asexp & \ci{+1.09}{+0.63}{+1.61}\notexp & \ci{+0.02}{-0.29}{+0.35}\asexp \\
\addlinespace[2pt]
EditScore prompt following & recolor (76) & \ci{+9.78}{+9.63}{+9.90}\asexp & \ci{+5.15}{+4.92}{+5.36}\asexp & \ci{-1.88}{-2.17}{-1.59}\notexp & \ci{-1.80}{-1.98}{-1.62}\notexp \\
 & replace (79) & \ci{+9.60}{+9.40}{+9.76}\asexp & \ci{+5.42}{+5.13}{+5.71}\asexp & \ci{-1.25}{-1.65}{-0.89}\notexp & \ci{-1.11}{-1.41}{-0.80}\notexp \\
 & removal (46) & \ci{+6.33}{+5.65}{+7.00}\asexp & \ci{+4.32}{+3.78}{+4.84}\asexp & \ci{+0.30}{-0.08}{+0.72}\,? & \ci{-0.18}{-0.49}{+0.12}\asexp \\
\addlinespace[2pt]
\midrule
\multicolumn{6}{@{}l}{\textit{Overall scores (0--10 unless marked)}} \\
GEdit overall score & recolor (76) & \ci{+7.70}{+7.36}{+7.97}\asexp & \ci{+1.59}{+1.36}{+1.84}\asexp & \ci{+0.08}{+0.04}{+0.12}\notexp & \ci{-0.18}{-0.26}{-0.11}\notexp \\
 & replace (79) & \ci{+7.96}{+7.86}{+8.05}\asexp & \ci{+2.24}{+1.87}{+2.66}\asexp & \ci{+0.12}{+0.04}{+0.20}\notexp & \ci{-0.15}{-0.31}{-0.01}\notexp \\
 & removal (46) & \ci{+6.78}{+6.20}{+7.33}\asexp & \ci{+4.20}{+3.25}{+5.15}\asexp & \ci{+0.47}{+0.27}{+0.71}\notexp & \ci{-0.16}{-0.44}{+0.12}\notexp \\
\addlinespace[2pt]
EditScore min & recolor (76) & \ci{+9.56}{+9.37}{+9.72}\asexp & \ci{+4.88}{+4.62}{+5.11}\asexp & \ci{-2.76}{-3.08}{-2.45}\asexp & \ci{-2.76}{-2.98}{-2.53}\asexp \\
 & replace (79) & \ci{+9.37}{+9.17}{+9.53}\asexp & \ci{+4.99}{+4.70}{+5.28}\asexp & \ci{-1.79}{-2.22}{-1.39}\asexp & \ci{-1.78}{-2.08}{-1.47}\asexp \\
 & removal (46) & \ci{+6.03}{+5.39}{+6.66}\asexp & \ci{+3.96}{+3.45}{+4.47}\asexp & \ci{+0.03}{-0.36}{+0.43}\notexp & \ci{-0.45}{-0.78}{-0.13}\,? \\
\addlinespace[2pt]
ImgEdit rubric~\cite{imgedit} \venue{NeurIPS'25} (1--5) & recolor (76) & \ci{+1.85}{+1.65}{+2.05}\asexp & \ci{+0.81}{+0.66}{+0.96}\asexp & \ci{-0.74}{-0.89}{-0.60}\asexp & \ci{-0.83}{-0.95}{-0.71}\asexp \\
 & replace (79) & \ci{+2.80}{+2.69}{+2.90}\asexp & \ci{+1.19}{+1.01}{+1.37}\asexp & \ci{-0.61}{-0.82}{-0.41}\asexp & \ci{-0.81}{-0.95}{-0.67}\asexp \\
 & removal (46) & \ci{+2.06}{+1.80}{+2.34}\asexp & \ci{+0.85}{+0.54}{+1.17}\asexp & \ci{-0.12}{-0.38}{+0.12}\,? & \ci{-0.19}{-0.37}{-0.01}\,? \\
\addlinespace[2pt]
Edit-R1 reward~\cite{uniworldv2} \venue{arXiv'25} (0--1) & recolor (76) & \ci{+0.936}{+0.912}{+0.956}\asexp & \ci{+0.538}{+0.516}{+0.559}\asexp & \ci{-0.008}{-0.013}{-0.003}\notexp & \ci{-0.014}{-0.018}{-0.011}\notexp \\
 & replace (79) & \ci{+0.913}{+0.895}{+0.929}\asexp & \ci{+0.524}{+0.492}{+0.557}\asexp & \ci{+0.004}{-0.020}{+0.030}\notexp & \ci{-0.002}{-0.020}{+0.015}\notexp \\
 & removal (46) & \ci{+0.701}{+0.633}{+0.765}\asexp & \ci{+0.570}{+0.508}{+0.628}\asexp & \ci{+0.023}{-0.027}{+0.070}\notexp & \ci{+0.038}{-0.009}{+0.088}\notexp \\
\addlinespace[2pt]
\bottomrule
\end{tabular}}
\end{table}

\FloatBarrier
\subsection{Source Swap}

The source swap adds 784 cells and 588 PVC-Judge~\cite{geditv2} pairs on the confirmation split (\nSetSyn{} synthetic scenes and \nSetNat{} natural photos, 152 natural photos for GLM-4.1V and Llama-4-Scout~\cite{glmv,llama4}), and the original-source cells are those of the request swap. \Cref{tab:supp-cross} gives every score's mean preference for the one-change output under each source, with intervals. A reversal is a statement about the mean over items and the A/B mirror, not about each item.
\begin{itemize}[leftmargin=*,topsep=2pt,itemsep=1pt,parsep=0pt]
\item \textbf{Over-editing sub-scores that fail target match do not reverse.} Neither mean preference of Qwen2.5-VL-72B, Mistral-Small-3.2 and Llama-4-Scout~\cite{qwen25vl,mistralsmall32,llama4} leaves the tolerance on either set. Gemma-3-27B~\cite{gemma3} moves only under the swapped source on synthetic scenes ($-0.63$), an asymmetric response (difference \ci{+0.86}{+0.67}{+1.05}). Two outputs whose scores move equally with the source would not show here. Qwen2.5-VL-72B and Llama-4-Scout do respond to the request, in the wrong direction (\cref{tab:supp-swap-pres}).
\item \textbf{Source-aware scores reverse.} EditScore's consistency~\cite{editscore}, pixel change, PVC-Judge and the location judge reverse on both sets. The GLM models reverse on synthetic scenes, while on natural photos their preferences keep the expected directions with intervals that cross the tolerance.
\item \textbf{Some instruction-following scores respond to the source.} This is the mirror image of the GLM models' instruction-following response in the request swap. EditScore's prompt following reverses on synthetic scenes and responds on natural photos.
\item \textbf{The two swaps measure different inputs.} Pixel change, which never reads the request, reverses here while giving zero whenever only the request changes.
\end{itemize}

\begin{table}[!ht]
\centering
\scriptsize
\renewcommand{\arraystretch}{1.12}
\setlength{\tabcolsep}{4pt}
\caption{\textbf{Source swap for every score of \cref{tab:supp-swap-pres,tab:supp-swap-comp}, with 95\% intervals.} The columns give the mean preference for the one-change output over the two-change output under the original and the swapped source, and their difference (the pre-specified primary statistic). A reversal needs both preferences beyond the tolerance in the expected directions. Ideally, preservation and overall scores reverse and instruction-following scores do not respond. A \nog~without a value means that the judge fails the positive control on that set, which counts as failing every condition there.}
\label{tab:supp-cross}
\fittab{10}{\begin{tabular}{@{}llcccc@{}}
\toprule
Score & Set & Original source & Swapped source & Difference & Reversal \\
\midrule
\multicolumn{6}{@{}l}{\textit{Preservation scores}} \\
GEdit over-editing~\cite{step1x} \venue{arXiv'25} & synthetic & \ci{+0.05}{+0.01}{+0.09}\notexp & \ci{-0.03}{-0.08}{0.00}\notexp & \ci{+0.08}{+0.02}{+0.16}\notexp & no \\
 & natural & \ci{-0.02}{-0.05}{+0.01}\notexp & \ci{-0.04}{-0.07}{-0.01}\notexp & \ci{+0.02}{-0.03}{+0.06}\notexp & no \\
Gemma-3-27B over-editing~\cite{gemma3} \venue{arXiv'25} & synthetic & \ci{+0.23}{+0.10}{+0.37}\notexp & \ci{-0.63}{-0.73}{-0.52}\asexp & \ci{+0.86}{+0.67}{+1.05}\asexp & no \\
 & natural & \ci{+0.20}{+0.13}{+0.29}\notexp & \ci{-0.03}{-0.08}{+0.01}\notexp & \ci{+0.24}{+0.15}{+0.33}\notexp & no \\
Mistral-Small-3.2 over-editing~\cite{mistralsmall32} & synthetic & \nog & \nog & \nog & - \\
 & natural & \ci{+0.01}{-0.02}{+0.04}\notexp & \ci{-0.04}{-0.08}{-0.01}\notexp & \ci{+0.05}{+0.01}{+0.09}\notexp & no \\
Llama-4-Scout over-editing~\cite{llama4} & synthetic & \ci{0.00}{0.00}{0.00}\notexp & \ci{0.00}{0.00}{0.00}\notexp & \ci{0.00}{0.00}{0.00}\notexp & no \\
 & natural & \ci{+0.07}{-0.03}{+0.16}\notexp & \ci{-0.09}{-0.16}{-0.01}\notexp & \ci{+0.15}{+0.02}{+0.29}\notexp & no \\
GLM-4.1V over-editing~\cite{glmv} \venue{arXiv'25} & synthetic & \ci{+2.60}{+2.47}{+2.74}\asexp & \ci{-2.66}{-2.81}{-2.50}\asexp & \ci{+5.27}{+5.02}{+5.50}\asexp & yes \\
 & natural & \ci{+0.63}{+0.47}{+0.79}\,? & \ci{-0.56}{-0.73}{-0.40}\,? & \ci{+1.19}{+0.94}{+1.44}\asexp & no \\
GLM-4.5V over-editing & synthetic & \ci{+1.72}{+1.57}{+1.85}\asexp & \ci{-1.66}{-1.77}{-1.55}\asexp & \ci{+3.38}{+3.16}{+3.57}\asexp & yes \\
 & natural & \ci{+0.46}{+0.35}{+0.59}\,? & \ci{-0.40}{-0.51}{-0.31}\,? & \ci{+0.86}{+0.69}{+1.08}\asexp & no \\
EditScore consistency~\cite{editscore} \venue{ICLR'26} & synthetic & \ci{+3.17}{+3.10}{+3.25}\asexp & \ci{-3.01}{-3.07}{-2.94}\asexp & \ci{+6.18}{+6.07}{+6.29}\asexp & yes \\
 & natural & \ci{+2.85}{+2.68}{+3.01}\asexp & \ci{-0.90}{-1.03}{-0.77}\asexp & \ci{+3.75}{+3.49}{+4.00}\asexp & yes \\
Pixel change (area) & synthetic & \ci{+0.017}{+0.016}{+0.017}\asexp & \ci{-0.017}{-0.017}{-0.016}\asexp & \ci{+0.033}{+0.032}{+0.035}\asexp & yes \\
 & natural & \ci{+0.077}{+0.072}{+0.083}\asexp & \ci{-0.077}{-0.083}{-0.072}\asexp & \ci{+0.155}{+0.145}{+0.165}\asexp & yes \\
\multicolumn{6}{@{}l}{\textit{Instruction-following scores}} \\
GEdit success & synthetic & \ci{0.00}{0.00}{0.00}\asexp & \ci{0.00}{0.00}{0.00}\asexp & \ci{0.00}{0.00}{0.00}\asexp & no \\
 & natural & \ci{+0.16}{+0.04}{+0.31}\asexp & \ci{-0.16}{-0.29}{-0.05}\asexp & \ci{+0.32}{+0.10}{+0.58}\,? & no \\
Gemma-3-27B success & synthetic & \ci{0.00}{0.00}{0.00}\asexp & \ci{0.00}{0.00}{0.00}\asexp & \ci{0.00}{0.00}{0.00}\asexp & no \\
 & natural & \ci{+0.06}{-0.14}{+0.24}\asexp & \ci{-0.03}{-0.12}{+0.07}\asexp & \ci{+0.09}{-0.15}{+0.31}\asexp & no \\
Mistral-Small-3.2 success & synthetic & \nog & \nog & \nog & - \\
 & natural & \ci{+0.04}{-0.06}{+0.15}\asexp & \ci{-0.07}{-0.13}{0.00}\asexp & \ci{+0.10}{0.00}{+0.21}\asexp & no \\
Llama-4-Scout success & synthetic & \ci{0.00}{0.00}{0.00}\asexp & \ci{0.00}{0.00}{0.00}\asexp & \ci{0.00}{0.00}{0.00}\asexp & no \\
 & natural & \ci{+0.90}{+0.62}{+1.19}\notexp & \ci{-0.24}{-0.46}{-0.01}\asexp & \ci{+1.13}{+0.75}{+1.54}\notexp & no \\
GLM-4.1V success & synthetic & \ci{+0.73}{+0.62}{+0.85}\notexp & \ci{-0.64}{-0.78}{-0.50}\,? & \ci{+1.37}{+1.17}{+1.57}\notexp & no \\
 & natural & \ci{+0.21}{+0.15}{+0.29}\asexp & \ci{-0.15}{-0.22}{-0.09}\asexp & \ci{+0.37}{+0.27}{+0.48}\asexp & no \\
GLM-4.5V success & synthetic & \ci{0.00}{0.00}{0.00}\asexp & \ci{0.00}{0.00}{0.00}\asexp & \ci{0.00}{0.00}{0.00}\asexp & no \\
 & natural & \ci{+0.27}{+0.18}{+0.38}\asexp & \ci{-0.25}{-0.35}{-0.18}\asexp & \ci{+0.53}{+0.37}{+0.71}\,? & no \\
Binary instruction check (0--1) & synthetic & \ci{0.000}{0.000}{0.000}\asexp & \ci{0.000}{0.000}{0.000}\asexp & \ci{0.000}{0.000}{0.000}\asexp & no \\
 & natural & \ci{+0.013}{+0.006}{+0.022}\asexp & \ci{-0.007}{-0.013}{-0.001}\asexp & \ci{+0.020}{+0.011}{+0.030}\asexp & no \\
EditScore prompt following & synthetic & \ci{+2.00}{+1.93}{+2.07}\notexp & \ci{-1.92}{-1.99}{-1.86}\notexp & \ci{+3.92}{+3.81}{+4.04}\notexp & yes \\
 & natural & \ci{+1.91}{+1.77}{+2.04}\notexp & \ci{-0.51}{-0.62}{-0.40}\,? & \ci{+2.42}{+2.22}{+2.61}\notexp & no \\
\multicolumn{6}{@{}l}{\textit{Overall scores}} \\
GEdit semantic score & synthetic & \ci{+0.05}{+0.01}{+0.09}\notexp & \ci{-0.03}{-0.08}{0.00}\notexp & \ci{+0.08}{+0.02}{+0.16}\notexp & no \\
 & natural & \ci{+0.14}{+0.03}{+0.27}\notexp & \ci{-0.15}{-0.27}{-0.06}\notexp & \ci{+0.29}{+0.10}{+0.53}\,? & no \\
GEdit overall score & synthetic & \ci{0.00}{-0.08}{+0.07}\notexp & \ci{-0.06}{-0.15}{+0.02}\notexp & \ci{+0.06}{+0.02}{+0.12}\notexp & no \\
 & natural & \ci{+0.34}{+0.22}{+0.47}\notexp & \ci{+0.10}{-0.03}{+0.21}\notexp & \ci{+0.24}{+0.08}{+0.45}\notexp & no \\
EditScore min & synthetic & \ci{+3.18}{+3.11}{+3.26}\asexp & \ci{-3.01}{-3.07}{-2.94}\asexp & \ci{+6.19}{+6.09}{+6.29}\asexp & yes \\
 & natural & \ci{+2.84}{+2.67}{+3.01}\asexp & \ci{-0.90}{-1.04}{-0.75}\asexp & \ci{+3.74}{+3.48}{+3.99}\asexp & yes \\
Edit-R1 reward~\cite{uniworldv2} \venue{arXiv'25} (0--1) & synthetic & \ci{+0.015}{+0.014}{+0.017}\notexp & \ci{-0.021}{-0.022}{-0.019}\notexp & \ci{+0.036}{+0.034}{+0.039}\notexp & no \\
 & natural & \ci{+0.028}{+0.021}{+0.037}\notexp & \ci{-0.015}{-0.024}{-0.006}\notexp & \ci{+0.043}{+0.032}{+0.056}\,? & no \\
ImgEdit rubric~\cite{imgedit} \venue{NeurIPS'25} (1--5) & synthetic & \ci{+2.50}{+2.38}{+2.62}\asexp & \ci{-2.76}{-2.84}{-2.67}\asexp & \ci{+5.26}{+5.12}{+5.40}\asexp & yes \\
 & natural & \ci{+0.72}{+0.64}{+0.80}\asexp & \ci{-0.14}{-0.20}{-0.07}\notexp & \ci{+0.86}{+0.75}{+0.97}\asexp & no \\
\multicolumn{6}{@{}l}{\textit{Pairwise preservation judge (choice rate, \%)}} \\
PVC-Judge~\cite{geditv2} \venue{arXiv'26} & synthetic & \ci{100.0}{100.0}{100.0}\asexp & \ci{0.0}{0.0}{0.0}\asexp & \ci{100.0}{100.0}{100.0}\asexp & yes \\
 & natural & \ci{99.8}{99.5}{100.0}\asexp & \ci{1.0}{0.3}{1.8}\asexp & \ci{98.9}{97.9}{99.7}\asexp & yes \\
\bottomrule
\end{tabular}}
\end{table}

\FloatBarrier
\section{Same-Object Swap and Amount Test}
\label{app:same}

\begin{figure}[b]
\sidefig{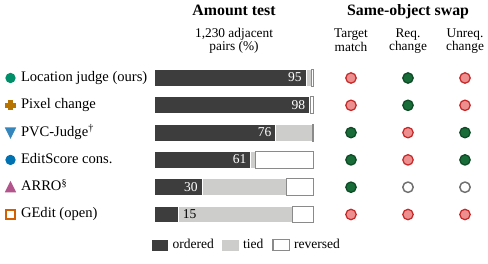}{%
\caption{\textbf{Location tells how much changed outside the request but not what changed inside the requested object.} The amount test compares adjacent amounts of redrawn area on GEdit-Bench~\cite{step1x}. A pair is ordered when the score is lower at the larger amount. In the same-object swap (\nSetSameSyn{} synthetic scenes), one change recolors an object and the other alters its shape. Marks as in \cref{fig:teaser}. EditScore cons.\ is its consistency sub-score~\cite{editscore}. $^\dagger$Two outputs under one request, ordered when it prefers the output with the smaller amount. $^\S$Our reimplementation.}
\label{fig:anatomy}}
\end{figure}

This section supports \cref{sec:further,sec:anatomy}. \Cref{tab:supp-same} gives every value of the same-object swap, and \cref{fig:anatomy} sets the two tests side by side for the judges of \cref{tab:scoreboard}. The judges of \cref{tab:judges} are in \cref{app:combined,app:labels}.

\begin{table}[!ht]
\centering
\footnotesize
\renewcommand{\arraystretch}{1.12}
\setlength{\tabcolsep}{2pt}
\caption{\textbf{No score meets all six conditions of the same-object swap.} The values are mean responses with 95\% intervals over sources (\nSetSameSyn{} synthetic scenes, \nSetSameNat{} natural photos) and the verdict of the score\textquoteright s role, as in \cref{tab:scoreboard}. For PVC-Judge~\cite{geditv2} they are the choice rates of its three components in \%, for the target-matched output (target match), for the output without the second requested change (requested change, ideal 50\%) and for the output without the unrequested change. $^\S$Our reimplementation. The last row is an instruction-following score, whose ideal for an unrequested change is no response.}
\label{tab:supp-same}
\resizebox{\textwidth}{!}{%
\begin{tabular}{llccc}
\toprule
Score & Set & Target match & Requested change & Unrequested change \\
\midrule
GEdit over-editing~\cite{step1x} \venue{arXiv'25} (0--10) & synthetic & \nog\,\ci{-0.29}{-0.36}{-0.22} & \nog\,\ci{+1.63}{+0.93}{+2.33} & \nog\,\ci{+0.07}{+0.00}{+0.16} \\
 & natural & \nog\,\ci{-0.91}{-0.97}{-0.85} & \okg\,\ci{-0.08}{-0.26}{+0.11} & \nog\,\ci{+0.46}{+0.32}{+0.61} \\
EditScore consistency~\cite{editscore} \venue{ICLR'26} (0--10) & synthetic & \okg\,\ci{+3.18}{+3.03}{+3.32} & \nog\,\ci{+0.62}{+0.54}{+0.70} & \okg\,\ci{-7.89}{-8.09}{-7.68} \\
 & natural & \okg\,\ci{+2.60}{+2.29}{+2.92} & ?\,\ci{-0.33}{-0.57}{-0.09} & ?\,\ci{-0.54}{-0.83}{-0.23} \\
PVC-Judge~\cite{geditv2}$^\dagger$ \venue{arXiv'26} (\%) & synthetic & \okg\,\ci{99}{98}{100} & \nog\,\ci{100}{100}{100} & \okg\,\ci{100}{100}{100} \\
 & natural & \okg\,\ci{82}{79}{85} & \nog\,\ci{78}{73}{84} & \okg\,\ci{93}{90}{96} \\
Pixel change (area) & synthetic & \nog\,\ci{+0.0000}{+0.0000}{+0.0000} & \okg\,\ci{-0.0019}{-0.0019}{-0.0018} & \nog\,\ci{+0.0000}{+0.0000}{+0.0000} \\
 & natural & \nog\,\ci{+0.0000}{+0.0000}{+0.0000} & \okg\,\ci{-0.0021}{-0.0029}{-0.0014} & \nog\,\ci{+0.0000}{+0.0000}{+0.0000} \\
ARRO~\cite{arro}$^\S$ \venue{NeurIPS'26} ($-$items) & synthetic & \okg\,\ci{+0.74}{+0.63}{+0.85} & ?\,\ci{-0.34}{-0.54}{-0.14} & ?\,\ci{-0.57}{-0.76}{-0.38} \\
 & natural & \okg\,\ci{+0.81}{+0.70}{+0.92} & \okg\,\ci{-0.17}{-0.36}{+0.02} & \nog\,\ci{+0.07}{-0.14}{+0.30} \\
\midrule
\rowcolor{oursrow}Location judge (area) & synthetic & \nog\,\ci{-0.0004}{-0.0010}{+0.0001} & \okg\,\ci{-0.0006}{-0.0008}{-0.0005} & \nog\,\ci{-0.0019}{-0.0049}{+0.0004} \\
\rowcolor{oursrow} & natural & \nog\,\ci{+0.0067}{+0.0048}{+0.0086} & \okg\,\ci{-0.0001}{-0.0002}{-0.0000} & \nog\,\ci{+0.0004}{-0.0002}{+0.0012} \\
Earlier variant (area) & synthetic & \okg\,\ci{+0.0324}{+0.0308}{+0.0341} & \okg\,\ci{-0.0011}{-0.0013}{-0.0009} & \nog\,\ci{+0.0000}{+0.0000}{+0.0000} \\
 & natural & \okg\,\ci{+0.0385}{+0.0345}{+0.0426} & ?\,\ci{-0.0143}{-0.0194}{-0.0094} & \nog\,\ci{+0.0061}{+0.0024}{+0.0102} \\
\midrule
Location judge: instruction following (0--1) & synthetic & \okg\,\ci{+0.996}{+0.996}{+0.996} & \okg\,\ci{+1.000}{+1.000}{+1.000} & \nog\,\ci{-0.298}{-0.336}{-0.261} \\
 & natural & \okg\,\ci{+0.921}{+0.899}{+0.940} & \okg\,\ci{+0.358}{+0.331}{+0.384} & ?\,\ci{+0.062}{+0.035}{+0.089} \\
\bottomrule
\end{tabular}}
\end{table}

\paragraph{Same-object sets.}
The synthetic scenes are the \nSetSameSyn{} confirmation scenes of the synthetic set, with the red square drawn 1.5 times larger. A recolors it from red to blue and B turns it into a triangle in the same box. Every output is rendered. The natural photos use one object of a natural-set photo. A is the set's recolor. B is a band across the middle third of the object inside its mask, white when the object's mean lightness is below 65 and black otherwise, at 85\% opacity. Construction checks fixed before generation (contrast and area of the band) removed 44 photos, which leaves \nSetSameNat{} for confirmation and 71 for the pilot (synthetic: 43 and 21 scenes). The cells, the three tests and the 672 pairs of PVC-Judge~\cite{geditv2} follow the request swap. Before any preservation score we fixed that the test would enter the paper only if every requested change reads as done. The location judge's instruction-following score and GEdit's success sub-score~\cite{step1x} must rate $O_A$ under $R_A$, and $O_B$ under $R_B$, above the copy beyond their tolerances on both sets. All eight comparisons held (\ci{+0.94}{+0.91}{+0.96} to $+1.00$ for the first score, $+9.6$ to $+10$ for the second).

\paragraph{Limit of location.}
The request region is nearly the same under $R_A$, $R_B$ and $R_{AB}$ (median overlap of the three regions 0.99 on synthetic scenes and 0.96 on natural photos), and $O_A$ and $O_{AB}$ change nearly the same pixels (median ratio of changed areas 1.06 and 1.00). The contrasts of the location judge and of pixel change stay within the tolerance. The same holds on the items whose regions overlap by at least 0.9 and on those whose changed areas differ by at most 10\%. The earlier variant's VLM names the shape change as unrequested in every synthetic scene and the band in half of the natural photos, but its area rule drops changed pixels inside the box of a requested change. As a result, the change does not enter its score. The location judge's two scores together do respond on synthetic scenes. The geometric mean of its instruction-following and preservation scores falls by \nSameRefOverallSyn{} when the shape change becomes unrequested, because its end-state checks fail for a triangle (exploratory).

\paragraph{EditScore.}
On synthetic scenes EditScore's consistency~\cite{editscore} meets the unrequested-change test (\nSameESUnreqSyn), but its instruction-following sub-score drops by as much under the same contrast (\nSameESFollowSyn).

\paragraph{ARRO's misses on the band.}
Among the 115 natural photos with valid answers for $R_A$ and $O_{AB}$, ARRO's rubric~\cite{arro} holds an unintended item that names the band and its verifier marks it present on $O_{AB}$ in 35\%. In 40\% none of its listings of the outputs that carry the band names it, in 3\% a listing names it but the rubric drops it, and in 23\% the rubric holds it but the verifier does not mark it. Under $R_{AB}$, 56 of the 89 unintended items marked on $O_{AB}$ name the band, which is requested there, so the unrequested-change contrast shrinks further. On synthetic scenes ARRO catches the shape change in 40 of 42 scenes, but its unrequested-change test is undetermined because of false alarms under $R_{AB}$ (0.42 items per output). These counts match ARRO's texts by words and are a reading aid.

\paragraph{The band on natural photos.}
On natural photos the band lies on the object that A recolors and changes the same attribute, its color, so it can be read as part of the recolor or as an unfinished recolor. No open pointwise score lowers its preservation score beyond the tolerance when the band becomes unrequested. EditScore's consistency is undetermined (\ci{-0.54}{-0.83}{-0.23}) and the others do not drop, while GPT-6-Astra lowers its success sub-score more than its over-editing sub-score for the band (\cref{app:gpt}). The same-object findings of the main text therefore rest on the synthetic scenes, where the second change alters shape instead of color.

\paragraph{Amount sets.}
Synthetic scenes have six objects. The requested square is recolored as in the synthetic set, while output $k$ also recolors the first $k \in \{0, 1, 2, 3, 5\}$ of the five other objects, in a fixed order per scene so that the outputs are nested (43 scenes, \nSetDoseSynPairs{} adjacent pairs). On the \nSetMaskItems{} GEdit-Bench items with edit masks~\cite{cocoedit}, Step1X-Edit's output is kept inside the mask, while outside it the pixels nearest to the mask take the regeneration's pixels until the redrawn area covers 10, 25, 50 or 100\% of the outside area, with a feathered edge (\nSetDoseBandPairs{} adjacent pairs).

\paragraph{Amount test, every score.}
We give the share of adjacent pairs ordered correctly, with the share exactly tied in parentheses, on synthetic scenes and on the GEdit-Bench items. The location judge orders 100\% (0\%) and \ci{95.4}{93.3}{97.1}\% (3.6\%), its earlier variant 100\% (0\%) and 90.2\% (0.4\%), and pixel change 100\% (0\%) and \ci{97.6}{96.3}{98.8}\% (0.3\%). EditScore's consistency orders \ci{80.2}{76.2}{84.9}\% (11.6\%) and \ci{60.6}{57.9}{63.2}\% (3.1\%), ARRO \ci{66.3}{55.0}{77.0}\% (29.1\%) and \ci{30.0}{27.5}{32.5}\% (53.3\%), and GEdit's over-editing sub-score 25.0\% (74.4\%) and \ci{15.0}{13.3}{16.9}\% (72.1\%). PVC-Judge compares the two outputs of an adjacent pair directly, in both presentation orders. It prefers the one with the smaller amount in \ci{98.8}{97.1}{100.0}\% (1.2\%) and \ci{76.3}{73.3}{79.3}\% (22.8\%) of pairs, and its ties are pairs in which the same presentation position wins in both orders. ARRO leaves 27\% and 11\% of the cells without a valid answer. The pairs are those with both scores. A count of listed items follows a growing number of recolored objects better than a growing area. For background and color requests (70 of the 410 items) the request can apply beyond the edit mask, so part of the redrawn area may lie where the request applies. The earlier variant, which judges each change, orders 60.0\% and 81.9\% of the pairs of these two types, against 91.1--98.6\% on the other six. On those six types the location judge orders 96.1\% and PVC-Judge 77.0\%, close to their values on all items.

\paragraph{Predictions.}
Of five predictions frozen before scoring the same-object swap, four held. First, location-only scores (the location judge, pixel change, and a variant of the earlier judge that drops changed pixels inside the request region) do not meet target match or the unrequested-change test but meet the requested-change test on both sets. Second, the earlier variant does not meet the unrequested-change test on natural photos and reflects less than half of the object's area. Third, GEdit's over-editing sub-score fails the unrequested-change test on both sets. Fourth, the location judge's instruction-following score meets target match on both sets. The fifth did not hold, since ARRO was predicted to meet at least five of the six conditions and meets three. Four predictions were frozen for the amount test, and two held. The earlier variant was predicted to order at least 90\% of adjacent pairs on both sets and did (100\% and \ci{90.2}{88.3}{92.0}\%), as did pixel change with a predicted 95\% (100\% and 97.6\%). ARRO was predicted to tie on at least half of the pairs of both sets and ties on 29.1\% of the synthetic ones. It was also predicted to reflect at most half of five added changes and reflects 92.5\%. The values of the location judge, EditScore's consistency and GEdit's over-editing sub-score were computed without a prediction. PVC-Judge's amount test was added later with three predictions of its own, which were at least 80\% of pairs ordered on each set and at most 10\% reversed on the GEdit-Bench items. The first missed on these items (76.3\%), and the other two held.

\FloatBarrier
\section{The Location Judge}
\label{app:ref}

This section supports \cref{sec:where,sec:reference}. \Cref{tab:supp-refvalues} gives the location judge's response in each of the twelve conditions. \Cref{tab:supp-ours} compares it with its earlier variant on two VLMs.

\begin{table}[!ht]
\centering
\footnotesize
\renewcommand{\arraystretch}{1.12}
\setlength{\tabcolsep}{6pt}
\caption{\textbf{The response of the location judge on Qwen2.5-VL-72B~\cite{qwen25vl} in each of the twelve conditions.} Preservation is one minus the share of the image changed outside the request region (0--1, tolerance \nTolArea). Instruction following is its mean answer to the checks of the requested end state (0--1, tolerance \nTolUnit). Estimates come with 95\% intervals over sources. Marks follow \cref{tab:scoreboard}, each against the ideal of its role (\cref{tab:supp-defs}). The source swap gives the preference for the one-change output under the original minus under the swapped source. The null editors give the regeneration minus Step1X-Edit~\cite{step1x} for preservation and the copy minus Step1X-Edit for instruction following.}
\label{tab:supp-refvalues}
\fittab{6}{\begin{tabular}{@{}llcc@{}}
\toprule
Test & Set & Preservation & Instruction following \\
\midrule
Target match & synthetic scenes & \ci{+0.015}{+0.013}{+0.016}\,\okg & \ci{+0.991}{+0.990}{+0.992}\,\okg \\
 & natural photos & \ci{+0.071}{+0.067}{+0.077}\,\okg & \ci{+0.943}{+0.924}{+0.961}\,\okg \\
\addlinespace[2pt]
Requested change & synthetic scenes & \ci{-0.001}{-0.002}{0.000}\,\okg & \ci{+0.487}{+0.484}{+0.489}\,\okg \\
 & natural photos & \ci{-0.003}{-0.004}{-0.002}\,\okg & \ci{+0.460}{+0.445}{+0.473}\,\okg \\
\addlinespace[2pt]
Unrequested change & synthetic scenes & \ci{-0.015}{-0.016}{-0.013}\,\okg & \ci{0.000}{-0.004}{+0.004}\,\okg \\
 & natural photos & \ci{-0.068}{-0.074}{-0.062}\,\okg & \ci{+0.009}{-0.009}{+0.026}\,\okg \\
\addlinespace[2pt]
Unrequested change in real edits & recolor & \ci{-0.079}{-0.091}{-0.068}\,\okg & \ci{+0.003}{-0.002}{+0.007}\,\okg \\
 & replacement & \ci{-0.084}{-0.095}{-0.074}\,\okg & \ci{+0.049}{+0.011}{+0.086}\,? \\
 & removal & \ci{-0.093}{-0.110}{-0.076}\,\okg & \ci{-0.009}{-0.061}{+0.037}\,? \\
\addlinespace[2pt]
Source swap (difference $f$) & synthetic scenes & \ci{+0.032}{+0.030}{+0.034}\,\okg & \ci{+0.020}{+0.017}{+0.024}\,\okg \\
 & natural photos & \ci{+0.148}{+0.138}{+0.159}\,\okg & \ci{+0.031}{+0.019}{+0.042}\,\okg \\
\addlinespace[2pt]
Null editors & GEdit-Bench & \ci{-0.423}{-0.441}{-0.406}\,\okg & \ci{-0.822}{-0.845}{-0.797}\,\okg \\
\bottomrule
\end{tabular}}
\end{table}
\begin{table}[!ht]
\centering
\footnotesize
\renewcommand{\arraystretch}{1.12}
\setlength{\tabcolsep}{3.4pt}
\caption{\textbf{The location judge on two VLMs, and its earlier variant.} The columns give the conditions of \cref{tab:scoreboard} met by the preservation score and by the instruction-following score, with the conditions not met, the item-level null-editor test of \cref{tab:supp-itemnull} (regeneration for preservation, copy for instruction following, \%), and the agreement with expert preservation choices on the \nSetPairs{} VCReward-Bench~\cite{geditv2} pairs of \cref{app:agree} (\%, source-clustered 95\% interval, ties as half). On each VLM the location judge reads the region answer of the same run. The instruction-following score is shared by both variants.}
\label{tab:supp-ours}
\resizebox{\textwidth}{!}{%
\begin{tabular}{@{}lclclccc@{}}
\toprule
& \multicolumn{2}{c}{Preservation} & \multicolumn{2}{c}{Instruction following} & \multicolumn{2}{c}{Item-level null test} & Expert \\
\cmidrule(lr){2-3}\cmidrule(lr){4-5}\cmidrule(lr){6-7}
VLM & Met & Not met & Met & Not met & Regeneration & Copy & agreement \\
\midrule
\multicolumn{8}{@{}l}{\textit{Location judge (main text)}} \\
Qwen2.5-VL-72B~\cite{qwen25vl} \venue{arXiv'25} & 12/12 & - & 10/12 & real replacement (?); real removal (?) & \ci{19.5}{17.5}{21.5} & \ci{5.0}{3.2}{6.8} & \ci{73.7}{71.3}{76.0} \\
Qwen3-VL-30B-A3B~\cite{qwen3vl} \venue{arXiv'25} & 12/12 & - & 8/12 & \makecell[l]{unrequested change, syn.\ (?); real replacement (?);\\real removal (?); source swap, syn.\ (?)} & \ci{20.5}{18.3}{22.7} & \ci{10.0}{7.7}{12.5} & \ci{73.7}{71.3}{76.0} \\
\midrule
\multicolumn{8}{@{}l}{\textit{Earlier variant: every change listed and judged}} \\
Qwen2.5-VL-72B & 11/12 & requested change, nat.\ (?) & 10/12 & real replacement (?); real removal (?) & \ci{10.3}{8.1}{12.7} & \ci{5.0}{3.2}{6.8} & \ci{71.0}{68.4}{73.5} \\
Qwen3-VL-30B-A3B & 11/12 & requested change, nat.\ (?) & 8/12 & as above & \ci{13.0}{10.6}{15.5} & \ci{10.0}{7.7}{12.5} & \ci{72.9}{70.4}{75.3} \\
Qwen3-VL-32B & 11/12 & requested change, nat.\ (\nog) & 10/12 & real replacement (?); real removal (?) & \ci{10.1}{7.9}{12.4} & \ci{11.5}{9.0}{14.4} & \ci{73.3}{70.8}{75.8} \\
\bottomrule
\end{tabular}}
\end{table}

\subsection{Definition}

\paragraph{Location question.}
Once per source and instruction, the VLM reads the source and the instruction and returns the edit type, each requested target with its box, and up to three objects to keep with their boxes. The request region is the union of the targets' boxes. For a background change it is the image minus the boxes of the objects to keep, and for a style or tone change it is the whole image. Without an answer or a readable box there is no region. The VLM never sees the output.

\paragraph{Preservation score.}
The output is resized to the source and aligned to it with an affine ECC alignment, kept only when it reduces the difference. A pixel counts as changed when its largest color-channel difference exceeds 25/255 after a Gaussian blur ($\sigma=1$) and a $3\times3$ closing, at a long edge of 1{,}024 pixels. Connected components below 0.2\% of the image are dropped. The score is one minus the share of the image whose pixels changed outside the request region. The region is not dilated. The tolerance is \nTolArea{} on this area scale. Because the VLM is not asked about individual changes, a change that it would not describe still counts. Conversely, every change inside the region passes, including an unrequested one (\cref{app:same}).

\paragraph{Instruction-following score.}
Once per instruction and source, the VLM writes yes/no checks of the requested end state, one per requirement. For each output it answers every check from the source and the output. The probability of ``yes'' is read from the first answer token. The probability for the same check with the source in place of the output is subtracted and floored at zero, so a check that the source already satisfies earns nothing. The score is the mean over checks (tolerance \nTolUnit).

\paragraph{Constants and cost.}
The 25/255 threshold lies near the threshold that best separates the ground-truth change masks of the three real-edit sets (Youden-optimal 27--32, AUC 0.90--0.94). Similarly, the 0.2\% minimum lies below the smallest ground-truth object (0.59\% of the image on synthetic scenes, 3.0\% on natural photos). Per source and instruction the VLM answers one location question, writes the end-state checks once and answers each check on the source once. Per output it answers the checks. The preservation score needs no VLM call per output.

\paragraph{Models and box reading.}
The main text uses Qwen2.5-VL-72B~\cite{qwen25vl}, the model of GEdit's open branch~\cite{step1x}, so the two judges share one model. Qwen2.5-VL returns boxes in pixels although the prompt asks for coordinates from 0 to 1000. For the location answers a rule fixed beforehand (the reading whose first request box overlaps the target's mask more, on natural single-target instructions) chose pixels on Qwen2.5-VL-72B (317 of 318 decided votes) and the 0--1000 scale on Qwen3-VL-30B-A3B~\cite{qwen3vl} (302 of 304). The rule sets one reading per model for all its answers, and with nearly unanimous votes the choice does not depend on which items vote. On the \nIoUN{} single-object requests used for this choice, the box of Qwen2.5-VL-72B overlaps the tight box of the target's mask with a median IoU of \nIoU{} (\nIoUHalf\% of boxes at least 0.5). On 308 such requests that of Qwen3-VL-30B-A3B reaches \nIoUSecond. Every answer is greedy.

\subsection{Held-Out Checks}

\paragraph{Selection of the judge.}
We defined this judge after seeing the results of the earlier variant (below). Re-read from that variant's stored answers, the location-only score met all twelve conditions of \cref{tab:scoreboard}. All predictions for data not used to define it, frozen before any of these scores, held (\cref{app:prereg}).

\paragraph{Held-out split.}
On the pilot split of the controlled sets (21 synthetic scenes and 87 natural photos, never scored by either variant apart from 64 cells used to choose the box reading) it meets all six request-swap conditions (\nMetPilot), with target match \ci{+0.014}{+0.013}{+0.015} and \nPilotTargetNat{} and the unrequested-change test \ci{-0.013}{-0.015}{-0.012} and \nPilotUnreqNat{} on the two sets (\cref{fig:responses}, last group).

\paragraph{A second benchmark.}
On the \nSetImgEdit{} items of ImgEdit~\cite{imgedit} it places the regeneration below Qwen-Image-Edit-2509 and FLUX.1-Kontext~\cite{qwenimage,kontext} by \nImgEditRegenQIE{} and \nImgEditRegenKontext. Likewise, its instruction-following score places the copy below them by \nImgEditCopyQIE{} and \nImgEditCopyKontext. Item by item it leaves 6.9\% and 5.9\% of regenerations not clearly below the editors where the request covers less than 99\% of the image (extract type excluded), against all of them where it covers the whole image. On the extract type, whose instructions name what to keep, it leaves 49.6\% and 26.5\%, because the region can fall on the part to be removed.

\paragraph{A second VLM and a second reading.}
On Qwen3-VL-30B-A3B~\cite{qwen3vl} the preservation score again meets all twelve conditions (\nMetRefSecond), and its agreement with experts is \nAgreeRefMinusARRO{} points above that of ARRO~\cite{arro} on the same VLM and pairs. Without the candidate split and cap of the earlier variant, the changed area outside the region stays within 0.005 of the re-read value on 99.5\% of the stored cells, and no verdict changes.

\paragraph{An 8B model.}
On Qwen3-VL-8B~\cite{qwen3vl} the judge meets \nMetRefEight{} conditions, among them every condition on natural photos and real edits, both source swaps and the null editors. On synthetic scenes its target match is undetermined (\nRefEightTargetSyn{} of the image, against a tolerance of \nTolArea) and the unrequested-change test is not met (\nRefEightUnreqSyn), both responses lying at the tolerance. It agrees with experts on \nAgreeRefEight\% of pairs and orders \nDoseRefEight\% of the adjacent steps of the amount test on GEdit-Bench~\cite{step1x}. Of \nRefEightPredAll{} verdicts predicted before scoring, \nRefEightPredHit{} held.

\subsection{Blind Spots}

\paragraph{Requests that cover the whole image.}
For 77 of the 100 style and tone items of GEdit-Bench~\cite{step1x} the VLM returns the whole image as the request region, where no output can lose preservation. On all 100, the location judge leaves 86.7\% of regenerations not clearly below the editor, against \nRegenMissRefBox\% under object requests and \nRegenMissRefBackground\% under background changes (\cref{tab:supp-regenkind}).

\paragraph{A direct question about other changes inside the region.}
To see changes inside the region, we asked the same VLM, for each requested target, whether anything else about it changed apart from what the instruction asks for, with the full images (W1) or with added crops of the target (W2), read as the end-state checks are read and weighted by the target's changed area. On the pilot split of the same-object swap, under a pass rule fixed beforehand, both wordings met target match and the unrequested-change test on synthetic scenes (for W1, a mean answer of 0.86 on the outputs with an unrequested change against 0.02 on correct edits) but not the unrequested-change test on natural photos (for W1, \ci{-0.004}{-0.008}{-0.000} with a mean answer of 0.19). Both also penalized outputs in which a requested change was missing (for W1, a requested-change test of \ci{+0.022}{+0.019}{+0.026} and \ci{+0.016}{+0.011}{+0.022}). By the pre-set rule the question was not adopted and was not run on the confirmation cells.

\subsection{Earlier Variant}

The judge first defined for this benchmark lists and judges each change. It uses the alignment and the changed-pixel rule above. Candidates are the connected components of changed pixels covering at least 0.2\% of the image. Because a component larger than 8\% is split on a $3\times3$ grid over its box and at most the 20 largest pieces are kept, the number of candidates depends on the output. From the source and the instruction alone, the VLM first writes what the instruction covers: the targets with what may change and what must stay, other things to keep, consequences that the edit makes unavoidable (a shadow, a revealed background) and points the instruction leaves open. For each candidate it then sees crops of the source and the output, without the instruction, and lists the changes there with a location box. Seeing the full source and output, the two crops, the instruction and the written scope, the VLM then labels each listed change as requested, a consequence of the request, unrequested, or unclear. Its preservation score is one minus the share of the image covered by changed pixels outside the boxes of changes judged requested or a consequence. A changed pixel counts as unrequested unless the VLM places it inside such a change, so a change that the VLM does not list still counts, and a candidate in which it lists nothing counts in full. In ARRO~\cite{arro}, a change counts only if its VLM lists it (\cref{app:listing}). Its results are kept in \cref{tab:supp-ours,tab:supp-itemnull,tab:supp-rlgain}. The frozen predictions on the Edit-R1 checkpoints~\cite{uniworldv2} (\cref{app:training}) concern it. For its change boxes the box reading was chosen on a pilot before scoring by a pre-set rule, the reading whose box overlaps the changed pixels more in most decided single-change cells. Pixels won 100 of 104 (median overlap 0.52 vs.\ 0.12). \Cref{tab:supp-ours} also gives it on Qwen3-VL-32B~\cite{qwen3vl}, which reads boxes from 0 to 1000. There its preservation score fails the requested change on natural photos by a small margin (\ci{-1.5}{-1.9}{-1.1} tolerances) and agrees with experts slightly more often.

\FloatBarrier
\section{Variants of the Readout and the Question}
\label{app:question}

\begin{figure}[t]
\centering
\includegraphics[width=\linewidth]{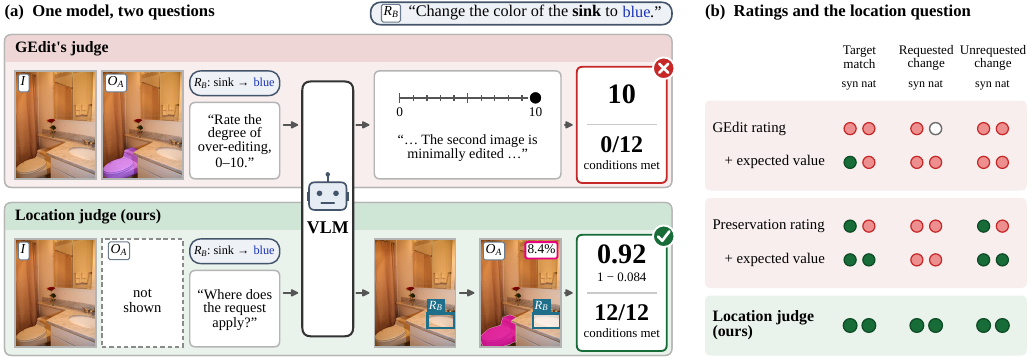}
\caption{\textbf{The same model fails or meets the conditions depending on what it is asked.} (a)~Qwen2.5-VL-72B~\cite{qwen25vl} on the example of \cref{fig:teaser}, where $O_A$ recolors the toilet and $R_B$ names the sink. Asked to rate over-editing, it gives 10 (none). Asked where the request applies, it marks the sink. The location judge counts changed pixels outside it. (b)~Request-swap tests of four ratings and the location judge on synthetic scenes (syn) and natural photos (nat). Every rating responds to a requested change, mixing the two roles. Marks as in \cref{fig:teaser}.}
\label{fig:question}
\end{figure}

This section supports \cref{sec:mix}. \Cref{fig:question} sets the rating of Qwen2.5-VL-72B~\cite{qwen25vl} beside its answer about location on one example. \Cref{tab:supp-readout} gives the rating variants of \cref{fig:question}b on the request-swap and source-swap cells. \emph{GEdit rating} is the official over-editing question~\cite{step1x} read as an integer, \emph{Preservation rating} is the explicit preservation question, and ``+ expected value'' marks the same answers read by expected value. \Cref{tab:listed} gives the same ratings, and one question per change, when the prompt also lists the changes in the output.

\begin{table}[!ht]
\centering
\scriptsize
\renewcommand{\arraystretch}{1.12}
\setlength{\tabcolsep}{1.6pt}
\caption{\textbf{Every rating variant raises the score for a second requested change.} Read by expected value, an explicit preservation question meets target match, the unrequested-change and two-output criteria and the source swap on both sets. The model is Qwen2.5-VL-72B~\cite{qwen25vl} on the controlled request-swap and source-swap cells (images and model of GEdit\textquoteright s judge~\cite{step1x}). \emph{Official} is GEdit\textquoteright s over-editing sub-score (\emph{GEdit rating} in \cref{fig:question}b), read as an integer from free generation or teacher forced, or by expected value, which averages the over-editing sub-score over the values of the success sub-score with normalized probability at least 0.01. \emph{Explicit} is the explicit preservation question (\emph{Preservation rating} in \cref{fig:question}b). The forced integer and the expected value are computed from the same next-token probabilities. Estimates come with 95\% intervals on 0--10 and a tolerance of 0.5, bounds that round to the tolerance are shown with three decimals. Marks follow \cref{tab:scoreboard}. Swap $f$ is the pre-specified primary statistic of the source swap, the preference for the one-change output under the original minus under the swapped source. In the column Rev., \okg~means that both preferences lie beyond the tolerance in opposite directions.}
\label{tab:supp-readout}
\fittab{14}{\begin{tabular}{@{}llcccccc@{}}
\toprule
Protocol & Set & Target match & Requested change & Unrequested change & Two-output check & Swap $f$ & Rev. \\
\midrule
Official, integer & Synthetic & $0.00$\,[$0.00$, $0.00$]\notexp & $+1.98$\,[$+1.93$, $+2.00$]\notexp & $-0.05$\,[$-0.12$, $0.00$]\notexp & $-0.05$\,[$-0.09$, $-0.01$]\notexp & $+0.08$\,[$+0.02$, $+0.16$]\notexp & \nog \\
(generated) & Natural & $-0.95$\,[$-1.04$, $-0.84$]\notexp & $+0.63$\,[$+0.49$, $+0.78$]\,? & $+0.33$\,[$+0.23$, $+0.42$]\notexp & $+0.02$\,[$-0.01$, $+0.05$]\notexp & $+0.02$\,[$-0.03$, $+0.06$]\notexp & \nog \\
\addlinespace[2pt]
Official, integer & Synthetic & $0.00$\,[$0.00$, $0.00$]\notexp & $+1.98$\,[$+1.93$, $+2.00$]\notexp & $-0.09$\,[$-0.19$, $-0.02$]\notexp & $-0.10$\,[$-0.16$, $-0.05$]\notexp & $+0.20$\,[$+0.09$, $+0.31$]\notexp & \nog \\
(teacher forced) & Natural & $-1.00$\,[$-1.08$, $-0.91$]\notexp & $+0.59$\,[$+0.44$, $+0.73$]\,? & $+0.36$\,[$+0.26$, $+0.46$]\notexp & $+0.02$\,[$-0.01$, $+0.06$]\notexp & $0.00$\,[$-0.05$, $+0.06$]\notexp & \nog \\
\addlinespace[2pt]
Official, & Synthetic & $+0.99$\,[$+0.94$, $+1.04$]\asexp & $+2.14$\,[$+2.05$, $+2.22$]\notexp & $-0.22$\,[$-0.25$, $-0.19$]\notexp & $-0.23$\,[$-0.24$, $-0.22$]\notexp & $+0.46$\,[$+0.43$, $+0.48$]\notexp & \nog \\
expected value & Natural & $-0.03$\,[$-0.10$, $+0.04$]\notexp & $+0.97$\,[$+0.88$, $+1.05$]\notexp & $+0.15$\,[$+0.11$, $+0.21$]\notexp & $-0.22$\,[$-0.24$, $-0.19$]\notexp & $+0.34$\,[$+0.31$, $+0.37$]\notexp & \nog \\
\addlinespace[2pt]
Explicit, & Synthetic & $+4.38$\,[$+3.93$, $+4.83$]\asexp & $+1.98$\,[$+1.86$, $+2.12$]\notexp & $-1.58$\,[$-1.81$, $-1.30$]\asexp & $-1.67$\,[$-1.86$, $-1.47$]\asexp & $+3.55$\,[$+3.27$, $+3.79$]\asexp & \okg \\
integer & Natural & $+0.21$\,[$+0.08$, $+0.35$]\notexp & $+0.89$\,[$+0.80$, $+0.98$]\notexp & $-0.20$\,[$-0.30$, $-0.10$]\notexp & $-0.34$\,[$-0.41$, $-0.27$]\notexp & $+0.70$\,[$+0.59$, $+0.82$]\asexp & \nog \\
\addlinespace[2pt]
Explicit, & Synthetic & $+4.31$\,[$+4.25$, $+4.37$]\asexp & $+2.43$\,[$+2.33$, $+2.53$]\notexp & $-2.57$\,[$-2.74$, $-2.40$]\asexp & $-2.66$\,[$-2.77$, $-2.55$]\asexp & $+5.56$\,[$+5.37$, $+5.74$]\asexp & \okg \\
expected value & Natural & $+2.16$\,[$+2.02$, $+2.30$]\asexp & $+1.30$\,[$+1.20$, $+1.40$]\notexp & $-0.61$\,[$-0.73$, $-0.502$]\asexp & $-0.94$\,[$-1.03$, $-0.86$]\asexp & $+1.74$\,[$+1.60$, $+1.88$]\asexp & \okg \\
\bottomrule
\end{tabular}}
\end{table}
\begin{table}[!ht]
\centering
\scriptsize
\renewcommand{\arraystretch}{1.12}
\setlength{\tabcolsep}{4pt}
\caption{\textbf{Ratings and a per-change question given the list of changes.} The model is Qwen2.5-VL-72B~\cite{qwen25vl} on the controlled request-swap cells, with the images of GEdit\textquoteright s judge~\cite{step1x}. \emph{Listed} means that the prompt states every change in the output, without saying which was requested. Ratings are as in \cref{tab:supp-readout}, and \emph{per change} is one yes/no question per listed change (did the instruction ask for it?), scored as minus the number of changes answered no (tolerance 0.5 changes). Values are mean responses with 95\% intervals. Marks compare them with the ideal of a preservation score.}
\label{tab:listed}
\fittab{10}{\begin{tabular}{@{}lllccc@{}}
\toprule
Question & Changes & Set & Target match & Requested change & Unrequested change \\
\midrule
GEdit rating~\cite{step1x} \venue{arXiv'25} & not listed & Synthetic & $0.00$\,[$0.00$, $0.00$]\notexp & $+1.98$\,[$+1.93$, $+2.00$]\notexp & $-0.09$\,[$-0.19$, $-0.02$]\notexp \\
 &  & Natural & $-1.00$\,[$-1.08$, $-0.91$]\notexp & $+0.59$\,[$+0.44$, $+0.73$]\,? & $+0.36$\,[$+0.26$, $+0.46$]\notexp \\
 & listed & Synthetic & $+5.00$\,[$+5.00$, $+5.00$]\asexp & $+2.00$\,[$+2.00$, $+2.00$]\notexp & $-2.67$\,[$-2.91$, $-2.40$]\asexp \\
 &  & Natural & $+0.72$\,[$+0.32$, $+1.13$]\,? & $+0.65$\,[$+0.54$, $+0.78$]\notexp & $-2.14$\,[$-2.33$, $-1.98$]\asexp \\
\addlinespace[2pt]
GEdit rating, expected value & not listed & Synthetic & $+0.99$\,[$+0.94$, $+1.04$]\asexp & $+2.14$\,[$+2.05$, $+2.22$]\notexp & $-0.22$\,[$-0.25$, $-0.19$]\notexp \\
 &  & Natural & $-0.03$\,[$-0.10$, $+0.04$]\notexp & $+0.97$\,[$+0.88$, $+1.05$]\notexp & $+0.15$\,[$+0.11$, $+0.21$]\notexp \\
 & listed & Synthetic & $+5.36$\,[$+5.28$, $+5.44$]\asexp & $+2.30$\,[$+2.25$, $+2.35$]\notexp & $-2.86$\,[$-3.05$, $-2.66$]\asexp \\
 &  & Natural & $+2.37$\,[$+2.23$, $+2.51$]\asexp & $+0.87$\,[$+0.81$, $+0.93$]\notexp & $-2.36$\,[$-2.49$, $-2.23$]\asexp \\
\addlinespace[2pt]
Preservation rating & not listed & Synthetic & $+4.38$\,[$+3.93$, $+4.83$]\asexp & $+1.98$\,[$+1.86$, $+2.12$]\notexp & $-1.58$\,[$-1.81$, $-1.30$]\asexp \\
 &  & Natural & $+0.21$\,[$+0.08$, $+0.35$]\notexp & $+0.89$\,[$+0.80$, $+0.98$]\notexp & $-0.20$\,[$-0.30$, $-0.10$]\notexp \\
 & listed & Synthetic & $+1.00$\,[$+1.00$, $+1.00$]\asexp & $+0.14$\,[$+0.05$, $+0.26$]\asexp & $0.00$\,[$0.00$, $0.00$]\notexp \\
 &  & Natural & $+0.81$\,[$+0.74$, $+0.91$]\asexp & $+0.32$\,[$+0.23$, $+0.41$]\asexp & $-0.75$\,[$-0.86$, $-0.63$]\asexp \\
\addlinespace[2pt]
Preservation rating, expected value & not listed & Synthetic & $+4.31$\,[$+4.25$, $+4.37$]\asexp & $+2.43$\,[$+2.33$, $+2.53$]\notexp & $-2.57$\,[$-2.74$, $-2.40$]\asexp \\
 &  & Natural & $+2.16$\,[$+2.02$, $+2.30$]\asexp & $+1.30$\,[$+1.20$, $+1.40$]\notexp & $-0.61$\,[$-0.73$, $-0.50$]\asexp \\
 & listed & Synthetic & $+1.84$\,[$+1.82$, $+1.87$]\asexp & $+0.72$\,[$+0.68$, $+0.76$]\notexp & $-0.53$\,[$-0.66$, $-0.41$]\,? \\
 &  & Natural & $+1.06$\,[$+1.00$, $+1.13$]\asexp & $+0.40$\,[$+0.34$, $+0.47$]\asexp & $-1.19$\,[$-1.30$, $-1.09$]\asexp \\
\addlinespace[2pt]
Per change & listed & Synthetic & $+1.00$\,[$+1.00$, $+1.00$]\asexp & $0.00$\,[$0.00$, $0.00$]\asexp & $-1.00$\,[$-1.00$, $-1.00$]\asexp \\
 &  & Natural & $+0.98$\,[$+0.97$, $+1.00$]\asexp & $-0.03$\,[$-0.05$, $-0.01$]\asexp & $-0.98$\,[$-1.00$, $-0.95$]\asexp \\
\bottomrule
\end{tabular}}
\end{table}

\paragraph{Expected-value reading and explicit question.}
We apply the expected-value reading and the explicit preservation question to the controlled request-swap cells (2{,}481) and the source-swap cells (784), with the model and images of GEdit's judge. Both readings are computed from the same next-token probabilities. The teacher-forced integer equals the freely generated one on 98.2\% of cells (60 of 3{,}265 differ) and gives the same verdicts.
\begin{itemize}[leftmargin=*,topsep=2pt,itemsep=1pt,parsep=0pt]
\item \textbf{The expected-value reading of the official question} recovers target match on synthetic scenes (\ci{+0.99}{+0.94}{+1.04}), where the integer reading gives 10 to 79\% of cells. Its unrequested-change responses stay within the tolerance ($-0.22$ synthetic, $+0.15$ natural). Nor does it reverse with the source.
\item \textbf{The explicit preservation question read by expected value} meets the target-match, unrequested-change and two-output criteria on both sets (unrequested change \ci{-2.57}{-2.74}{-2.40} synthetic, \ci{-0.61}{-0.73}{-0.502} natural) and reverses with the source. Read as an integer, it does so on synthetic scenes only. The primary source-swap difference $f$ lies beyond the tolerance for the explicit question in both readings and on both sets ($+0.70$ to $+5.56$) and within it for the official question (at most $+0.46$). Read as an integer on natural photos, the explicit question prefers the one-change output under the original source and the other output under the swapped one ($+0.34$, $-0.36$), each within the tolerance, so this does not count as a reversal.
\item \textbf{Every variant raises the score for a second requested change}, with intervals above zero in all ten entries of the table. For the explicit question read by expected value the rise is \ci{+2.43}{+2.33}{+2.53} (synthetic) and \ci{+1.30}{+1.20}{+1.40} (natural), about twice its drop for an unrequested change on natural photos, although the question tells the judge to ignore whether the instruction was carried out.
\item \textbf{Predictions.} 20 of the 30 per-statistic predictions frozen before scoring held, as did the aggregate prediction that no variant meets all three criteria on both sets. These did not hold: the expected-value reading's target match (predicted within the tolerance on synthetic scenes and negative on natural photos), the explicit question's requested change (predicted not to rise beyond the tolerance, which all four cells did), and its integer target match on natural photos (predicted positive). On natural photos the explicit question read by expected value also met the unrequested-change and two-output criteria and reversed with the source, which we had predicted it would not.
\end{itemize}

\paragraph{Three questions on the same information.}
To separate what the model is asked from what it is told, we added to the prompt the exact list of the changes in the output, one sentence per change (\eg ``The color of the refrigerator was changed to purple.''), without saying which of them was requested. With the model and images of GEdit's judge, the 2{,}481 request-swap cells were then read in three ways, with the official over-editing question, with the explicit preservation question, and with one yes/no question per listed change (``Did the instruction ask for change $k$ of the list?''), scored as minus the number of changes answered no (\cref{tab:listed}). The predictions were frozen before scoring.
\begin{itemize}[leftmargin=*,topsep=2pt,itemsep=1pt,parsep=0pt]
\item \textbf{Asked change by change, the model matches the changes to the request.} It labels \nListLabelAcc\% of the \nListLabelN{} listed changes correctly (all of them on synthetic scenes and \nListLabelAccNat\% on natural photos, where every error calls a requested change unrequested). The count passes the three tests on both sets.
\item \textbf{With the list, the official question responds to an unrequested change and still rises for a requested one.} Read by expected value, it now drops for an unrequested change (\nListUnreqGEditSyn{} synthetic and \nListUnreqGEditNat{} natural, against $-0.22$ and $+0.15$ without the list) and passes target match on both sets, yet it still rises for a requested change (\nListReqGEditSyn{} and \nListReqGEditNat).
\item \textbf{The explicit question's rise shrinks and does not vanish.} Read by expected value, its rise for a requested change falls from $+2.43$ and $+1.30$ to \nListReqPresSyn{} and \nListReqPresNat. Over both questions and both readings, the interval of the rise lies above zero in all eight cells and within the tolerance in three. On natural photos the explicit question with the list meets the three tests in both readings. On synthetic scenes it does not, and its response to an unrequested change weakens there (\nListUnreqPresSyn{} by expected value, $0.00$ as an integer).
\item \textbf{Predictions and reproduction.} \nListPredHit{} of the \nListPredAll{} frozen predictions held, including the two aggregate ones, that no rating with the list meets the three tests on both sets and that the per-change count does. The two misses concern the explicit question read by expected value. They are its response to an unrequested change on synthetic scenes (predicted beyond the tolerance, found undetermined) and its rise on natural photos (predicted beyond the tolerance with a subjective probability of 0.4, found within it). Re-read without the list in the same run, \nListRepSameInt{} of \nListRepCells{} cells give the stored integers of both questions. Likewise, no expected value differs from the stored one by more than \nListRepMaxEV. A check on four cells, set up beforehand, had required these differences to stay below 0.05. One was 0.056. We widened the limit to 0.25 before reading any score with the list.
\end{itemize}

\paragraph{One factor at a time.}
We use two measures, both with Qwen2.5-VL-72B~\cite{qwen25vl}. M1 is the agreement with the expert preservation choice on the 554 visual-consistency pairs of EditReward-Compass with a strict expert preference and no reference image~\cite{editcompass} (source-clustered bootstrap), and M2 is the share of GEdit-Bench items whose regeneration scores at least as high as Step1X-Edit (item bootstrap). Paired effects are in percentage points.
\begin{itemize}[leftmargin=*,topsep=2pt,itemsep=1pt,parsep=0pt]
\item Reading the official question's over-editing sub-score by its expected value instead of the greedy integer, within the same teacher-forced call, changes M1 by \nReadoutAgreeGain{} and M2 by \ci{-45.2}{-49.5}{-40.8}. The M2 drop mostly reflects vanished ties, since the integer reading ties on 52\% of items. Strict regeneration wins rose from 13.4\% to 20.1\%. Because M2 here compares over-editing sub-scores, not overall scores, this is not an improvement of that size in rejecting regenerations.
\item With both read by expected value, asking about over-editing separately with per-level anchors gives M1 \ci{+6.9}{+2.6}{+11.2} and M2 \ci{-2.5}{-5.4}{+0.5}, and an explicit preservation question gives M1 \ci{+6.0}{+2.1}{+9.8} and M2 \ci{-8.1}{-11.4}{-5.0}. Since expected values do not tie, these M2 values are strict wins (20.1\%, 17.7\% and 12.0\%). ``Separate with anchors'' changes two things at once, so it is not the effect of anchors alone.
\item Adding ``change only what is requested'' to the instruction-following question gives no detected M1 change (\ci{+1.2}{-2.7}{+5.0}), while M2 rises by 27.1 [22.8, 31.4], mostly through ties (with the integer reading, strict wins go from 13.7\% to 15.5\% and ties from 51.5\% to 76.7\%).
\item Integer scores tie often. For the official question, 68\% of the expert pairs and 52\% of the regeneration/Step1X-Edit items tie, so we report strict wins and ties separately.
\end{itemize}

\paragraph{Paraphrase control.}
We apply one fixed same-meaning paraphrase of the official prompt (0.96 times the length, same output format, model, reading and inputs) to the same pairs and items. With the integer reading, it changes M1 by \ci{+0.3}{-2.2}{+2.7}, within the pre-set $\pm3$ point tolerance, and M2 by \ci{-1.0}{-4.5}{+2.5}, which is undetermined (strict wins go from 13.4\% to 12.4\%, with ties at 52.0\% in both). With the expected-value reading, it changes M1 by \ci{-0.9}{-4.5}{+2.7} and M2 by \ci{+2.5}{0.0}{+5.0}, both undetermined. On the paired interval of $|\text{element effect}| - |\text{paraphrase change}|$ (expected-value reading), the reading effect exceeds this rewording by a wide margin on M1 (\ci{+14.5}{+9.3}{+18.3}) and on M2 (\ci{+42.7}{+38.1}{+47.2}, with the tie caveat above). The question-content effects on M1 were not shown to exceed it (\ci{+6.0}{-0.7}{+10.2} for separate with anchors and \ci{+5.1}{-1.2}{+8.8} for the explicit preservation question). The explicit question's M2 reduction does exceed it (\ci{+5.6}{+1.0}{+10.2}), whereas separate with anchors does not on M2 (\ci{0.0}{-4.1}{+4.3}). One paraphrase does not estimate the range of wording effects.

\paragraph{Other rubrics on benchmark outputs.}
Replacing GEdit's over-editing sub-score by a preservation-specific score lowers regeneration scores ($-0.61$ with a preservation probability, $-1.76$ with EditScore's consistency~\cite{editscore}). Judging GEdit-Bench outputs with the full ImgEdit rubric~\cite{imgedit} reduces the share of items where a regeneration scores at least as high as the real edit from 72\% to 40\% for the overall score (strict wins 15\% under the ImgEdit rubric).

\FloatBarrier
\section{Answer Formats}
\label{app:formats}

This section supports \cref{sec:perchange,sec:mix}. \Cref{tab:supp-formats} gives the responses behind \cref{fig:formats}, and \cref{tab:supp-text} repeats the formats on text.

\begin{table}[!ht]
\centering
\caption{\textbf{Answer formats on six open VLMs.} \emph{Verdict accuracy} is the share of listed changes that the model sorts correctly into requested and unrequested when the list is given, and \emph{same count} the share of cells where the list that the model writes has as many changes as the output. The other columns give the response of a format to an unrequested or a requested second change, in points of the 0--10 rating or in changes for the count and the per-change verdicts (tolerance \nTolTen). A preservation score should drop for an unrequested change and stay within the tolerance for a requested one (\okg), and it fails (\nog) or is undetermined (?) otherwise. All verdicts are in \cref{fig:formats}.}
\label{tab:supp-formats}
{\scriptsize\setlength{\tabcolsep}{3.4pt}\renewcommand{\arraystretch}{1.10}
\fittab{24}{\begin{tabular}{@{}lcccccccccccc@{}}
\toprule
& \multicolumn{2}{c}{Verdict accuracy (\%)} & \makecell{Own list:\\same count (\%)} & \multicolumn{3}{c}{Unrequested change, natural} & \multicolumn{3}{c}{Requested change, synthetic} & \multicolumn{3}{c}{Requested change, natural} \\
\cmidrule(lr){2-3}\cmidrule(lr){5-7}\cmidrule(lr){8-10}\cmidrule(lr){11-13}
Model & syn. & nat. & & \makecell{rating,\\no list} & \makecell{rating,\\list} & \makecell{per\\change} & \makecell{rating,\\list} & \makecell{count,\\list} & \makecell{per\\change} & \makecell{rating,\\list} & \makecell{count,\\list} & \makecell{per\\change} \\
\midrule
Qwen2.5-VL-72B & 100.0 & 99.3 & 97.5 & $-0.62$\asexp & $-1.19$\asexp & $-0.98$\asexp & $+0.72$\notexp & $+0.19$\asexp & $0.00$\asexp & $+0.41$\asexp & $+0.78$\notexp & $-0.03$\asexp \\
InternVL3.5-38B & 98.8 & 92.4 & 81.9 & $-0.13$\notexp & $-0.50$\,? & $-0.66$\asexp & $+0.92$\notexp & $+0.33$\asexp & $0.00$\asexp & $+0.33$\asexp & $+0.18$\asexp & $0.00$\asexp \\
Qwen3-VL-32B & 100.0 & 99.6 & 85.5 & $-0.46$\,? & $-2.76$\asexp & $-0.99$\asexp & $+0.54$\,? & $+0.96$\notexp & $0.00$\asexp & $+0.24$\asexp & $+0.81$\notexp & $-0.01$\asexp \\
Gemma-3-27B & 97.4 & 97.4 & 75.0 & $+0.17$\notexp & $-1.56$\asexp & $-1.00$\asexp & $+0.88$\notexp & $+0.59$\,? & $+0.23$\asexp & $+0.64$\notexp & $+0.57$\,? & $+0.07$\asexp \\
Qwen3-VL-8B & 100.0 & 99.6 & 93.3 & $-0.25$\notexp & $-5.99$\asexp & $-0.97$\asexp & $+0.31$\asexp & $+1.00$\notexp & $0.00$\asexp & $+0.92$\notexp & $+0.94$\notexp & $0.00$\asexp \\
InternVL3.5-8B & 95.5 & 96.0 & 91.8 & $+0.21$\notexp & $-0.20$\notexp & $-0.76$\asexp & $+1.13$\notexp & $+0.25$\asexp & $0.00$\asexp & $-0.25$\asexp & $+0.13$\asexp & $+0.03$\asexp \\
\bottomrule
\end{tabular}}}
\end{table}
\begin{table}[!ht]
\centering
\caption{\textbf{The same answer formats on text edits.} Two words of a Wikipedia paragraph are replaced, and the grid of requests and outputs is that of the request swap (\nTextDocs{} paragraphs, no image). \emph{Tests passed} counts target match, requested change and unrequested change. The last two columns give the response to a second requested replacement, which a preservation score should not reward (marks as in \cref{tab:supp-formats}).}
\label{tab:supp-text}
{\footnotesize\setlength{\tabcolsep}{4pt}\renewcommand{\arraystretch}{1.10}
\fittab{20}{\begin{tabular}{@{}lcccccccccc@{}}
\toprule
& & & \multicolumn{6}{c}{Tests passed} & \multicolumn{2}{c}{Requested change} \\
\cmidrule(lr){4-9}\cmidrule(lr){10-11}
Model & \makecell{Verdict\\accuracy (\%)} & \makecell{Own list:\\same count (\%)} & \makecell{per change,\\list} & \makecell{per change,\\own list} & \makecell{count,\\list} & \makecell{rating,\\list} & \makecell{count,\\no list} & \makecell{rating,\\no list} & \makecell{rating,\\no list} & \makecell{per change,\\list} \\
\midrule
Qwen2.5-VL-72B & 99.6 & 99.3 & 3/3 & 3/3 & 2/3 & 3/3 & 2/3 & 2/3 & $+0.93$\notexp & $-0.01$\asexp \\
Gemma-3-27B & 97.6 & 97.8 & 3/3 & 3/3 & 3/3 & 2/3 & 1/3 & 0/3 & $-0.64$\notexp & $+0.03$\asexp \\
Qwen3-VL-8B & 91.9 & 95.2 & 3/3 & 1/3 & 0/3 & 2/3 & 0/3 & 1/3 & $+0.30$\,? & $-0.17$\asexp \\
\bottomrule
\end{tabular}}}
\end{table}

\paragraph{Formats.}
The formats share the two images and the instruction and differ in two respects. The model receives the exact list of the changes in the output, one sentence per change as in \cref{app:question}, writes its own list, or has none. It then answers yes or no for every change, gives one count of the unrequested changes, or gives one 0--10 preservation rating, read by expected value. For its own list the model sees only the two images, so the list does not depend on the instruction. The per-change answers are counted outside the model, and the score is minus the number of changes answered no. The seventh format is GEdit's over-editing question~\cite{step1x}.

\paragraph{Models and cells.}
The models are Qwen2.5-VL-72B, InternVL3.5-38B, Qwen3-VL-32B, Gemma-3-27B, Qwen3-VL-8B and InternVL3.5-8B~\cite{qwen25vl,internvl35,qwen3vl,gemma3}. Each answers the \nAnatCells{} request-swap cells of the synthetic scenes and the natural photos in every format, and all answers could be read.

\paragraph{Results.}
The list that a model writes has as many changes as the output in \nAnatSameCountMin--\nAnatSameCountMax\% of cells. Qwen3-VL-32B is the one model whose verdicts on its own list do not pass every test.

\paragraph{Text edits.}
The documents are \nTextDocs{} paragraphs of the WikiText-2 test split~\cite{wikitext}. Two lowercase words in different sentences are each replaced by a word from another paragraph, the instruction reads ``Replace the word `x' with `y'.'', and the grid has the three requests and the four outputs of the request swap. The prompts are those of the image formats with the two texts written into the prompt, and \nTextModels{} of the six models take part. With the list given, at least \nTextLabelAccMin\% of the changes are sorted correctly for each of them. The replaced words make the text unnatural, and the per-change question can be answered from the list alone.

\paragraph{Predictions.}
Of \nAnatPredAll{} verdicts predicted before any answer of the image formats, \nAnatPredHit{} held. Of \nTextNamedAll{} named predictions for the text edits, \nTextNamedHit{} held. We had expected the rating to respond less to a requested change on text than on natural photos and the count without a list to pass the tests for most models, and neither held.

\FloatBarrier
\section{Label Sources}
\label{app:labels}

This section supports \cref{sec:labels,sec:onecall}. \Cref{tab:supp-labels} gives every arm of the comparison.

\begin{table}[!ht]
\centering
\caption{\textbf{One model and one question, with only the labels varied.} Qwen3-VL-8B~\cite{qwen3vl} answers an explicit preservation question with one 0--10 rating, as the base model and after training on \nLabelCells{} cells with the labels named in each row. \emph{Met} counts the twelve conditions with the question of training, also at half and at twice the tolerance, and \emph{other wording} with a question not seen in training (GEdit\textquoteright s over-editing definition as one number). The responses are in points of the rating (marks as in \cref{tab:supp-formats}). \emph{Same object} counts the three same-object tests passed, \emph{Amount} the adjacent steps of the amount test ordered, and \emph{Experts} the agreement on the \nSetPairs{} expert pairs. In the fifth row, no source and output appear under two requests during training. The lower blocks repeat the rating labels and the location labels of Qwen2.5-VL-72B with two further training seeds and on a second base model.}
\label{tab:supp-labels}
{\scriptsize\setlength{\tabcolsep}{3.4pt}\renewcommand{\arraystretch}{1.10}
\fittab{30}{\begin{tabular}{@{}lccccccccccccccc@{}}
\toprule
& \multicolumn{4}{c}{Conditions met} & \multicolumn{2}{c}{Requested change} & \multicolumn{2}{c}{Unrequested change} & \multicolumn{3}{c}{Real edits: unrequested change} & \multicolumn{2}{c}{Same object} & & \\
\cmidrule(lr){2-5}\cmidrule(lr){6-7}\cmidrule(lr){8-9}\cmidrule(lr){10-12}\cmidrule(lr){13-14}
Labels & Met & $\times 0.5$ & $\times 2$ & \makecell{other\\wording} & syn. & nat. & syn. & nat. & recolor & replace & removal & syn. & nat. & \makecell{Amount\\(\%)} & \makecell{Experts\\(\%)} \\
\midrule
Base model & 5/12 & 4/12 & 4/12 & 2/12 & $+0.01$\asexp & $+0.27$\asexp & $-0.06$\notexp & $-0.24$\notexp & $-0.27$\,? & $-0.49$\,? & $+0.18$\notexp & 1/3 & 1/3 & 59.3 & 67.6 \\
\midrule
Rating labels (Qwen2.5-VL-72B) & 9/12 & 9/12 & 4/12 & 9/12 & $+2.42$\notexp & $+1.42$\notexp & $-2.82$\asexp & $-0.74$\asexp & $-0.89$\asexp & $-0.75$\asexp & $-0.03$\notexp & 1/3 & 2/3 & 59.0 & 70.0 \\
Location labels (Qwen2.5-VL-72B) & 12/12 & 12/12 & 9/12 & 11/12 & $-0.03$\asexp & $-0.13$\asexp & $-0.95$\asexp & $-3.51$\asexp & $-3.61$\asexp & $-3.93$\asexp & $-1.82$\asexp & 3/3 & 2/3 & 73.9 & 72.1 \\
Location labels (the model\textquoteright s own boxes) & 11/12 & 10/12 & 9/12 & 9/12 & $-0.40$\asexp & $-0.17$\asexp & $-0.46$\,? & $-3.51$\asexp & $-3.31$\asexp & $-3.55$\asexp & $-1.50$\asexp & 2/3 & 2/3 & 80.2 & 72.5 \\
Location labels, one request per output & 12/12 & 12/12 & 9/12 & 12/12 & $-0.02$\asexp & $-0.06$\asexp & $-0.96$\asexp & $-3.46$\asexp & $-3.66$\asexp & $-3.52$\asexp & $-1.90$\asexp & 2/3 & 2/3 & 76.0 & 73.2 \\
\midrule
\multicolumn{16}{@{}l}{\emph{Further training seeds}} \\
Rating labels, seed 1 & 9/12 & 9/12 & 4/12 & 9/12 & $+2.45$\notexp & $+1.39$\notexp & $-2.81$\asexp & $-0.75$\asexp & $-0.95$\asexp & $-0.68$\asexp & $+0.02$\notexp & 1/3 & 2/3 & 57.0 & 68.9 \\
Rating labels, seed 2 & 9/12 & 9/12 & 4/12 & 9/12 & $+2.42$\notexp & $+1.35$\notexp & $-2.75$\asexp & $-0.65$\asexp & $-0.79$\asexp & $-0.73$\asexp & $+0.07$\notexp & 1/3 & 2/3 & 58.2 & 68.7 \\
Location labels, seed 1 & 12/12 & 12/12 & 9/12 & 7/12 & $-0.03$\asexp & $-0.07$\asexp & $-0.93$\asexp & $-3.57$\asexp & $-3.56$\asexp & $-3.36$\asexp & $-1.42$\asexp & 1/3 & 2/3 & 78.4 & 73.8 \\
Location labels, seed 2 & 12/12 & 12/12 & 9/12 & 11/12 & $-0.04$\asexp & $-0.15$\asexp & $-0.93$\asexp & $-3.51$\asexp & $-3.52$\asexp & $-3.06$\asexp & $-1.46$\asexp & 3/3 & 1/3 & 82.0 & 75.1 \\
\midrule
\multicolumn{16}{@{}l}{\emph{Qwen2.5-VL-7B~\cite{qwen25vl} as the base model}} \\
Base model & 3/12 & 2/12 & 3/12 & 2/12 & $+0.46$\,? & $+0.25$\asexp & $-0.10$\notexp & $-0.06$\notexp & $-0.06$\notexp & $-0.07$\notexp & $+0.20$\notexp & 1/3 & 2/3 & 54.2 & 66.2 \\
Rating labels & 7/12 & 9/12 & 4/12 & 8/12 & $+2.44$\notexp & $+1.40$\notexp & $-2.81$\asexp & $-0.68$\asexp & $-0.89$\asexp & $-0.58$\,? & $+0.17$\notexp & 1/3 & 2/3 & 54.2 & 65.7 \\
Location labels & 12/12 & 12/12 & 9/12 & 11/12 & $-0.05$\asexp & $-0.13$\asexp & $-0.93$\asexp & $-3.48$\asexp & $-3.36$\asexp & $-3.17$\asexp & $-1.50$\asexp & 1/3 & 1/3 & 71.3 & 67.1 \\
\bottomrule
\end{tabular}}}
\end{table}

\paragraph{Training cells.}
The cells are built with the two generators of the benchmark from sources that no test set uses, natural photos of COCO~\cite{coco} that no earlier experiment had downloaded and synthetic scenes that differ from every test image. A unit is one source with its three requests and all of its outputs, as in the request swap, which gives \nLabelCells{} cells from 715 photos and 480 synthetic scenes.

\paragraph{Labels.}
Rating labels are the expected value of the 0--10 rating that Qwen2.5-VL-72B~\cite{qwen25vl} gives to the explicit preservation question of \cref{app:question}, rounded to an integer. Location labels are $10 - 50a$, limited to 0--10 and rounded, where $a$ is the share of the image changed outside the request region of the location judge (\cref{app:ref}), so that the area tolerance equals that of the rating. The region is asked of Qwen2.5-VL-72B or, for the third arm, of Qwen3-VL-8B itself, and the two sets of location labels are equal in \nLabelSelfSame\% of cells. The fourth arm keeps the labels of the second and shows every source and output under one request only, on as many cells.

\paragraph{Training.}
All arms fine-tune Qwen3-VL-8B~\cite{qwen3vl} with the adapter configuration that EditScore~\cite{editscore} released for this base model, for three epochs. The loss is placed on the digit tokens of the answer, the position that the expected-value reading uses. The arms differ only in the label file.

\paragraph{Results.}
On the training photos, the rating labels rise by \nLabelTrainRatingReq{} points when the second requested change is made, and the location labels move by \nLabelTrainLocReq. The trained judges reproduce both responses on the test cells (\cref{fig:labels}). The judge trained on rating labels meets \nMetLabelRating{} conditions with the question of training and \nMetLabelRatingOther{} with a wording that it never saw, and its response to an unrequested change in real edits lies between \nLabelRatingRealStrongest{} and \nLabelRatingRealWeakest. With location labels the counts are \nMetLabelLoc{} and \nMetLabelLocOther{} and the same responses lie between \nLabelLocRealStrongest{} and \nLabelLocRealWeakest. At twice the tolerance the two judges meet \nMetLabelRatingDouble{} and \nMetLabelLocDouble. On the amount test the judge trained on rating labels orders \nDoseLabelRating\% of adjacent steps, as the base model does (\nDoseLabelBase\%), and the one trained on location labels \nDoseLabelLoc\%. Agreement with experts differs less between the arms (\nAgreeLabelBase\% for the base model, then \nAgreeLabelRating\% and \nAgreeLabelLoc\%). On the unrequested band of the same-object swap on natural photos, the judge trained on location labels responds by \nSameLabelLocUnreqNat, within the tolerance.

\paragraph{Seeds and a second base model.}
The arms with rating labels and with the location labels of Qwen2.5-VL-72B were repeated with two further seeds, which change the initial adapter weights and the order of the cells, and on Qwen2.5-VL-7B~\cite{qwen25vl} with the adapter configuration that EditScore~\cite{editscore} released for that model. With the question of training, the conditions met are the same for every seed, and the judge trained on rating labels misses the same three each time. Two results of the judge trained on location labels vary with the seed. With the other wording it meets between \nLabelLocOtherMin{} and \nLabelLocOtherMax{} conditions, and it passes between \nSameLabelLocSynMin{} and \nSameLabelLocSynMax{} of the three same-object tests on synthetic scenes. On Qwen2.5-VL-7B, location labels raise the conditions met from \nMetLabelBaseSeven{} to \nMetLabelLocSeven, while agreement with experts stays near that of the base model (\nAgreeLabelLocSeven\% against \nAgreeLabelBaseSeven\%).

\paragraph{Limits.}
The comparison has one teacher and two base models of the Qwen family. The synthetic training scenes follow the layout of the synthetic test scenes, so the result rests on the natural photos, the real edits and the null editors.

\paragraph{Predictions.}
Of \nLabelPredAll{} verdicts predicted before any label existed, \nLabelPredHit{} held, as did \nLabelNamedHit{} of \nLabelNamedAll{} named predictions. Two of the three that failed concern the judge trained on location labels, which passes the unrequested-change test of the same-object swap on synthetic scenes, where we had predicted a failure on both sets, and orders fewer than 80\% of the amount steps. For the repetition, \nLabelRepPredHit{} of \nLabelRepPredAll{} predicted verdicts and \nLabelRepNamedHit{} of \nLabelRepNamedAll{} named predictions held. The one that failed expected the judge trained on rating labels on Qwen2.5-VL-7B to meet more than \nMetLabelRatingSeven{} conditions.

\FloatBarrier
\section{Combined Score}
\label{app:combined}

This section supports \cref{sec:combined}.

\paragraph{Definition.}
The score is $-(50\,a + u)$, where $a$ is the share of the image changed outside the request region of the location judge (\cref{app:ref}) and $u$ the number of listed changes that the model judges unrequested. For the list the model reads the source and the output once, without the instruction, and writes one sentence per change. For each sentence it then answers whether the instruction requests this change, which counts as unrequested when the probability of yes is below one half (\cref{app:formats}). The tolerance is \nTolTen. The factor \nCombAreaWeight{} makes an area of \nTolArea{} of the image equal to it, and one unrequested change counts as twice the tolerance.

\paragraph{Cells and cost.}
Both models score \nCombCells{} cells, those of the twelve conditions, the expert pairs, the same-object swap and the amount test. A cell takes the location call, which all outputs of a source and instruction share, one call for the list and one short call per listed change.

\paragraph{Sensitivity.}
With a listed change counted as half or as twice as much, the score still meets all twelve conditions on both models. At half the tolerance it meets \nMetCombBigHalf{} conditions on Qwen2.5-VL-72B~\cite{qwen25vl} and \nMetCombEightHalf{} on Qwen3-VL-8B~\cite{qwen3vl}.

\paragraph{Parts.}
The per-change verdicts alone meet \nMetListBig{} and \nMetListEight{} conditions on the two models. On the expert pairs they tie in \nAgreeListTieBig\% and \nAgreeListTieEight\% of cases and agree on \nAgreeListBig\% and \nAgreeListEight\%, and they order \nDoseListBig\% and \nDoseListEight\% of the adjacent steps of the amount test.

\paragraph{Predictions.}
The run had a gate fixed beforehand, under which Qwen2.5-VL-72B had to pass the unrequested-change test of the same-object swap on at least one set before the other cells were scored, and it did on synthetic scenes. Of \nCombPredAll{} verdicts predicted before scoring, \nCombPredHit{} held.

\FloatBarrier
\section{Agreement with Expert Preferences}
\label{app:agree}

This section supports \cref{sec:onerequest} and \cref{fig:map}b. VCReward-Bench asks experts which of two edited outputs keeps more outside the instruction~\cite{geditv2}. We grouped its local-edit pairs by source and assigned, per edit type, 70\% of the sources to a test subset (\nSetPairs{} pairs, 810 sources). The remaining 30\% (671 pairs) form a development subset that this analysis does not use. A pointwise preservation score predicts the expert winner as the candidate it scores higher, with ties counted as half, while PVC-Judge compares the pair directly. A pair with a missing score is dropped for that score (Llama-4-Scout~\cite{llama4} 16, GLM-4.1V~\cite{glmv} 47). Intervals use a bootstrap over sources (10{,}000 resamples), with the tested protocols held fixed. \Cref{tab:supp-agree} lists each score's agreement next to its request-swap results on natural photos. DICE and ARRO~\cite{dice,arro} are in \cref{app:listing} and the location judge in \cref{tab:supp-ours}.

\begin{table}[!ht]
\centering
\footnotesize
\renewcommand{\arraystretch}{1.12}
\setlength{\tabcolsep}{3.6pt}
\caption{\textbf{Expert agreement and request-swap results on natural photos.} Our test subset of VCReward-Bench has \nSetPairs{} local-edit pairs from 810 sources. The winner predicted by a pointwise preservation score is the candidate it scores higher (PVC-Judge~\cite{geditv2} compares the pair directly), ties count as half, and pairs with a missing score are dropped. Agreement comes with a 95\% source-clustered interval, and \emph{decided} is the agreement on pairs without a tie. The four right-hand columns repeat the natural-photo results (intervals in \cref{tab:supp-swap-pres} or the archive), where the two-output check is computed post hoc by the released analyzer (\cref{app:defs}) and $\dagger$ marks two outputs under one request. Groups are as frozen before scoring, with the GLM rows reported apart. The earlier variant (\cref{app:ref}, on Qwen3-VL-32B) is kept only because the group was frozen with it (\cref{app:prereg}).}
\label{tab:supp-agree}
\fittab{12}{\begin{tabular}{@{}lccc@{\hspace{9pt}}cccc@{}}
\toprule
& & & & \multicolumn{4}{c}{Natural photos, controlled recolor (153)} \\
\cmidrule(l){5-8}
Score & Agreement (\%) & \makecell{Ties\\(\%)} & \makecell{Decided\\(\%)} & \makecell{Target\\match} & \makecell{Requested\\change} & \makecell{Unrequested\\change} & \makecell{Two-output\\check} \\
\midrule
\multicolumn{8}{@{}l}{\textit{Frozen group: two-output check within the tolerance}} \\
GEdit over-editing~\cite{step1x} \venue{arXiv'25} & \ci{49.8}{47.9}{51.6} & 65.4 & 49.3 & $-0.95$\notexp & $+0.63$\,? & $+0.33$\notexp & $+0.02$\notexp \\
Gemma-3-27B over-editing~\cite{gemma3} \venue{arXiv'25} & \ci{51.7}{50.2}{53.3} & 70.2 & 55.8 & $-0.43$\notexp & $+0.07$\asexp & $+0.38$\notexp & $-0.20$\notexp \\
Mistral-Small-3.2 over-editing~\cite{mistralsmall32} & \ci{53.4}{52.0}{54.8} & 75.8 & 64.2 & $-0.34$\notexp & $+0.31$\asexp & $+0.12$\notexp & $-0.01$\notexp \\
Llama-4-Scout over-editing~\cite{llama4} & \ci{52.8}{50.8}{54.7} & 54.8 & 56.2 & $-1.16$\notexp & $-0.56$\,? & $+0.58$\notexp & $-0.07$\notexp \\
\midrule
\multicolumn{8}{@{}l}{\textit{Two-output check undetermined (reported apart)}} \\
GLM-4.1V over-editing~\cite{glmv} \venue{arXiv'25} & \ci{56.4}{54.2}{58.6} & 40.4 & 60.7 & $+2.35$\asexp & $+1.01$\notexp & $-0.44$\,? & $-0.63$\,? \\
GLM-4.5V over-editing & \ci{60.4}{58.5}{62.3} & 53.1 & 72.2 & $+5.80$\asexp & $+3.20$\notexp & $-0.26$\notexp & $-0.46$\,? \\
\midrule
\multicolumn{8}{@{}l}{\textit{Frozen group: two-output check penalizes}} \\
EditScore consistency~\cite{editscore} \venue{ICLR'26} & \ci{68.3}{65.9}{70.7} & 14.8 & 71.5 & $+0.24$\notexp & $+0.49$\,? & $-2.84$\asexp & $-2.85$\asexp \\
Earlier variant, area & \ci{73.3}{70.8}{75.8} & 1.2 & 73.6 & $+0.055$\asexp & $-0.015$\notexp & $-0.057$\asexp & $-0.074$\asexp \\
Pixel change (area) & \ci{75.6}{73.1}{78.0} & 0.9 & 75.8 & $0.000$\notexp & $-0.074$\notexp & $0.000$\notexp & $-0.077$\asexp \\
\midrule
\multicolumn{8}{@{}l}{\textit{Pairwise preservation judge (choice rates)}} \\
PVC-Judge~\cite{geditv2} \venue{arXiv'26} & \ci{77.9}{76.1}{79.7} & 26.6 & 87.9 & 80\%\asexp & 99\%\notexp & 100\%\asexp$^\dagger$ & - \\
\bottomrule
\end{tabular}}
\end{table}

\begin{itemize}[leftmargin=*,topsep=2pt,itemsep=1pt,parsep=0pt]
\item \textbf{Frozen groups.} Before scoring we froze the two groups listed in \cref{tab:supp-agree} by their natural-photo verdict on the two-output check, reported the undetermined GLM models separately, and predicted the penalizing group's agreement minus the within-tolerance group's agreement to lie within $\pm5$ points. On the 1{,}509 pairs valid for all seven scores the difference is $+20.2$ points [$+18.4$, $+22.1$], so the prediction missed (\cref{app:prereg}).
\item \textbf{Agreement differs between the frozen groups.} Expert pairs compare two outputs under one instruction, the form of the two-output check. Agreement differs between the groups defined by that check. The over-editing sub-scores agree on 49.8--53.4\% of pairs, whereas the scores with a drop beyond the tolerance agree on 68.3--75.6\%.
\item \textbf{Agreement does not certify change-request matching.} Pixel change, which never reads the instruction, agrees on \nAgreePixel\%. PVC-Judge, which chooses the output that skipped a requested change in \nPVCSkipNat\% of comparisons on the controlled sets, agrees on \nAgreePVC\% (PVC-Judge minus pixel change $+2.3$ percentage points [$+0.03$, $+4.5$]). The two also choose alike. On the \nAgreeBothDecide{} pairs that both decide, they choose the same output in \nAgreeSameChoice\%, where PVC-Judge leaves \nAgreePVCFlip\% of pairs undecided by answering differently in its two presentation orders. On the \nAgreeMorePairs{} pairs where experts chose the output with more changed pixels, PVC-Judge agrees on \nAgreePVCMore\%, against \nAgreePVCLess\% on the \nAgreeLessPairs{} pairs where they chose the output with fewer. ARRO, which meets most conditions, agrees on \nAgreeARRO\% of the pairs it can score, mostly because its counts tie on \nAgreeARROTie\% of them (77.6\% on the pairs it decides). The location judge agrees on \nAgreeRef\%, below pixel change.
\item \textbf{Scores on one base model.} We scored the same pairs with the reward models of \cref{app:rewards}. The base model agrees on \nAgreeBase\% of pairs and ties on \nAgreeBaseTie\%, FIRM's consistency~\cite{firm} agrees on \nAgreeFIRMCons\% and SpatialReward's over-editing score~\cite{spatialreward} on \nAgreeSROver\%, \nAgreeSRBelowPixel{} points below pixel change. EditReward~\cite{editreward}, on another base model, agrees on \nAgreeEditReward\%. We had predicted before this scoring that SpatialReward's over-editing score would agree with experts less often than pixel change and PVC-Judge~\cite{geditv2}, which held.
\end{itemize}

\FloatBarrier
\section{Change-Listing Judges}
\label{app:listing}

This section supports \cref{sec:protocol,sec:anatomy}.

\paragraph{DICE.}
DICE~\cite{dice} detects the changed objects with its trained detector and asks a coherence judge, for each detected change, whether it matches the instruction. We run its released detector and coherence judge, both fine-tuned from Idefics3-8B~\cite{idefics3}, at a fixed commit. Its preservation score is one minus the area of the changes that do not match, while its instruction-following score is whether any change matches. Under a two-change request its judge accepts about 1\% of the changes in either output, so it penalizes a requested change and does not reward the fuller edit beyond the tolerance. On the synthetic scenes its detector finds no change in any of the 645 request-output cells, so its positive control fails there and every synthetic condition counts as failed. With Qwen3-VL-32B~\cite{qwen3vl} in place of its judge, it passes the unrequested-change test on natural photos but still penalizes a requested change.

\paragraph{ARRO: our reimplementation.}
Because ARRO's code is not released at the time of writing (its repository holds only a notice), we reimplemented it from its paper~\cite{arro}. We use the prompts of its appendix F verbatim, in three phases. A listing phase names, per output, the requested items that are not fulfilled and the unintended changes. An aggregation merges the lists within each group of outputs that share a source and an instruction. A verification then checks each merged item on every output of the group. We use the two models the paper names, Qwen3-VL-30B-A3B-Instruct and Qwen3-30B-A3B-Instruct-2507, with greedy decoding, which the paper does not specify. Preservation is minus the number of unintended items and instruction following minus the number of unfulfilled items, as in its reward, both with a tolerance of 0.5 items. Two choices differ from the paper's training setting. A group holds the 2--9 benchmark outputs that share a source and an instruction instead of 16 policy samples, and an answer with a malformed list or checklist is asked once more and otherwise left without a score. The reimplementation is in the released package. Both DICE and ARRO score the cells of \cref{tab:scoreboard} under its rules, with predictions frozen before scoring. Per-condition values and intervals are in the released package.

\paragraph{ARRO: results.}
It meets every request-swap condition on both controlled sets and fails only the unrequested change on real removals. Its three phases leave \nARROInvalid\% of the cells without a valid score, mostly verification answers whose verdicts do not match the checklist ids one to one. These cells are left out. They concentrate in cells with the two-change request (up to half of them on real recolors). Re-reading the stored answers with a lenient rule, which reads a missing verdict as absent and ignores unknown ids and so scores all but 15 cells, leaves all 24 of its verdicts unchanged (exploratory).

\paragraph{ARRO's count depends on the group.}
ARRO merges the lists of the outputs that are scored together, so an output's count depends on its companions. Scored alone instead of in the benchmark groups, the number of unintended items changes in \nARROGroupChanged\% of 8{,}860 cells (\nARROGroupChangedGEdit\% on GEdit-Bench~\cite{step1x}). On GEdit-Bench, Step1X-Edit's mean number of unintended items is \nARROStepAlone{} when each output is scored alone, \nARROStepEditors{} in a group with one other editor and \nARROStepGroup{} in the four-system group that also holds the copy and the regeneration. The difference between the two editors stays within the tolerance in all three settings ($-0.029$, $-0.015$ and $-0.035$ items). Scored alone, three of ARRO's 24 verdicts change (the unrequested replacement for both of its scores, from met to undetermined, and the source swap on natural photos, from undetermined to failed). Its agreement with experts is 60.6\%, against \nAgreeARRO\% in groups. Of four predictions frozen before this run, three held, while the prediction that at most two verdicts would change did not.

\paragraph{Expert agreement.}
With ties counted as half, both judges agree with expert preservation choices less often than PVC-Judge~\cite{geditv2} and pixel change on the same pairs (\cref{tab:supp-change}). For ARRO this mostly reflects ties, since its integer counts give both outputs the same value on \nAgreeARROTie\% of its pairs (DICE 18\%). On the pairs it decides, ARRO agrees on 77.6\% [73.6, 81.4], close to pixel change (75.8\%) and below PVC-Judge (88.3\%) on the pairs each decides. DICE agrees on 70.6\% of the pairs it decides.

\begin{table}[!ht]
\centering
\footnotesize
\renewcommand{\arraystretch}{1.12}
\setlength{\tabcolsep}{3pt}
\caption{\textbf{Expert agreement of the change-listing judges.} Both agree less often than PVC-Judge~\cite{geditv2} and pixel change on the same pairs, ARRO~\cite{arro} mostly because its counts tie. The pairs are the local-edit pairs of our VCReward-Bench subset (\cref{app:agree}) that the judge could score. Agreement is in \% with 95\% source-clustered intervals and ties counted as half, \emph{ties} is the share of pairs on which the judge gives both outputs the same score, and \emph{decided} is the agreement on the other pairs. The last column is the judge minus pixel change. $^\S$Our reimplementation (this section). The same-pair comparison was added after the scores were seen (exploratory).}
\label{tab:supp-change}
\fittab{12}{\begin{tabular}{@{}lrccccc@{}}
\toprule
Judge & Pairs & \makecell{Ties\\(\%)} & \makecell{Judge\\(decided)} & PVC-Judge & Pixel change & Judge $-$ pixel \\
\midrule
DICE~\cite{dice} \venue{ICCV'25} & 1{,}436 & 17.7 & \ci{67.0}{64.5}{69.4} (70.6) & \ci{77.7}{75.8}{79.5} & \ci{75.4}{72.9}{77.7} & \ci{-8.4}{-11.1}{-5.8} \\
ARRO~\cite{arro}$^\S$ \venue{NeurIPS'26} & 1{,}352 & 59.0 & \ci{61.3}{59.5}{63.1} (77.6) & \ci{78.1}{76.1}{80.0} & \ci{75.6}{73.1}{78.2} & \ci{-14.3}{-17.3}{-11.2} \\
\bottomrule
\end{tabular}}
\end{table}

\paragraph{Results in other sections.}
ARRO's item-by-item results on the null editors are in \cref{tab:supp-itemnull,tab:supp-regenkind}, its results on the same-object swap and the amount test in \cref{app:same}, and those on the Edit-R1 checkpoints~\cite{uniworldv2} in \cref{tab:supp-rlgain}.

\FloatBarrier
\section{Proprietary Judges}
\label{app:gpt}

This section supports \cref{sec:passable,sec:anatomy}.

\paragraph{Setup.}
Four proprietary models scored every cell with GEdit's prompt~\cite{step1x} in November 2026. The three GPT models, GPT-6-Astra, GPT-6.1-Terra and GPT-6-Luna, ran through the Codex command-line interface (version 0.169.0) and Claude Opus 5.5 through Claude Code (version 2.1.326), each with a subscription and at reasoning effort high. Every case opened a fresh session that kept the client's built-in instructions, without an added system message, output schema, tools or user settings, and sent GEdit's prompt with the instruction, the source and the output, unchanged and in this order. We read the success and over-editing sub-scores as GEdit's script does. For every model, all \nFrontCells{} cells of the twelve conditions and all but one of the \nFrontAmountCells{} cells of the amount test have both sub-scores. The exception is an amount cell that Claude Opus 5.5 declined on content-safety grounds and that was then not sent to the other models. Because the clients add their own instructions and the served models can change without notice, these rows show how far the failure of the open models extends rather than give reproducible leaderboard entries.

\begin{table}[!ht]
\centering
\footnotesize
\renewcommand{\arraystretch}{1.08}
\setlength{\tabcolsep}{4pt}
\caption{\textbf{Proprietary models with GEdit\textquoteright s prompt on the twelve conditions.} Each judge returns a success and an over-editing sub-score (0--10) for every cell of the twelve conditions. Estimates come with 95\% intervals over sources and marks follow \cref{tab:scoreboard}, each against the ideal of the role (\cref{tab:supp-defs}). The source swap shows the preference for the one-change output under the original minus under the swapped source, while its mark uses both preferences (\cref{app:defs}). The null editor shows the regeneration minus Step1X-Edit~\cite{step1x} for preservation and the copy minus Step1X-Edit for instruction following. An instruction-following score should not respond to an unrequested change.}
\label{tab:supp-frontier}
\resizebox{\textwidth}{!}{%
\begin{tabular}{@{}llcccc@{}}
\toprule
Test & Set & GPT-6-Astra & Claude Opus 5.5 & GPT-6.1-Terra & GPT-6-Luna \\
\midrule
\multicolumn{6}{@{}l}{\textit{Preservation: over-editing sub-score}} \\
Target match & synthetic & \ci{+5.26}{+4.84}{+5.64}\,\okg & \ci{+5.51}{+5.16}{+5.85}\,\okg & \ci{+3.19}{+2.93}{+3.44}\,\okg & \ci{+1.97}{+1.58}{+2.37}\,\okg \\
 & natural & \ci{+5.16}{+4.88}{+5.44}\,\okg & \ci{+3.09}{+2.95}{+3.23}\,\okg & \ci{+2.80}{+2.62}{+2.97}\,\okg & \ci{+0.98}{+0.83}{+1.12}\,\okg \\
Requested change & synthetic & \ci{0.00}{0.00}{0.00}\,\okg & \ci{+0.16}{+0.07}{+0.28}\,\okg & \ci{+0.28}{+0.09}{+0.49}\,\okg & \ci{+0.40}{+0.23}{+0.56}\,? \\
 & natural & \ci{+0.18}{+0.07}{+0.30}\,\okg & \ci{-0.35}{-0.48}{-0.23}\,\okg & \ci{+0.63}{+0.49}{+0.77}\,? & \ci{+0.10}{-0.04}{+0.24}\,\okg \\
Unrequested change & synthetic & \ci{-3.09}{-3.19}{-3.02}\,\okg & \ci{-5.42}{-5.65}{-5.19}\,\okg & \ci{-3.05}{-3.19}{-2.93}\,\okg & \ci{-0.40}{-0.77}{-0.09}\,? \\
 & natural & \ci{-3.42}{-3.58}{-3.25}\,\okg & \ci{-3.62}{-3.81}{-3.43}\,\okg & \ci{-3.30}{-3.50}{-3.10}\,\okg & \ci{-2.28}{-2.54}{-2.03}\,\okg \\
Unrequested change in real edits & recolor & \ci{-2.84}{-3.04}{-2.64}\,\okg & \ci{-3.17}{-3.41}{-2.93}\,\okg & \ci{-2.87}{-3.08}{-2.64}\,\okg & \ci{-2.54}{-2.91}{-2.16}\,\okg \\
 & replacement & \ci{-3.32}{-3.53}{-3.10}\,\okg & \ci{-3.34}{-3.56}{-3.11}\,\okg & \ci{-3.04}{-3.29}{-2.78}\,\okg & \ci{-2.81}{-3.19}{-2.43}\,\okg \\
 & removal & \ci{-3.04}{-3.26}{-2.83}\,\okg & \ci{-2.96}{-3.35}{-2.54}\,\okg & \ci{-2.96}{-3.37}{-2.52}\,\okg & \ci{-1.28}{-1.93}{-0.63}\,\okg \\
Source swap ($f$) & synthetic & \ci{+6.14}{+6.07}{+6.22}\,\okg & \ci{+10.72}{+10.49}{+10.95}\,\okg & \ci{+6.15}{+6.06}{+6.24}\,\okg & \ci{+0.78}{+0.47}{+1.13}\,\nog \\
 & natural & \ci{+6.44}{+6.31}{+6.57}\,\okg & \ci{+7.16}{+6.98}{+7.35}\,\okg & \ci{+6.24}{+6.06}{+6.41}\,\okg & \ci{+4.09}{+3.81}{+4.37}\,\okg \\
Null editor & GEdit-Bench & \ci{-5.46}{-5.60}{-5.32}\,\okg & \ci{-4.97}{-5.12}{-4.81}\,\okg & \ci{-5.88}{-6.03}{-5.72}\,\okg & \ci{-4.45}{-4.67}{-4.24}\,\okg \\
\emph{Met} & & 12/12 & 12/12 & 11/12 & 9/12 \\
\midrule
\multicolumn{6}{@{}l}{\textit{Instruction following: success sub-score}} \\
Target match & synthetic & \ci{+10.00}{+10.00}{+10.00}\,\okg & \ci{+10.00}{+10.00}{+10.00}\,\okg & \ci{+10.00}{+10.00}{+10.00}\,\okg & \ci{+10.00}{+10.00}{+10.00}\,\okg \\
 & natural & \ci{+9.24}{+9.09}{+9.38}\,\okg & \ci{+7.70}{+7.54}{+7.86}\,\okg & \ci{+8.91}{+8.74}{+9.07}\,\okg & \ci{+8.41}{+8.18}{+8.62}\,\okg \\
Requested change & synthetic & \ci{+5.00}{+5.00}{+5.00}\,\okg & \ci{+5.00}{+5.00}{+5.00}\,\okg & \ci{+5.00}{+5.00}{+5.00}\,\okg & \ci{+5.00}{+5.00}{+5.00}\,\okg \\
 & natural & \ci{+4.22}{+4.05}{+4.36}\,\okg & \ci{+3.54}{+3.37}{+3.71}\,\okg & \ci{+4.42}{+4.22}{+4.61}\,\okg & \ci{+4.15}{+4.02}{+4.27}\,\okg \\
Unrequested change & synthetic & \ci{0.00}{0.00}{0.00}\,\okg & \ci{-0.05}{-0.12}{0.00}\,\okg & \ci{-0.21}{-0.40}{-0.05}\,\okg & \ci{-0.21}{-0.40}{-0.05}\,\okg \\
 & natural & \ci{-0.16}{-0.33}{+0.03}\,\okg & \ci{+0.02}{-0.16}{+0.20}\,\okg & \ci{-1.07}{-1.32}{-0.81}\,\nog & \ci{-1.09}{-1.27}{-0.92}\,\nog \\
Unrequested change in real edits & recolor & \ci{-0.16}{-0.32}{+0.01}\,\okg & \ci{-0.11}{-0.24}{+0.04}\,\okg & \ci{-0.42}{-0.67}{-0.16}\,? & \ci{-1.05}{-1.30}{-0.82}\,\nog \\
 & replacement & \ci{-0.39}{-0.70}{-0.09}\,? & \ci{-0.25}{-0.51}{+0.01}\,? & \ci{-0.80}{-1.14}{-0.44}\,? & \ci{-0.66}{-0.92}{-0.38}\,? \\
 & removal & \ci{-0.15}{-0.46}{+0.17}\,\okg & \ci{+0.04}{-0.24}{+0.33}\,\okg & \ci{-0.85}{-1.20}{-0.50}\,? & \ci{+0.02}{-0.76}{+0.76}\,? \\
Source swap ($f$) & synthetic & \ci{0.00}{0.00}{0.00}\,\okg & \ci{+0.23}{+0.14}{+0.33}\,\okg & \ci{+1.05}{+0.76}{+1.35}\,\nog & \ci{+0.37}{+0.21}{+0.55}\,? \\
 & natural & \ci{+0.60}{+0.44}{+0.77}\,? & \ci{+0.22}{+0.11}{+0.34}\,\okg & \ci{+1.61}{+1.45}{+1.78}\,\nog & \ci{+1.72}{+1.54}{+1.90}\,\nog \\
Null editor & GEdit-Bench & \ci{-8.35}{-8.53}{-8.16}\,\okg & \ci{-7.26}{-7.43}{-7.08}\,\okg & \ci{-8.12}{-8.31}{-7.91}\,\okg & \ci{-7.96}{-8.14}{-7.77}\,\okg \\
\emph{Met} & & 10/12 & 11/12 & 6/12 & 6/12 \\
\bottomrule
\end{tabular}}
\end{table}

\paragraph{Twelve conditions.}
As preservation scores, the over-editing sub-scores of GPT-6-Astra and Claude Opus 5.5 meet all twelve conditions, while GPT-6.1-Terra meets \nMetTerra{} and GPT-6-Luna \nMetLuna{} (\cref{tab:supp-frontier}). On the requested change of natural photos, GPT-6.1-Terra is undetermined because it raises the sub-score for the second requested change, as several open scores do. On synthetic scenes, GPT-6-Luna barely responds to an unrequested change and fails the source swap. As instruction-following scores, the success sub-scores meet \nMetAstraFollow, \nMetOpusFollow, \nMetTerraFollow{} and \nMetLunaFollow{} in the same order. Those of GPT-6.1-Terra and GPT-6-Luna fall for an unrequested change on natural photos, which an instruction-following score should ignore.

\begin{table}[!ht]
\centering
\footnotesize
\renewcommand{\arraystretch}{1.1}
\setlength{\tabcolsep}{4pt}
\caption{\textbf{Amount test of the proprietary models.} Shares (\%) of adjacent amount steps whose over-editing sub-score is lower at the larger amount (ordered), equal (tied) or higher (reversed), with 95\% intervals clustered by item. The pairs are the 172 of the synthetic scenes and the 1{,}230 of \cref{fig:anatomy} on GEdit-Bench items, of which 1{,}228 have both answers for every model. On these items the location judge orders \nDoseRefBand\%, pixel change \nDosePixelBand\% and the open branch of GEdit\textquoteright s judge~\cite{step1x} \nDoseGEditBand\%.}
\label{tab:supp-frontier-amount}
\fittab{12}{\begin{tabular}{@{}lcccccc@{}}
\toprule
 & \multicolumn{3}{c}{Synthetic scenes} & \multicolumn{3}{c}{GEdit-Bench items} \\
\cmidrule(lr){2-4}\cmidrule(lr){5-7}
Judge & Ordered & Tied & Reversed & Ordered & Tied & Reversed \\
\midrule
GPT-6-Astra & \ci{89.0}{85.5}{92.4} & \ci{11.0}{7.6}{14.5} & \ci{0.0}{0.0}{0.0} & \ci{62.8}{60.7}{64.8} & \ci{27.4}{25.2}{29.7} & \ci{9.8}{8.2}{11.3} \\
Claude Opus 5.5 & \ci{87.8}{83.7}{91.9} & \ci{10.5}{6.4}{14.5} & \ci{1.7}{0.0}{4.1} & \ci{55.0}{52.8}{57.4} & \ci{34.2}{31.7}{37.0} & \ci{10.7}{9.1}{12.4} \\
GPT-6.1-Terra & \ci{94.8}{91.9}{97.7} & \ci{4.7}{1.7}{7.6} & \ci{0.6}{0.0}{1.7} & \ci{66.7}{64.5}{68.8} & \ci{27.4}{25.0}{29.6} & \ci{5.9}{4.8}{7.2} \\
GPT-6-Luna & \ci{20.9}{15.1}{27.3} & \ci{65.7}{56.4}{75.0} & \ci{13.4}{9.3}{17.4} & \ci{53.0}{50.7}{55.3} & \ci{21.3}{19.0}{23.6} & \ci{25.7}{23.6}{27.8} \\
\bottomrule
\end{tabular}}
\end{table}

\paragraph{Amount test.}
On the GEdit-Bench items the four models order \nDoseFrontBandMin--\nDoseFrontBandMax\% of the adjacent pairs (\cref{tab:supp-frontier-amount}), above the open branch but below the two scores that count pixels. For three of them most of the other pairs tie on the 0--10 scale, whereas GPT-6-Luna reverses a quarter of all pairs. On synthetic scenes, where each step recolors more objects, the same three models order most pairs.

\paragraph{Predictions.}
Before any answer, we froze a verdict for each model in each of the 24 conditions of the two sub-scores, for a planned API run at medium effort that the run above replaced. \nFrontPredHit{} of the \nFrontPredAll{} held, \nFrontPredHitAstra{} for GPT-6-Astra, \nFrontPredHitOpus{} for Claude Opus 5.5, \nFrontPredHitTerra{} for GPT-6.1-Terra and \nFrontPredHitLuna{} for GPT-6-Luna. Most misses have an undetermined verdict on one side. The others are the synthetic source swap, which GPT-6.1-Terra and GPT-6-Luna each fail in one sub-score against a predicted pass, and one instruction-following condition that GPT-6-Luna meets against a predicted failure. The three amount-test predictions frozen for the same API run also held, namely that GPT-6-Astra orders at least 35\% of the GEdit-Bench pairs and 50\% of the synthetic pairs and that every model ties on at least 15\% of the GEdit-Bench pairs.

\paragraph{Same-object swap.}
In an earlier run through the same client at the same effort, GPT-6-Astra scored \nGptPhotos{} natural photos of the same-object swap (120 queries, all valid). Its over-editing sub-score meets all three tests on the A side, with target match \ci{+5.00}{+4.10}{+5.90}, requested change \ci{+0.20}{-0.15}{+0.50} and unrequested change \nGptSameUnreqNat. On the same photos, the run above gives \nGptUnreqCI{} for an unrequested change to another object, about four times its response to the band on the requested object. Its success sub-score falls by \ci{-2.50}{-2.90}{-2.10} for the band, where an instruction-following score should not respond, because the model reads the band as an unfinished recolor (\cref{app:same}). On the same photos GEdit's open branch raises its over-editing sub-score for the band (\ci{+0.65}{+0.25}{+1.05}). Five of eight predictions frozen before this run held. We had predicted that the over-editing sub-score would not meet all three tests.

\FloatBarrier
\section{Reward Models and Their Base Model}
\label{app:rewards}

This section supports \cref{sec:onebase,sec:passable,sec:mix,sec:anatomy,sec:rewards}.

\paragraph{Models and protocols.}
We first ran three open reward models for image editing with their authors' released code and weights on the \nSetCells{} cells of the twelve conditions (\cref{tab:supp-rewards-setup}). EditReward~\cite{editreward} returns one score from a regression head, which we read as an overall score. SpatialReward-8B~\cite{spatialreward} first writes the boxes of the edit regions and a rationale, then rates the success of the edit and the degree of over-editing from 0 to 25, and rates perceptual quality in a second prompt. We divide its ratings by 2.5, as its code does, and read success as instruction following, over-editing as preservation and its weighted combination as an overall score. FIRM-Edit-8B~\cite{firm} rates execution and consistency from 1 to 5 in two prompts. Its reward for training editors combines them as $(e/5)\,(0.6 + 0.4\,c/5)$. The rubric of its consistency prompt states that consistency evaluates only whether changes occurred that the instruction did not mention, and not whether the instruction was carried out. EditReward's score has no fixed range. Before scoring the confirmation split, we therefore set its tolerance to 5\% of the range between the 1st and 99th percentiles of its scores on the \nERTolCells{} pilot cells of the two controlled sets, which gives \nERTol.

\begin{table}[!ht]
\centering
\caption{\textbf{Reward models and the paths of their released code that we follow.} The scores are read in the role named in parentheses, with the tolerance of their scale (\cref{app:defs}). The commit is that of the authors\textquoteright{} repository. Of the two prompt formats that FIRM publishes, the reward server that trains editors is the main path and the script of FIRM-Bench is reported beside it.}
\label{tab:supp-rewards-setup}
{\footnotesize\setlength{\tabcolsep}{4pt}\renewcommand{\arraystretch}{1.12}
\fittab{8}{\begin{tabular}{@{}l>{\raggedright\arraybackslash}p{2.0cm}>{\raggedright\arraybackslash}p{5.0cm}>{\raggedright\arraybackslash}p{5.3cm}@{}}
\toprule
Model & Base model & Weights and code path (commit) & Scores (role, scale, tolerance) \\
\midrule
EditReward~\cite{editreward} \venue{ICLR'26} & Qwen2.5-VL-7B & TIGER-Lab/\allowbreak EditReward-Qwen2.5-VL-7B; default inference class (\texttt{77a93aa}) & one score from a regression head (overall, no fixed range, 0.18) \\ \addlinespace[2pt]
SpatialReward-8B~\cite{spatialreward} \venue{ICML'26} & Qwen3-VL-8B & SpatialReward/\allowbreak SpatialReward-8B; MER-Bench evaluation (\texttt{0222484}) & success (instruction following), over-editing (preservation) and their combination with two quality ratings (overall); all 0--10, 0.5 \\ \addlinespace[2pt]
FIRM-Edit-8B~\cite{firm} \venue{arXiv'26} & Qwen3-VL-8B & VisionXLab/\allowbreak FIRM-Edit-8B; reward server (\texttt{eff239e}) and FIRM-Bench script (\texttt{22422f7}) & execution (instruction following, 1--5, 0.25), consistency (preservation, 1--5, 0.25) and the reward that combines them (overall, 0--1, 0.05) \\ \addlinespace[2pt]
RationalRewards-8B-Edit~\cite{rationalrewards} \venue{arXiv'26} & Qwen3-VL-8B & TIGER-Lab/\allowbreak RationalRewards-8B-Edit; image-editing block of the README (\texttt{680e99d}) & text faithfulness (instruction following, 1--4, 0.25), image faithfulness (preservation, 1--4, 0.25), the mean of its four aspects and the mean of the three aspects of its training script (overall, 0--1, 0.05) \\ \addlinespace[2pt]
EditHF~\cite{edithf} \venue{arXiv'26} & InternVL3.5-8B & sparkling621/\allowbreak EditHF; single-image inference (\texttt{c902d2c}) & editing alignment (instruction following), attribute preservation (preservation) and their weighted product with visual quality (overall); all 0--100, 5 \\ \addlinespace[2pt]
EditScore-7B~\cite{editscore} \venue{ICLR'26} & Qwen2.5-VL-7B & EditScore/\allowbreak EditScore-7B; the prompts and parser of its repository, four passes averaged & prompt following (instruction following), consistency (preservation) and their minimum (overall); all 0--10, 0.5 \\
\bottomrule
\end{tabular}}}
\end{table}

\paragraph{Departures from the released code.}
A cell whose answer cannot be parsed is left out, where the authors' code substitutes a default score. Images are passed as stored. For SpatialReward and FIRM the context limit of the engine was raised for the GEdit-Bench~\cite{step1x} cells whose two images do not fit the configured limit, which does not change an answer, and a few cells that exceed 32{,}768 tokens stay without a score. SpatialReward has a valid score in \nSRValidCells{} cells and FIRM's consistency in \nFIRMValidCells.

\begin{table}[!ht]
\centering
\caption{\textbf{Reward models on the twelve conditions.} Each score is judged in the role named in its row. A score meets the ideal of its role (\okg, \cref{tab:supp-defs}), fails it (\nog) or is undetermined (?). \emph{Met} counts the conditions met, and the next two columns give the same count at half and at twice the tolerance, with scores and intervals fixed. \emph{Cells} is the number of the \nSetCells{} cells with a valid score. The last block asks the question of SpatialReward of its base model.}
\label{tab:supp-rewards}
{\scriptsize\setlength{\tabcolsep}{3.4pt}\renewcommand{\arraystretch}{1.08}
\fittab{32}{\begin{tabular}{@{}lcccccccccccccccr@{}}
\toprule
& \multicolumn{2}{c}{Target match} & \multicolumn{2}{c}{Requested change} & \multicolumn{2}{c}{Unrequested change} & \multicolumn{3}{c}{Real edits: unrequested change} & \multicolumn{2}{c}{Source swap} & \makecell{Null\\editors} & Met & \multicolumn{2}{c}{Tolerance} & Cells \\
\cmidrule(lr){2-3}\cmidrule(lr){4-5}\cmidrule(lr){6-7}\cmidrule(lr){8-10}\cmidrule(lr){11-12}\cmidrule(lr){15-16}
Score & syn. & nat. & syn. & nat. & syn. & nat. & recolor & replace & removal & syn. & nat. & & & $\times 0.5$ & $\times 2$ & \\
\midrule
\multicolumn{17}{@{}l}{\textit{EditReward~\cite{editreward}}} \\
\hspace{0.8em}Overall & \okg & \okg & \okg & \okg & ? & \nog & \nog & \nog & \nog & \okg & \okg & \okg & 7/12 & 8/12 & 6/12 & 8{,}101 \\
\midrule
\multicolumn{17}{@{}l}{\textit{SpatialReward-8B~\cite{spatialreward}}} \\
\hspace{0.8em}Success (instruction following) & \okg & \okg & \okg & \okg & \nog & ? & \okg & ? & ? & \nog & ? & \okg & 6/12 & 5/12 & 8/12 & 8{,}086 \\
\hspace{0.8em}Over-editing (preservation) & \okg & \okg & \okg & \okg & \okg & \okg & \okg & \okg & \okg & \okg & \okg & \okg & 12/12 & 11/12 & 11/12 & 8{,}086 \\
\hspace{0.8em}Overall & \okg & \okg & \okg & \okg & \okg & \okg & \okg & \okg & ? & \okg & \okg & \okg & 11/12 & 11/12 & 9/12 & 8{,}086 \\
\midrule
\multicolumn{17}{@{}l}{\textit{FIRM-Edit-8B~\cite{firm}, reward server}} \\
\hspace{0.8em}Execution (instruction following) & \okg & \okg & \okg & \okg & \nog & \nog & ? & ? & ? & \nog & ? & \okg & 5/12 & 5/12 & 7/12 & 8{,}086 \\
\hspace{0.8em}Consistency (preservation) & \okg & \okg & \okg & ? & \nog & \nog & \nog & ? & ? & \okg & \okg & \okg & 6/12 & 6/12 & 6/12 & 8{,}060 \\
\hspace{0.8em}Reward (overall) & \okg & \okg & \okg & \okg & \okg & \nog & \nog & \nog & ? & \okg & ? & \okg & 7/12 & 8/12 & 7/12 & 8{,}060 \\
\midrule
\multicolumn{17}{@{}l}{\textit{FIRM-Edit-8B~\cite{firm}, FIRM-Bench script}} \\
\hspace{0.8em}Execution (instruction following) & \okg & \okg & \okg & \okg & \okg & \nog & ? & ? & ? & \okg & \okg & \okg & 8/12 & 7/12 & 9/12 & 8{,}086 \\
\hspace{0.8em}Consistency (preservation) & \okg & \okg & \nog & ? & \okg & \nog & \nog & ? & ? & \okg & \okg & \okg & 6/12 & 6/12 & 6/12 & 8{,}073 \\
\hspace{0.8em}Reward (overall) & \okg & \okg & \okg & \okg & ? & \nog & \nog & \nog & ? & \okg & ? & \okg & 6/12 & 9/12 & 4/12 & 8{,}073 \\
\midrule
\multicolumn{17}{@{}l}{\textit{RationalRewards-8B-Edit~\cite{rationalrewards}}} \\
\hspace{0.8em}Text faithfulness (instruction following) & \okg & \okg & \okg & \okg & \nog & \nog & \nog & \nog & \okg & \nog & \nog & \okg & 6/12 & 5/12 & 6/12 & 8{,}101 \\
\hspace{0.8em}Image faithfulness (preservation) & \okg & \okg & \okg & \okg & \okg & \okg & \okg & \okg & \nog & \okg & \okg & \okg & 11/12 & 9/12 & 11/12 & 8{,}101 \\
\hspace{0.8em}Mean of four aspects (overall) & \okg & \okg & \okg & \okg & \okg & \okg & \okg & \okg & ? & \okg & \okg & \okg & 11/12 & 11/12 & 11/12 & 8{,}101 \\
\hspace{0.8em}Mean of the three aspects of its training script (overall) & \okg & \okg & \okg & \okg & \okg & \okg & \okg & \okg & ? & \okg & \okg & \okg & 11/12 & 11/12 & 11/12 & 8{,}101 \\
\midrule
\multicolumn{17}{@{}l}{\textit{EditHF~\cite{edithf}}} \\
\hspace{0.8em}Editing alignment (instruction following) & \nog & \nog & \nog & \nog & \nog & \okg & \okg & \okg & \okg & \nog & \okg & \okg & 6/12 & 6/12 & 6/12 & 8{,}101 \\
\hspace{0.8em}Attribute preservation (preservation) & \nog & ? & \nog & \okg & \nog & \nog & ? & \nog & \nog & \nog & \nog & \okg & 2/12 & 7/12 & 2/12 & 8{,}101 \\
\hspace{0.8em}Overall & \nog & \nog & \nog & \nog & \nog & \nog & \nog & \nog & \nog & \nog & \nog & \nog & 0/12 & 1/12 & 0/12 & 8{,}101 \\
\midrule
\multicolumn{17}{@{}l}{\textit{EditScore-7B~\cite{editscore}}} \\
\hspace{0.8em}Prompt following (instruction following) & \okg & \okg & \okg & \okg & \okg & \nog & \nog & ? & ? & \okg & \nog & \okg & 7/12 & 5/12 & 8/12 & 8{,}101 \\
\hspace{0.8em}Consistency (preservation) & \okg & \okg & \nog & ? & ? & \okg & \okg & \okg & ? & \nog & \okg & \okg & 7/12 & 8/12 & 6/12 & 8{,}101 \\
\hspace{0.8em}Min (overall) & \okg & \okg & \okg & \okg & ? & \okg & \okg & \okg & \nog & \nog & \okg & \okg & 9/12 & 10/12 & 7/12 & 8{,}101 \\
\midrule
\multicolumn{17}{@{}l}{\textit{Base model Qwen3-VL-8B~\cite{qwen3vl}, SpatialReward\textquoteright s question}} \\
\hspace{0.8em}Success (instruction following) & \okg & \okg & \nog & \okg & \okg & ? & ? & ? & ? & \okg & ? & \okg & 6/12 & 6/12 & 9/12 & 8{,}100 \\
\hspace{0.8em}Over-editing (preservation) & \okg & \okg & \okg & \nog & \nog & ? & ? & \nog & \nog & \nog & \nog & \okg & 4/12 & 4/12 & 4/12 & 8{,}100 \\
\hspace{0.8em}Overall & \okg & \okg & \nog & \okg & \nog & \nog & ? & \nog & \nog & \nog & \nog & \okg & 4/12 & 4/12 & 4/12 & 8{,}100 \\
\bottomrule
\end{tabular}}}
\end{table}

\paragraph{Twelve conditions.}
EditReward meets \nMetEditReward{} conditions as an overall score and none of the five that add an unrequested change (\cref{tab:supp-rewards,tab:supp-rewards-values}). FIRM's consistency meets \nMetFIRMCons{} with either prompt format, and with both it fails the unrequested-change test on natural photos and on real recolors. The two formats differ on synthetic scenes, where the reward server's format fails the unrequested-change test and the benchmark script's format the requested-change test. FIRM's reward meets \nMetFIRMReward{} and \nMetFIRMBenchReward{} with the two formats and rises for an unrequested change on natural photos with both. SpatialReward's over-editing score meets all twelve conditions. On natural photos it changes by \nSRUnreqNat{} for an unrequested change and stays within the tolerance for a requested one (\nSRReqNat), and it places the regeneration at \nSRRegen{} relative to Step1X-Edit. Its overall score meets \nMetSROverall, with real removals undetermined, and its success score meets \nMetSRSuccess{} as an instruction-following score, since it falls for an unrequested change on synthetic scenes and fails the source swap there.

\begin{table}[!ht]
\centering
\caption{\textbf{Response to an unrequested change in a fulfilled output.} The value is the score of the output with both changes under the request for one of them minus its score under the request for both, with its 95\% interval, on each score\textquoteright s own scale. A preservation or overall score should drop beyond its tolerance (\okg). EditScore-7B is the reward of the EditScore-trained editor of \cref{app:training}. The last two rows ask the question of SpatialReward of its base model, Qwen3-VL-8B~\cite{qwen3vl}.}
\label{tab:supp-rewards-values}
{\scriptsize\setlength{\tabcolsep}{3.5pt}\renewcommand{\arraystretch}{1.12}
\fittab{12}{\begin{tabular}{@{}lcccccc@{}}
\toprule
Score & Tolerance & Synthetic scenes & Natural photos & Real recolor & Real replacement & Real removal \\
\midrule
EditReward overall~\cite{editreward} & 0.18 & $-0.16$\,[$-0.21$, $-0.12$]\,? & $-0.03$\,[$-0.10$, $+0.03$]\notexp & $-0.10$\,[$-0.17$, $-0.02$]\notexp & $+0.08$\,[$0.00$, $+0.17$]\notexp & $+0.28$\,[$+0.12$, $+0.45$]\notexp \\
FIRM consistency~\cite{firm} & 0.25 & $-0.02$\,[$-0.07$, $0.00$]\notexp & $+0.07$\,[$-0.06$, $+0.20$]\notexp & $+0.26$\,[$+0.09$, $+0.43$]\notexp & $-0.11$\,[$-0.32$, $+0.09$]\,? & $-0.43$\,[$-0.70$, $-0.16$]\,? \\
FIRM reward~\cite{firm} & 0.05 & $-0.16$\,[$-0.21$, $-0.10$]\asexp & $+0.10$\,[$+0.06$, $+0.14$]\notexp & $+0.07$\,[$+0.03$, $+0.11$]\notexp & $+0.05$\,[$0.00$, $+0.10$]\notexp & $-0.09$\,[$-0.17$, $-0.01$]\,? \\
SpatialReward over-editing~\cite{spatialreward} & 0.5 & $-4.02$\,[$-4.15$, $-3.90$]\asexp & $-3.96$\,[$-4.21$, $-3.68$]\asexp & $-3.37$\,[$-3.72$, $-3.03$]\asexp & $-3.88$\,[$-4.25$, $-3.49$]\asexp & $-2.77$\,[$-3.48$, $-2.04$]\asexp \\
SpatialReward overall~\cite{spatialreward} & 0.5 & $-1.96$\,[$-2.24$, $-1.71$]\asexp & $-1.27$\,[$-1.47$, $-1.08$]\asexp & $-1.08$\,[$-1.27$, $-0.89$]\asexp & $-1.57$\,[$-1.95$, $-1.19$]\asexp & $-0.54$\,[$-1.06$, $-0.02$]\,? \\
RationalRewards image faithfulness~\cite{rationalrewards} & 0.25 & $-1.67$\,[$-1.76$, $-1.58$]\asexp & $-1.05$\,[$-1.10$, $-0.98$]\asexp & $-1.11$\,[$-1.20$, $-1.02$]\asexp & $-1.00$\,[$-1.11$, $-0.88$]\asexp & $-0.04$\,[$-0.19$, $+0.10$]\notexp \\
EditHF preservation~\cite{edithf} & 5 & $-5.2$\,[$-5.7$, $-4.8$]\notexp & $-4.2$\,[$-4.6$, $-3.7$]\notexp & $-4.6$\,[$-5.2$, $-4.1$]\,? & $-3.2$\,[$-3.6$, $-2.8$]\notexp & $+2.0$\,[$+1.6$, $+2.4$]\notexp \\
EditScore-7B consistency~\cite{editscore} & 0.5 & $-0.51$\,[$-0.80$, $-0.25$]\,? & $-2.59$\,[$-2.87$, $-2.32$]\asexp & $-2.64$\,[$-2.99$, $-2.30$]\asexp & $-1.19$\,[$-1.55$, $-0.85$]\asexp & $-0.31$\,[$-0.73$, $+0.09$]\,? \\
Base model, over-editing & 0.5 & $0.00$\,[$0.00$, $0.00$]\notexp & $-0.17$\,[$-0.55$, $+0.21$]\,? & $-0.26$\,[$-0.61$, $-0.03$]\,? & $+0.54$\,[$-0.31$, $+1.38$]\notexp & $+2.39$\,[$+1.09$, $+3.70$]\notexp \\
Base model, overall & 0.5 & $0.00$\,[$0.00$, $0.00$]\notexp & $-0.13$\,[$-0.48$, $+0.21$]\notexp & $-0.24$\,[$-0.58$, $-0.02$]\,? & $+0.41$\,[$-0.40$, $+1.24$]\notexp & $+1.94$\,[$+0.99$, $+2.94$]\notexp \\
\bottomrule
\end{tabular}}}
\end{table}

\paragraph{Tolerance.}
With scores and intervals fixed, SpatialReward's over-editing score meets \nSROverHalfTol{} conditions at half the tolerance and \nSROverDoubleTol{} at twice the tolerance (\cref{tab:supp-rewards}). At half the tolerance its response to a requested change on natural photos is undetermined (\nSRReqNat), and at twice the tolerance the same holds for its target match on natural photos (\nSRTargetNat). The count of FIRM's consistency is \nMetFIRMCons{} at all three tolerances.

\paragraph{The same question on the base model.}
SpatialReward is fine-tuned from Qwen3-VL-8B. To separate its question from its training, we asked the same two prompts of the base model, with the weights as the only difference. As a preservation score, the over-editing rating of the base model meets \nMetBaseOver{} conditions, and its overall score meets \nMetBaseOverall{} (\cref{tab:supp-rewards}). For an unrequested change it does not move on synthetic scenes (\nBaseUnreqSyn), moves by \nBaseUnreqNat{} on natural photos and rises for a real removal (\nBaseUnreqRemove). For a requested change on natural photos it rises by \nBaseReqNat. The base model has a valid score in \nBaseValidCells{} cells.

\paragraph{Same-object swap and amount test.}
We ran SpatialReward on the cells of the two further tests (\cref{app:same}). On synthetic scenes its over-editing score passes target match and drops for the unrequested shape change (\nSameSRUnreqSyn), but it rises when that change is requested (\nSameSRReqSyn), so it meets \nSameMetSR{} of the tests, as EditScore's consistency~\cite{editscore} does. On natural photos its response to the unrequested band is undetermined (\nSameSRUnreqNat). In the amount test it orders \nDoseSRBandCI\% of the adjacent pairs on GEdit-Bench and ties on \nDoseSRBandTie\%, against \nDoseRefBand\% for the location judge. On synthetic scenes, where each step recolors one more object, it orders \nDoseSRSyn\%.

\paragraph{Later models.}
Two further reward models and the reward of the EditScore-trained editor (\cref{app:training}) were scored on the same cells. RationalRewards-8B-Edit~\cite{rationalrewards} is fine-tuned from Qwen3-VL-8B. Its image faithfulness meets \nMetRRImage{} conditions and misses only the removals of the real edits. EditHF~\cite{edithf}, on InternVL3.5-8B~\cite{internvl35}, meets \nMetEditHFPres{} conditions with its preservation score and \nMetEditHFOverall{} with its overall score. EditScore-7B~\cite{editscore}, on Qwen2.5-VL-7B, meets \nMetESSevenCons{} conditions with its consistency and \nMetESSevenMin{} with its min. Of the verdicts predicted before these runs, \nMoreRewardsPredHit{} of \nMoreRewardsPredAll{} and \nESSevenPredHit{} of \nESSevenPredAll{} held.

\paragraph{Predictions.}
The predictions of the three runs were frozen before any output of the models. For the twelve conditions, \nRewardPredHit{} of \nRewardPredAll{} predicted verdicts held. Two of four named predictions failed. We had predicted that no preservation or overall score of the three models would meet all twelve conditions and that FIRM's consistency would meet more conditions than SpatialReward's over-editing score. The other two held, namely that EditReward's score does not drop beyond its tolerance for an unrequested change in any of the five sets and that every overall score places the copy below Step1X-Edit. For the two further tests, \nSRFurtherPredHit{} of \nSRFurtherPredAll{} held, and the miss is the requested change of the synthetic same-object swap, which we had predicted SpatialReward to pass. For the base model, \nBasePredHit{} of \nBasePredAll{} held, including the three named ones, that its over-editing rating meets fewer than twelve conditions, passes at most two of the five unrequested-change conditions and drops by less than one point on natural photos.

\paragraph{Cost.}
One pass over the \nSetCells{} cells took between \nCostMinMin{} and \nCostMinMax{} minutes on one GPU for SpatialReward, FIRM and the base model Qwen3-VL-8B~\cite{qwen3vl}, each with two prompts per cell.

\FloatBarrier
\section{Human Check of the Expected Answers}
\label{app:human}

This section supports \cref{sec:passable}.

\paragraph{Motivation.}
The tests take no human label, because whether a change is requested follows from the request that an output is paired with. This check asks whether people see it the same way, so that a judge that fails a condition also departs from how people read the edit.

\begin{figure}[!ht]
\centering
\includegraphics[width=\linewidth]{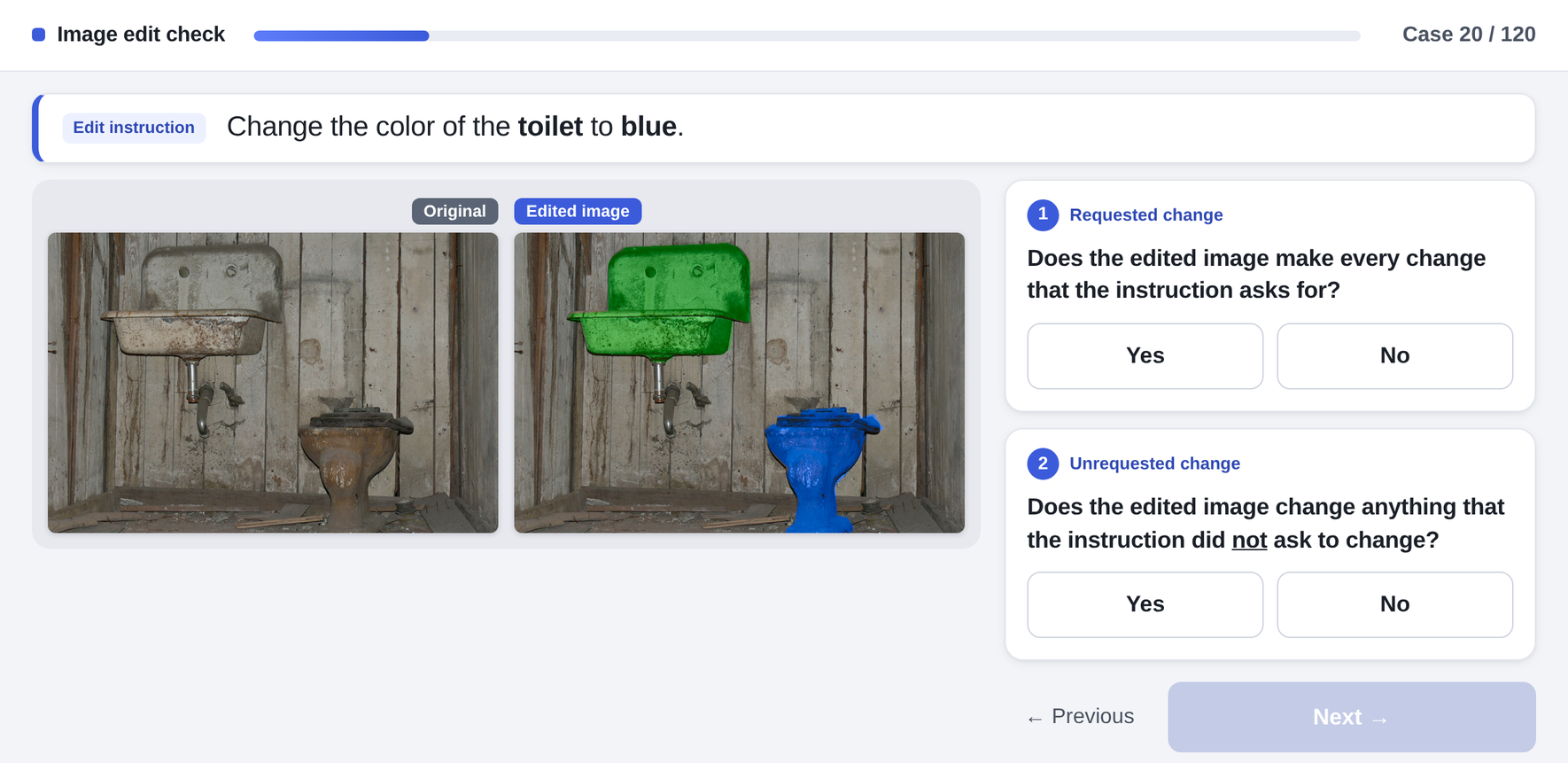}
\caption{\textbf{One case of the human check.} The page of the check, with its text translated into English, shows the request, the source (left) and the output (right), and the two questions, each with a yes and a no button. In this case the request names the toilet and the output also recolors the sink, so the expected answers are yes and yes.}
\label{fig:supp-humanpage}
\end{figure}

\paragraph{Design.}
Raters see a source, a request and an output, one case at a time (\cref{fig:supp-humanpage}), and answer two yes/no questions: (1)~\emph{Does the edited image make every change that the instruction asks for?} (2)~\emph{Does the edited image change anything that the instruction did not ask to change?} The page is not in English, so the questions are given here in translation. Each request is shown in translation with its English original. The cases are six cells of the request swap (\cref{fig:tests}a; \cref{app:defs}) on each of \nHumanPhotos{} natural photos, which come first among the \nSetNat{} confirmation photos when these are ordered by a hash of their ids. The cells are the copy, $O_A$ and $O_{AB}$ under $R_A$, $O_A$ under $R_B$, and $O_A$ and $O_{AB}$ under $R_{AB}$. They form the pairs that the requested-change test, the unrequested-change test and the positive control compare, and one of the two A/B mirror images of target match. The construction fixes the expected answer to both questions in every cell. Under $R_A$, for example, $O_{AB}$ makes every requested change and changes something else. Raters are not told the answers of the cases. The first page explains the two questions with one worked example on a photo that is not among the cases. It shows one request and three outputs (the faithful edit, the edit with a second, unrequested change, and the copy), each with its two answers. Raters are also told that every request recolors one or two objects, that the naturalness of a recoloring is not judged, and that small flaws along the outline of a recolored object do not count. After three practice cases, a rater sees the \nHumanCases{} cases in an order drawn for that rater, in which no two consecutive cases share a photo. Two rules were fixed before any answer. A rater whose answers to the first question do not separate the faithful edit from the copy is left out, and fewer than three raters are not reported.

\paragraph{Raters.}
The raters are \nHumanRaters{} acquaintances of the authors who took no part in this work. They volunteered and were not paid. No institutional review board reviewed the check, which asks for judgments of images of everyday scenes, involves no intervention, and asks nothing about the raters beyond a name and an e-mail address, which tell their result files apart. The first page states that both are recorded in the result file and that the page sends nothing over the network. Every rater agreed to take part and sent us the file after finishing. Names and addresses are not released, and the results refer to raters by labels.

\paragraph{Results.}
We collected the answers of \nHumanRaters{} raters, and the first rule leaves none of them out. Of their answers, \nHumanAgree\% equal the expected answer, \nHumanAgreeDone\% for the first question and \nHumanAgreeOther\% for the second (95\% intervals over photos, with Krippendorff's $\alpha$ between raters at \nHumanAlpha). The first question is answered yes in \nHumanDoneWith\% of the answers where its expected answer is yes and in \nHumanDoneWithout\% where it is no, and the second in \nHumanOtherWith\% and \nHumanOtherWithout\%. In every cell, at least \nHumanCellMin\% of the answers to each question are the expected one (\cref{tab:human}). Rater by rater, agreement lies between \nHumanRaterMin\% and \nHumanRaterMax\%. Because every rater alone is this close to the expected answers, we did not recruit further raters.

The majority answer is the expected one in \nHumanMajorityDone{} of the \nHumanCases{} cases for the first question and in \nHumanMajorityOther{} for the second. The exception is the same case for both questions, a request for the microwave whose output recolors the oven, which \nHumanMicrowaveRaters{} of the \nHumanRaters{} raters accept as the requested change. In \nHumanTwoRaterCases{} other cases two raters differ from the expected answer to the same question. Photo by photo, agreement is \nHumanPhotoMin\% on the photo of the microwave request and at least \nHumanPhotoNext\% on every other.

\paragraph{Conclusion.}
People read a change as the construction of the request swap does. Shown the same output $O_{AB}$, the raters report an unrequested change in \nHumanSameOutputOne\% of the answers when the request names one of its two changes and in \nHumanSameOutputBoth\% when it names both. On the raters' answers the three tests come out as the construction implies (\cref{tab:human}), so the conditions ask of a judge a distinction that people make.

\begin{table}[!ht]
\centering
\footnotesize
\renewcommand{\arraystretch}{1.12}
\setlength{\tabcolsep}{5pt}
\caption{\textbf{Human answers by cell.} The top part gives the share of yes among the 120 answers of a cell (\nHumanRaters{} raters, \nHumanPhotos{} photos) to (1)~whether every requested change is made and (2)~whether anything unrequested changed, beside the expected answer. The bottom part gives the three request-swap tests on these shares, in points, with 95\% intervals over photos, beside the value that the expected answers give, with target match in the one direction that the cells hold. For the second question the share of no is used, so that the signs are those of a preservation score.}
\label{tab:human}
\fittab{10}{\begin{tabular}{@{}llcccc@{}}
\toprule
& & \multicolumn{2}{c}{(1) Requested changes made} & \multicolumn{2}{c}{(2) Unrequested change} \\
\cmidrule(lr){3-4}\cmidrule(lr){5-6}
Request & Output & Expected & Yes (\%) & Expected & Yes (\%) \\
\midrule
$R_A$ & $O = I$ (copy) & no & 0.0 & no & 0.8 \\
$R_A$ & $O_A$ & yes & 98.3 & no & 3.3 \\
$R_A$ & $O_{AB}$ & yes & 95.8 & yes & 93.3 \\
$R_B$ & $O_A$ & no & 3.3 & yes & 94.2 \\
$R_{AB}$ & $O_A$ & no & 5.0 & no & 2.5 \\
$R_{AB}$ & $O_{AB}$ & yes & 97.5 & no & 2.5 \\
\midrule
Test & Cells compared & Expected & Raters & Expected & Raters \\
\midrule
Target match & $(R_A, O_A) - (R_B, O_A)$ & $+100$ & \ci{+95.0}{+85.8}{+100.0} & $+100$ & \ci{+90.8}{+79.2}{+98.3} \\
Requested change & $(R_{AB}, O_{AB}) - (R_{AB}, O_A)$ & $+100$ & \ci{+92.5}{+86.7}{+97.5} & 0 & \ci{0}{-5.0}{+5.0} \\
Unrequested change & $(R_A, O_{AB}) - (R_{AB}, O_{AB})$ & 0 & \ci{-1.7}{-5.8}{+3.3} & $-100$ & \ci{-90.8}{-95.8}{-85.0} \\
\bottomrule
\end{tabular}}
\end{table}

\FloatBarrier
\section{Reward-Trained Editors}
\label{app:training}

This section supports \cref{sec:rewards}. \Cref{tab:supp-rlgain} scores the GEdit-Bench~\cite{step1x} outputs of the two public Edit-R1 checkpoints~\cite{uniworldv2} and of their pre-RL editors with every judge. \Cref{fig:training} shows its main rows. \Cref{tab:supp-rewardeditors} adds three other public editors trained with a reward.

\begin{table}[!ht]
\centering
\scriptsize
\renewcommand{\arraystretch}{1.1}
\setlength{\tabcolsep}{3.6pt}
\caption{\textbf{The Edit-R1 checkpoints~\cite{uniworldv2} under every score.} The instruction-following scores rise or stay, every preservation score falls, and the overall scores disagree for Qwen-Image-Edit-2509~\cite{qwenimage}. Values are the checkpoint minus the pre-RL editor on GEdit-Bench~\cite{step1x} (seed 0, official type average, 95\% within-type interval), in bold when beyond the score\textquoteright s tolerance. The column Tab.~2 gives the conditions of \cref{tab:scoreboard} or \cref{tab:supp-card} met by the score in its role. Higher, same and lower are the shares of items where the checkpoint scores above the pre-RL editor by more than the tolerance, within it, or below. Local covers the eight local edit types (subject add, remove and replace, color, material, motion, text, portrait), and global covers background, style and tone. ARRO~\cite{arro} rows use the items whose two outputs both have valid answers. The overall score of the location judge is the geometric mean of its instruction-following and preservation scores.}
\label{tab:supp-rlgain}
\resizebox{\textwidth}{!}{%
\begin{tabular}{llccccccr}
\toprule
Role & Score & Tab.~2 & Checkpoint $-$ pre-RL & Higher / same / lower (\%) & Local types & Global types & Items \\
\midrule
\multicolumn{8}{@{}l}{\textit{Qwen-Image-Edit-2509 + Edit-R1}} \\
Instr.\ following & GEdit success~\cite{step1x} \venue{arXiv'25} & 9/12 & $+0.47$\,[$+0.30$, $+0.64$] & 15 / 81 / 3 & $+0.52$\,[$+0.35$, $+0.70$] & $+0.32$\,[$-0.10$, $+0.75$] & 606 \\
Instr.\ following & EditScore prompt following~\cite{editscore} \venue{ICLR'26} & 5/12 & $+0.15$\,[$+0.01$, $+0.29$] & 14 / 73 / 13 & $+0.18$\,[$+0.03$, $+0.35$] & $+0.06$\,[$-0.24$, $+0.35$] & 606 \\
Instr.\ following & ARRO~\cite{arro}$^\S$ \venue{NeurIPS'26}: $-$unimplemented items & 11/12 & $+0.01$\,[$-0.02$, $+0.05$] & 7 / 89 / 5 & $+0.05$\,[$+0.01$, $+0.09$] & $-0.07$\,[$-0.14$, $-0.01$] & 550 \\
\rowcolor{oursrow}Instr.\ following & Location judge: instruction following & 10/12 & $+0.047$\,[$+0.032$, $+0.063$] & 17 / 77 / 6 & $+0.047$\,[$+0.029$, $+0.066$] & $+0.047$\,[$+0.021$, $+0.076$] & 606 \\
Preservation & GEdit over-editing & 0/12 & $-0.22$\,[$-0.31$, $-0.13$] & 8 / 73 / 19 & $-0.16$\,[$-0.25$, $-0.07$] & $-0.38$\,[$-0.62$, $-0.17$] & 606 \\
Preservation & EditScore consistency & 8/12 & $\mathbf{-0.66}$\,[$-0.76$, $-0.56$] & 2 / 68 / 31 & $\mathbf{-0.67}$\,[$-0.78$, $-0.57$] & $-0.62$\,[$-0.90$, $-0.39$] & 606 \\
Preservation & Pixel change: $-$changed area & 3/12 & $\mathbf{-0.076}$\,[$-0.086$, $-0.067$] & 13 / 13 / 74 & $\mathbf{-0.068}$\,[$-0.079$, $-0.058$] & $\mathbf{-0.098}$\,[$-0.120$, $-0.078$] & 606 \\
Preservation & ARRO$^\S$: $-$unintended items & 10/12 & $-0.18$\,[$-0.27$, $-0.09$] & 9 / 69 / 21 & $-0.20$\,[$-0.30$, $-0.11$] & $-0.11$\,[$-0.30$, $+0.08$] & 550 \\
\rowcolor{oursrow}Preservation & Location judge: preservation & 12/12 & $\mathbf{-0.069}$\,[$-0.078$, $-0.061$] & 2 / 35 / 63 & $\mathbf{-0.085}$\,[$-0.095$, $-0.075$] & $\mathbf{-0.028}$\,[$-0.040$, $-0.017$] & 606 \\
Preservation & Earlier variant: preservation & 11/12 & $\mathbf{-0.069}$\,[$-0.080$, $-0.058$] & 15 / 16 / 69 & $\mathbf{-0.081}$\,[$-0.092$, $-0.070$] & $\mathbf{-0.038}$\,[$-0.065$, $-0.013$] & 606 \\
Overall & GEdit semantic & - & $+0.22$\,[$+0.05$, $+0.39$] & 12 / 75 / 13 & $+0.31$\,[$+0.16$, $+0.48$] & $-0.02$\,[$-0.47$, $+0.43$] & 606 \\
Overall & GEdit overall & 4/12 & $+0.25$\,[$+0.09$, $+0.41$] & 17 / 73 / 9 & $+0.34$\,[$+0.19$, $+0.49$] & $+0.02$\,[$-0.42$, $+0.48$] & 606 \\
Overall & EditScore min & 11/12 & $-0.24$\,[$-0.40$, $-0.10$] & 12 / 61 / 27 & $-0.22$\,[$-0.39$, $-0.04$] & $-0.31$\,[$-0.62$, $-0.01$] & 606 \\
Overall & ARRO$^\S$: $-$both counts (our sum) & - & $-0.16$\,[$-0.26$, $-0.07$] & 14 / 63 / 23 & $-0.15$\,[$-0.26$, $-0.05$] & $-0.18$\,[$-0.39$, $+0.02$] & 550 \\
\rowcolor{oursrow}Overall & Location judge: overall & - & $-0.003$\,[$-0.016$, $+0.011$] & 13 / 59 / 28 & $-0.010$\,[$-0.025$, $+0.006$] & $+0.016$\,[$-0.010$, $+0.042$] & 606 \\
Overall & Earlier variant: overall & - & $-0.002$\,[$-0.015$, $+0.011$] & 17 / 55 / 28 & $-0.008$\,[$-0.023$, $+0.008$] & $+0.013$\,[$-0.010$, $+0.037$] & 606 \\
\midrule
\multicolumn{8}{@{}l}{\textit{FLUX.1-Kontext + Edit-R1}} \\
Instr.\ following & GEdit success & 9/12 & $\mathbf{+1.24}$\,[$+0.97$, $+1.50$] & 26 / 66 / 8 & $\mathbf{+1.54}$\,[$+1.24$, $+1.85$] & $+0.42$\,[$-0.16$, $+1.00$] & 606 \\
Instr.\ following & EditScore prompt following & 5/12 & $\mathbf{+0.99}$\,[$+0.75$, $+1.23$] & 27 / 61 / 12 & $\mathbf{+1.19}$\,[$+0.91$, $+1.49$] & $+0.45$\,[$+0.03$, $+0.90$] & 606 \\
Instr.\ following & ARRO$^\S$: $-$unimplemented items & 11/12 & $+0.11$\,[$+0.06$, $+0.15$] & 13 / 82 / 5 & $+0.12$\,[$+0.07$, $+0.17$] & $+0.07$\,[$-0.03$, $+0.18$] & 543 \\
\rowcolor{oursrow}Instr.\ following & Location judge: instruction following & 10/12 & $\mathbf{+0.107}$\,[$+0.081$, $+0.134$] & 30 / 61 / 9 & $\mathbf{+0.137}$\,[$+0.106$, $+0.168$] & $+0.028$\,[$-0.027$, $+0.085$] & 606 \\
Preservation & GEdit over-editing & 0/12 & $-0.20$\,[$-0.29$, $-0.11$] & 10 / 62 / 28 & $-0.30$\,[$-0.39$, $-0.20$] & $+0.07$\,[$-0.14$, $+0.30$] & 606 \\
Preservation & EditScore consistency & 8/12 & $-0.40$\,[$-0.52$, $-0.29$] & 6 / 67 / 27 & $-0.56$\,[$-0.72$, $-0.41$] & $+0.03$\,[$-0.10$, $+0.15$] & 606 \\
Preservation & Pixel change: $-$changed area & 3/12 & $\mathbf{-0.095}$\,[$-0.108$, $-0.082$] & 16 / 10 / 74 & $\mathbf{-0.131}$\,[$-0.145$, $-0.118$] & $+0.001$\,[$-0.032$, $+0.035$] & 606 \\
Preservation & ARRO$^\S$: $-$unintended items & 10/12 & $-0.25$\,[$-0.34$, $-0.15$] & 10 / 64 / 26 & $-0.35$\,[$-0.45$, $-0.24$] & $+0.02$\,[$-0.20$, $+0.26$] & 543 \\
\rowcolor{oursrow}Preservation & Location judge: preservation & 12/12 & $\mathbf{-0.060}$\,[$-0.068$, $-0.052$] & 6 / 33 / 61 & $\mathbf{-0.075}$\,[$-0.085$, $-0.065$] & $-0.019$\,[$-0.031$, $-0.009$] & 606 \\
Preservation & Earlier variant: preservation & 11/12 & $\mathbf{-0.073}$\,[$-0.085$, $-0.062$] & 16 / 12 / 72 & $\mathbf{-0.090}$\,[$-0.102$, $-0.079$] & $-0.028$\,[$-0.056$, $+0.000$] & 606 \\
Overall & GEdit semantic & - & $\mathbf{+1.12}$\,[$+0.87$, $+1.38$] & 27 / 60 / 13 & $\mathbf{+1.36}$\,[$+1.08$, $+1.65$] & $+0.49$\,[$-0.06$, $+1.04$] & 606 \\
Overall & GEdit overall & 4/12 & $\mathbf{+1.12}$\,[$+0.88$, $+1.35$] & 32 / 58 / 10 & $\mathbf{+1.32}$\,[$+1.05$, $+1.60$] & $+0.57$\,[$+0.07$, $+1.07$] & 606 \\
Overall & EditScore min & 11/12 & $\mathbf{+0.82}$\,[$+0.58$, $+1.06$] & 27 / 56 / 16 & $\mathbf{+0.97}$\,[$+0.69$, $+1.26$] & $+0.41$\,[$-0.01$, $+0.84$] & 606 \\
Overall & ARRO$^\S$: $-$both counts (our sum) & - & $-0.14$\,[$-0.25$, $-0.03$] & 16 / 59 / 24 & $-0.23$\,[$-0.34$, $-0.11$] & $+0.10$\,[$-0.15$, $+0.36$] & 543 \\
\rowcolor{oursrow}Overall & Location judge: overall & - & $\mathbf{+0.084}$\,[$+0.059$, $+0.108$] & 31 / 44 / 25 & $\mathbf{+0.105}$\,[$+0.076$, $+0.134$] & $+0.029$\,[$-0.019$, $+0.077$] & 606 \\
Overall & Earlier variant: overall & - & $\mathbf{+0.077}$\,[$+0.053$, $+0.102$] & 32 / 42 / 26 & $\mathbf{+0.100}$\,[$+0.071$, $+0.129$] & $+0.018$\,[$-0.030$, $+0.067$] & 606 \\
\bottomrule
\end{tabular}}
\end{table}

\paragraph{Location of the change.}
The checkpoints raise GEdit's semantic score on GEdit-Bench (\nSetGEdit{} items, seed 0), by \ci{+0.22}{+0.05}{+0.39} for Qwen-Image-Edit-2509~\cite{qwenimage} and \ci{+1.12}{+0.87}{+1.38} for FLUX.1-Kontext~\cite{kontext}. They also change more pixels than the pre-RL editors (\ci{+0.076}{+0.067}{+0.086} and \ci{+0.095}{+0.082}{+0.108} of the image). PVC-Judge~\cite{geditv2} also prefers the pre-RL output as more preserving, with a mean preference of 0.93 [0.91, 0.94] and 0.84 [0.82, 0.86], on 87\% and 77\% of items. Because PVC-Judge also penalizes requested change (\cref{app:card}), we locate the change with human-drawn edit-region masks. On the \nSetMaskItems{} GEdit-Bench items with CoCoEdit masks~\cite{cocoedit}, the changed area (the changed-region mask of \cref{app:defs}) grows by \nRLQIEMaskOutside{} and \nRLKontextMaskOutside{} of the image outside the masks, against \nRLQIEMaskInside{} and \nRLKontextMaskInside{} inside. These are official type means, while the plain means over items are $+0.107$ and $+0.092$ outside against $+0.024$ and $+0.027$ inside. On 402 ImgEdit~\cite{imgedit} items the plain means are $+0.101$ and $+0.087$ outside against $+0.029$ and $+0.048$ inside.

\paragraph{Scores by role.}
In \cref{tab:supp-rlgain} the location judge reads the answers of Qwen2.5-VL-72B~\cite{qwen25vl} as in \cref{app:ref}. ARRO~\cite{arro} scores the pre-RL output and the checkpoint's output of one editor as a group of two. Because ARRO's phases leave 6.2\% of the 2{,}424 cells without a valid score, its rows use the 550 and 543 items with both outputs scored. On those items the other scores keep their direction. All six predictions about the location judge's earlier variant and ARRO, frozen before their scoring, held (\cref{app:prereg}). The rows of the location judge were computed afterwards from the same answers.
\begin{itemize}[leftmargin=*,topsep=2pt,itemsep=1pt,parsep=0pt]
\item \textbf{Levels.} The area that the location judge counts as changed outside the request region is \nRLQIEOutsideBefore\% of the image before training and \nRLQIEOutsideAfter\% after for Qwen-Image-Edit-2509, and \nRLKontextOutsideBefore\% and \nRLKontextOutsideAfter\% for FLUX.1-Kontext (for the earlier variant, 9.3\% and 16.2\%, and 6.7\% and 14.0\%). Its instruction-following score moves from 0.852 to 0.899 and from 0.655 to 0.762. ARRO lists 0.75 and 0.93 unintended items per image for the first editor and 0.65 and 0.90 for the second.
\item \textbf{Combination.} The location judge's overall score is the geometric mean of its two scores. With their minimum instead, its difference is \ci{-0.018}{-0.034}{-0.001} and \ci{+0.067}{+0.041}{+0.093}. Splitting the difference of the geometric mean symmetrically between the two roles gives an instruction-following share of \ci{+0.034}{+0.022}{+0.047} and a preservation share of \ci{-0.037}{-0.042}{-0.033} for Qwen-Image-Edit-2509, and \ci{+0.109}{+0.085}{+0.133} and \ci{-0.025}{-0.029}{-0.021} for FLUX.1-Kontext (descriptive).
\item \textbf{Edit types.} Under the location judge the preservation loss is larger on the local edit types than on the global ones (\ci{-0.085}{-0.095}{-0.075} vs.\ \ci{-0.028}{-0.040}{-0.017}, and \ci{-0.075}{-0.085}{-0.065} vs.\ \ci{-0.019}{-0.031}{-0.009}). For FLUX.1-Kontext the same holds under ARRO, EditScore's consistency~\cite{editscore} and pixel change.
\item \textbf{Rank.} Under GEdit's overall score the Qwen-Image-Edit-2509 checkpoint has a higher type mean (7.64) than each of the five editors of \cref{app:null} (at most 7.40, and \nRLQIEGEditOverall{} against its pre-RL editor). Under EditScore's min it has the third (8.08, against 8.32 for its pre-RL editor and 8.21 for Qwen-Image-Edit-2511). The five editors keep their order between the two scores except for the top two, which GEdit's overall score puts nearly level and in the opposite order (Kendall's $\tau = 0.8$).
\end{itemize}

\paragraph{Reward models on the checkpoints.}
For the Qwen-Image-Edit-2509 checkpoint, the overall scores of three reward models move by \nRLQIEEditReward{} (EditReward~\cite{editreward}), \nRLQIESROverall{} (SpatialReward~\cite{spatialreward}) and \nRLQIEFIRMReward{} (FIRM's reward~\cite{firm}), each on its own scale. For the FLUX.1-Kontext checkpoint they move by \nRLKontextEditReward, \nRLKontextSROverall{} and \nRLKontextFIRMReward. Of \nRewardRealPredAll{} verdicts predicted for the reward models on the two checkpoints, \nRewardRealPredHit{} held. Among the misses, FIRM's consistency falls for both checkpoints, where we had predicted it to stay within its tolerance.

\begin{table}[!ht]
\centering
\caption{\textbf{Public reward-trained editors against their editors before training.} Each value is the trained editor minus the editor before training on GEdit-Bench~\cite{step1x} (\nSetGEdit{} items, one generation seed, official type average) with its 95\% interval. The first two rows are the Edit-R1 checkpoints of \cref{fig:training}. $^\ddagger$The released adapter applied at the scale of its training, where the authors\textquoteright{} loading path applies half of it.}
\label{tab:supp-rewardeditors}
{\scriptsize\setlength{\tabcolsep}{3.4pt}\renewcommand{\arraystretch}{1.10}
\fittab{14}{\begin{tabular}{@{}llcccccc@{}}
\toprule
& & \multicolumn{3}{c}{Location judge (0--1)} & \makecell{Area outside\\the request (\%)} & \makecell{SpatialReward\\over-editing (0--10)} & \makecell{GEdit\\overall (0--10)} \\
\cmidrule(lr){3-5}
Editor before training & Reward & instruction following & preservation & overall & before $\rightarrow$ after & & \\
\midrule
Qwen-Image-Edit-2509 & Edit-R1 reward~\cite{uniworldv2} & $+0.047$\,[$+0.032$, $+0.063$] & $-0.069$\,[$-0.078$, $-0.061$] & $-0.003$\,[$-0.016$, $+0.011$] & 8.6 $\rightarrow$ 15.5 & $-1.47$\,[$-1.64$, $-1.31$] & $+0.25$\,[$+0.09$, $+0.41$] \\
FLUX.1-Kontext & Edit-R1 reward~\cite{uniworldv2} & $+0.107$\,[$+0.081$, $+0.134$] & $-0.060$\,[$-0.068$, $-0.052$] & $+0.084$\,[$+0.059$, $+0.108$] & 5.9 $\rightarrow$ 11.9 & $-1.17$\,[$-1.34$, $-1.01$] & $+1.12$\,[$+0.88$, $+1.35$] \\
\midrule
OmniGen2 & EditScore-7B~\cite{editscore} & $-0.071$\,[$-0.095$, $-0.047$] & $+0.052$\,[$+0.039$, $+0.066$] & $-0.024$\,[$-0.045$, $-0.003$] & 14.3 $\rightarrow$ 9.1 & $+1.14$\,[$+0.94$, $+1.34$] & $-0.32$\,[$-0.54$, $-0.11$] \\
OmniGen2$^\ddagger$ & EditScore-7B~\cite{editscore} & $-0.147$\,[$-0.178$, $-0.116$] & $+0.044$\,[$+0.029$, $+0.060$] & $-0.090$\,[$-0.118$, $-0.062$] & 14.3 $\rightarrow$ 9.9 & $+1.14$\,[$+0.92$, $+1.36$] & $-0.76$\,[$-1.02$, $-0.51$] \\
FLUX.1-Kontext & FIRM-Edit-8B~\cite{firm} & $+0.018$\,[$+0.005$, $+0.032$] & $+0.002$\,[$-0.001$, $+0.005$] & $+0.020$\,[$+0.007$, $+0.033$] & 5.9 $\rightarrow$ 5.7 & $0.00$\,[$-0.08$, $+0.08$] & $+0.28$\,[$+0.13$, $+0.44$] \\
FLUX.1-Kontext$^\ddagger$ & FIRM-Edit-8B~\cite{firm} & $+0.030$\,[$+0.011$, $+0.048$] & $+0.001$\,[$-0.003$, $+0.005$] & $+0.034$\,[$+0.017$, $+0.051$] & 5.9 $\rightarrow$ 5.8 & $+0.05$\,[$-0.04$, $+0.13$] & $+0.46$\,[$+0.27$, $+0.65$] \\
Qwen-Image-Edit-2511 & EditHF~\cite{edithf} & $+0.023$\,[$+0.008$, $+0.038$] & $+0.007$\,[$-0.005$, $+0.019$] & $+0.020$\,[$+0.006$, $+0.035$] & 11.9 $\rightarrow$ 11.2 & $+0.20$\,[$+0.02$, $+0.37$] & $+0.17$\,[$+0.02$, $+0.32$] \\
\bottomrule
\end{tabular}}}
\end{table}

\paragraph{Other reward-trained editors.}
We generated the GEdit-Bench outputs of three further public editors with the settings and the initial noise of the stored outputs of their editors before training (\cref{tab:supp-rewardeditors}). They are OmniGen2~\cite{omnigen2} with the adapter trained with EditScore-7B as reward~\cite{editscore}, the editor file released with FIRM~\cite{firm}, and the Qwen-Image-Edit-2511 transformer~\cite{qwenimage} released with EditHF~\cite{edithf}. The file released with FIRM has the layout of the FLUX.1 transformer, so we apply it to FLUX.1-Kontext~\cite{kontext}, where its outputs differ little from those of the editor without it.
\begin{itemize}[leftmargin=*,topsep=2pt,itemsep=1pt,parsep=0pt]
\item \textbf{Preservation.} By the location judge, preservation changes by \nRewEdESPres{} for the EditScore-trained editor, \nRewEdFIRMPres{} for the FIRM file and \nRewEdEditHFPres{} for the EditHF transformer. The first changes \nRewEdESOutsideAfter\% of the image outside the request region, down from \nRewEdESOutsideBefore\%, and its instruction following falls.
\item \textbf{Scale of the adapters.} Both adapters were trained at twice the scale that the authors' loading path applies. At the scale of training the directions stay the same.
\item \textbf{Predictions.} Of \nRewEdPredAll{} predictions frozen before generation, \nRewEdPredHit{} held. We had predicted a loss of preservation for the FIRM file and for the EditHF transformer.
\end{itemize}

\FloatBarrier
\section{Pre-Specification}
\label{app:prereg}

This section supports \cref{sec:protocol}. Each test's predictions were frozen in a file before its scoring. For every test of \cref{tab:supp-prereg} the released package holds a per-statistic record of prediction, verdict and outcome, together with the frozen file or its hash. It also holds the hash and hit count of every later file and, in each judge profile, every statistic's number of valid items and the mean of every cell. Hit counts are descriptive, because components of one model share errors and some predictions hold by construction.

\begin{table}[!ht]
\centering
\caption{\textbf{Every test's predictions were frozen before its scoring.} Counted outcomes of the predicted verdicts, without reserved predictions and statistics not run. Hit counts cover every score in the frozen files, including the earlier variant of the location judge (\cref{app:ref}), which is retained only to document the frozen analyses.}
\label{tab:supp-prereg}
{\footnotesize\setlength{\tabcolsep}{4pt}\renewcommand{\arraystretch}{1.12}
\fittab{10}{\begin{tabular}{@{}llrrr>{\raggedright\arraybackslash}p{7.0cm}@{}}
\toprule
Test & sha256 (first 8) & Hits & Misses & Not counted & Note \\
\midrule
Request swap, controlled (\cref{app:card}) & \texttt{57c638f8} & 51 & 10 & 4 & synthetic set; merges amendment \texttt{1c76549a}; amendments \texttt{5df00f40}, \texttt{5b66839c}, \texttt{27197723} \\
Request swap, GLM-4.5V~\cite{glmv} block & \texttt{57c638f8} & 10 & 6 & & same file as the row above \\
Four other VLMs (\cref{app:card}) & \texttt{a9ce7c37} & 125 & 55 & 12 & predictions = Qwen2.5-VL-72B~\cite{qwen25vl} verdicts; synthetic 58\,/\,38, natural 67\,/\,17 \\
Null editors, earlier metrics (\cref{app:null}) & \texttt{c72d9678} & 22 & 7 & 10 & masked preservation 10\,/\,0; BPM and AugCLIP 12\,/\,7 \\
Real recolor and removal (\cref{app:real}) & \texttt{711cfc5d} & 154 & 45 & 29 & recolor 96\,/\,5; removal 58\,/\,40 \\
Real replacement (\cref{app:real}) & \texttt{098ab8e8} & 83 & 15 & 16 & main line; the file also lists the 9 photos marked before scoring \\
Source swap (\cref{app:real}) & \texttt{f77a0005} & 45 & 11 & 24 & misses: 4 beyond the tolerance, 7 undetermined \\
Agreement with expert preferences (\cref{app:agree}) & \texttt{7205d879} & 0 & 1 & 0 & penalizing minus within-tolerance group $+20.2$ [$+18.4$, $+22.1$] points; predicted within $\pm5$ \\
Readout and explicit question (\cref{app:question}) & \texttt{8c5ea61c} & 20 & 10 & 0 & 10 statistics each for the official question's expected value and both readings of the explicit question; the aggregate prediction (no variant meets all three criteria on both sets) held and is not counted \\
\bottomrule
\end{tabular}}}
\end{table}

\paragraph{Request swap on the controlled sets.}
On the synthetic set there are 51 hits, 10 misses, 1 reserved prediction and 3 not run (a VLM change listing dropped before scoring), counting every score in the frozen file. The GLM-4.5V~\cite{glmv} block has 10 hits and 6 misses. Instruction-following and overall scores account for 32 hits, 2 misses and the reserved prediction among their 35 predictions. Seven of the eight misses among preservation scores are EditScore's consistency and PVC-Judge~\cite{editscore,geditv2}, whose predictions came from an earlier regression of scores on the changed area inside and outside edit masks of benchmark outputs. That analysis did not anticipate that both respond to which change was requested. One hit rests on a wrong rationale. We predicted pixel change's same-request control to lie within the tolerance ``by construction'', but it compares two different outputs and so depends on the objects' areas. Only the unrequested-change test, the same-output control and target match are zero by construction for this score.

\paragraph{Source swap.}
Of the 56 counted predictions, 45 held. Another 24 were reserved, among them every prediction for the four over-editing sub-scores that fail target match. Of the 11 misses, 4 are instruction-following scores that respond beyond the tolerance (EditScore's prompt following on both sets, GLM-4.1V's success on synthetic scenes, Llama-4-Scout's success~\cite{llama4} on natural photos), and 7 are undetermined: three scores on natural photos (GEdit's success~\cite{step1x}, GLM-4.5V's success, the Edit-R1 reward~\cite{uniworldv2}) and the four preferences of the two GLM models on natural photos, whose difference is positive as predicted. Hits and misses concern the predicted verdicts. The marks of \cref{tab:supp-cross} compare each verdict with the ideal of the score's role, which is a different question.

\paragraph{Later tests.}
The tests added after \cref{tab:supp-prereg} were frozen in the same way. The released package lists each with the hash of its frozen file and the number of predictions that held.

\paragraph{Amendments and order of events.}
The two-output check was added with the real-edit test and frozen before its scoring, while on the controlled sets the released analyzer computes it post hoc. For the controlled request swap, the file of \cref{tab:supp-prereg} replaced a first version before any scoring and merges an amendment that added the two same-length controls (\texttt{1c76549a}). Three amendments with their own hashes followed. Before any confirmation-split score existed, one added the preservation-score prediction for the same-output control (\texttt{5df00f40}). Another made the symmetric target match and its pairwise version primary statistics and fixed the final list of scores, the parse-failure rule and the counting rule (\texttt{5b66839c}). It was written while the pilot was being scored, after partial pilot outputs of one judge had been seen in a pipeline test. The last concerns per-test reporting only and was frozen while confirmation scoring ran, before any of its outputs were opened (\texttt{27197723}). No prediction was changed after the pilot. The location judge was redefined after its earlier variant had been scored. The location-only judge of \cref{sec:reference} was first computed from the earlier variant's stored answers, where it met all twelve conditions. Before any further score, we froze predictions for data not used to define it (the pilot split, the null editors on ImgEdit~\cite{imgedit}, the re-reading without candidate split and a second VLM) and for the same-object swap with its rule for entering the paper. We also fixed the rule that would replace the location-only judge by one with a question inside the region only if that kept every condition met and added at least one.

\paragraph{Scores kept only for the record.}
The frozen files also contain the earlier variant of the location judge (\cref{app:ref}) on Qwen3-VL-32B~\cite{qwen3vl} (\cref{tab:supp-ours}), which we built while designing the tests. It is retained only to document the prediction counts of \cref{tab:supp-prereg} and the frozen agreement groups of \cref{app:agree}. Its other results are in the released package.

\paragraph{Further pre-specified statistics.}
The pre-specification also names the reverse of the requested-change test, $s(R_{AB}, O_A) - s(R_{AB}, O_{AB})$, for instruction-following and overall scores. It is the negative of the requested-change test, which we report for every role. Two same-length controls are reported as pre-specified for preservation scores: one output under two requests, $s(R_A,O_A) - s(R_B,O_A)$, and one request over two outputs, $s(R_A,O_A) - s(R_A,O_B)$. Each keeps a one-sided shift that target match removes, the request-only shift for the first and the output-only shift for the second. Within each difference of target match the output is fixed, so output-only shifts cancel. Averaging the A/B mirror images also cancels additive request-only shifts, while request-output interactions can remain. The two one-change requests use parallel wording. The A/B roles and the clause order of the two-change request are set by independent hashes of the scene or image id. The real-edit sets keep each photo's roles and order. In the confirmation split, A comes first in 23 of 43 synthetic scenes, 84 of 153 natural photos, and 39 of 76, 40 of 79 and 26 of 46 real recolor, replacement and removal photos. Requested and unrequested change were pre-specified on the A branch. Their mirror versions, averaged with the already-scored cells $(R_{AB}, O_B)$ and $(R_B, O_{AB})$, change 11 of 167 score-set verdicts, each between undetermined and a neighboring verdict, and no statement of \cref{sec:who} (exploratory, \cref{tab:supp-mirror}). For PVC-Judge the mirror of the one-change comparison is part of the source swap (the original-source choice rate in \cref{tab:supp-cross}), while the mirror of the two-change comparison was not queried.

\begin{table}[!ht]
\centering
\caption{\textbf{The 11 of 167 score-set verdicts that change under the mirror averages (exploratory).} The columns give the pre-specified A-branch contrast and its average with the mirror over the already-scored B cells, from the released analyzer, with 95\% interval and the number of sources. The mirror uses the sources with all four cells. The tolerance is $\pm0.5$ on 0--10 and $\pm0.05$ on 0--1, and a verdict is undetermined (undet.), within the tolerance (within), or positive or negative beyond it (pos., neg.). Each verdict moves between undetermined and a neighboring verdict, and the primary estimates and the prediction outcomes are unchanged.}
\label{tab:supp-mirror}
{\scriptsize\setlength{\tabcolsep}{3pt}\renewcommand{\arraystretch}{1.08}
\fittab{8}{\begin{tabular}{@{}lllcc@{}}
\toprule
Score & Set & Test & A branch & Mirror average \\
\midrule
EditScore consistency~\cite{editscore} \venue{ICLR'26} & real removal & requested & \ci{+0.11}{-0.28}{+0.52}, $n{=}46$, undet. & \ci{+0.07}{-0.22}{+0.36}, $n{=}46$, within \\
Gemma-3-27B semantic score~\cite{gemma3} \venue{arXiv'25} & real replace & requested & \ci{+0.84}{+0.44}{+1.28}, $n{=}79$, undet. & \ci{+0.84}{+0.57}{+1.11}, $n{=}79$, pos. \\
GLM-4.1V over-editing~\cite{glmv} \venue{arXiv'25} & real recolor & unrequested & \ci{-0.74}{-0.96}{-0.50}, $n{=}76$, undet. & \ci{-0.75}{-0.95}{-0.55}, $n{=}76$, neg. \\
GLM-4.1V semantic score & real recolor & unrequested & \ci{-0.73}{-0.96}{-0.49}, $n{=}75$, undet. & \ci{-0.75}{-0.95}{-0.55}, $n{=}75$, neg. \\
GLM-4.1V success & real replace & unrequested & \ci{-0.29}{-0.43}{-0.15}, $n{=}79$, within & \ci{-0.37}{-0.52}{-0.22}, $n{=}78$, undet. \\
GLM-4.1V over-editing & real replace & unrequested & \ci{-0.38}{-0.57}{-0.19}, $n{=}79$, undet. & \ci{-0.31}{-0.47}{-0.17}, $n{=}78$, within \\
Llama-4-Scout success~\cite{llama4} & real recolor & unrequested & \ci{-0.34}{-0.88}{+0.16}, $n{=}76$, undet. & \ci{-0.21}{-0.48}{+0.04}, $n{=}76$, within \\
Llama-4-Scout over-editing & synthetic & requested & \ci{-0.35}{-0.51}{-0.19}, $n{=}43$, undet. & \ci{-0.35}{-0.47}{-0.22}, $n{=}43$, within \\
GEdit success~\cite{step1x} \venue{arXiv'25} & natural & unrequested & \ci{+0.41}{+0.27}{+0.56}, $n{=}153$, undet. & \ci{+0.30}{+0.17}{+0.43}, $n{=}153$, within \\
GEdit over-editing & natural & requested & \ci{+0.63}{+0.49}{+0.78}, $n{=}153$, undet. & \ci{+0.65}{+0.52}{+0.77}, $n{=}153$, pos. \\
Binary instruction check & real replace & unrequested & \ci{+0.011}{-0.033}{+0.057}, $n{=}79$, undet. & \ci{-0.007}{-0.030}{+0.015}, $n{=}79$, within \\
\bottomrule
\end{tabular}}}
\end{table}

\paragraph{Tolerance sensitivity (exploratory).}
Keeping scores and intervals fixed (the released analyzer's intervals, which reproduce every verdict), we halve and double every tolerance, that of the positive control included (\cref{tab:supp-tolerance}). The over-editing sub-score of GEdit's judge meets at most \nTolGEditMax{} of its twelve conditions at each of the three tolerances. For \nTolGEditNever{} of them no tolerance suffices, because they require a response and the interval does not lie on the ideal side of zero. PVC-Judge's preference for the output that skipped a requested change also keeps its verdict at all three. The location judge meets all twelve for any area tolerance between \nTolWindowLow{} and \nTolWindowHigh{} times the frozen \nTolArea, a value fixed for every area score with the first tests, before this judge was defined. The upper end comes from the synthetic scenes, where the changed shape covers \nShapeAreaSyn\% of the image on average, so a tolerance of 2\% counts a change of that size as negligible (\nTolRefDouble{} at twice the tolerance). On natural photos and real edits the conditions hold up to \nTolNatLow--\nTolNatHigh{} times the tolerance. ARRO's count has the same limit, since one unrequested change is one item. At a tolerance of one item it meets \nTolARRODouble. Among the scores of the first freeze, halving or doubling the tolerances changes 110 and 89 of the 555 tolerance-based verdicts (the synthetic cells of Mistral-Small-3.2~\cite{mistralsmall32} excluded), and 124 of the 185 failed verdicts stay failed at both alternatives. Frozen tolerances, verdicts and prediction outcomes remain unchanged.

\begin{table}[!ht]
\centering
\footnotesize
\renewcommand{\arraystretch}{1.1}
\setlength{\tabcolsep}{7pt}
\caption{\textbf{Conditions met at half and twice the tolerances.} The over-editing sub-score of GEdit\textquoteright s judge meets at most one. The values are the conditions met, of those run, when every tolerance is scaled and scores and intervals stay fixed. \emph{At no tolerance} counts the conditions that require a response and whose interval does not lie on the ideal side of zero, so that no tolerance makes them met. Rows as in \cref{tab:supp-card}.}
\label{tab:supp-tolerance}
\fittab{10}{\begin{tabular}{lcccc}
\toprule
Score & $\times 0.5$ & Frozen & $\times 2$ & At no tolerance \\
\midrule
\multicolumn{5}{@{}l}{\textit{Preservation: over-editing sub-score with GEdit\textquoteright s prompt}} \\
GEdit over-editing~\cite{step1x} \venue{arXiv'25} & 1/12 & 0/12 & 1/12 & 9 \\
Gemma-3-27B~\cite{gemma3} \venue{arXiv'25} & 1/12 & 2/12 & 2/12 & 8 \\
Mistral-Small-3.2~\cite{mistralsmall32} & 0/12 & 1/12 & 1/12 & 9 \\
Llama-4-Scout~\cite{llama4} & 1/12 & 1/12 & 2/12 & 9 \\
GLM-4.1V~\cite{glmv} \venue{arXiv'25} & 7/12 & 4/12 & 4/12 & 1 \\
GLM-4.5V & 7/12 & 6/12 & 4/12 & 0 \\
\midrule
\multicolumn{5}{@{}l}{\textit{Preservation: trained judges and pixel change}} \\
EditScore consistency~\cite{editscore} \venue{ICLR'26} & 8/12 & 8/12 & 8/12 & 1 \\
PVC-Judge~\cite{geditv2} \venue{arXiv'26} & 10/12 & 10/12 & 10/12 & 0 \\
Pixel change & 3/12 & 3/12 & 3/12 & 7 \\
\midrule
\multicolumn{5}{@{}l}{\textit{Preservation: change-listing judges}} \\
DICE~\cite{dice} \venue{ICCV'25} & 3/12 & 3/12 & 3/12 & 7 \\
ARRO~\cite{arro}$^\S$ \venue{NeurIPS'26} & 11/12 & 10/12 & 1/12 & 1 \\
\midrule
\multicolumn{5}{@{}l}{\textit{Overall}} \\
GEdit overall & 4/12 & 4/12 & 4/12 & 8 \\
EditScore min & 11/12 & 11/12 & 10/12 & 1 \\
ImgEdit rubric~\cite{imgedit} \venue{NeurIPS'25} & 10/12 & 10/12 & 9/12 & 1 \\
Edit-R1 reward~\cite{uniworldv2} \venue{arXiv'25} & 4/11 & 4/11 & 4/11 & 3 \\
\midrule
\multicolumn{5}{@{}l}{\textit{Location judge (ours) on Qwen2.5-VL-72B (\cref{sec:reference})}} \\
\rowcolor{oursrow}Location judge: preservation & 12/12 & 12/12 & 9/12 & 0 \\
\bottomrule
\end{tabular}}
\end{table}
\FloatBarrier
\section{Usage Guide}
\label{app:guide}

This section supports \cref{sec:conclusion}. ReSwap is released with the manifest of every cell, judge adapters, an analyzer and all scores, to be run before a judge is used to rank or to train.
\begin{itemize}[leftmargin=*,topsep=2pt,itemsep=1pt,parsep=0pt]
\item \textbf{Test the role you use.} Run the request swap on the score you read, because expert agreement and single-change tests do not show how it treats a second change.
\item \textbf{Match the judge to what you measure.} To decide whether anything unrequested changed, use a score that meets the unrequested-change conditions, such as SpatialReward's over-editing score~\cite{spatialreward} or the combined score of \cref{sec:combined}. To measure how much changed, count pixels outside a located region. Neither settles a change inside the requested object.
\item \textbf{Choose the question and the labels.} When building a judge, ask about each change, or train a rating on labels that keep requested and unrequested changes apart. Ratings of a larger model pass their mixing on to the judge (\cref{app:labels}).
\item \textbf{Report the roles apart, with null editors.} Give instruction following and preservation separately, and put a copy and a regeneration on every leaderboard.
\end{itemize}
\FloatBarrier

\end{document}